\documentclass[11pt]{article}
\usepackage[T1]{fontenc}
\usepackage[utf8]{inputenc}
\usepackage{arxiv}
\usepackage{amsmath}
\usepackage{booktabs}
\usepackage{array}
\usepackage{graphicx}
\usepackage{xcolor}
\usepackage{colortbl}
\usepackage{textcomp}
\usepackage[numbers,sort&compress]{natbib}
\usepackage{xurl}
\usepackage[colorlinks=true,linkcolor=blue,urlcolor=blue,citecolor=blue]{hyperref}
\usepackage[inline]{enumitem}

\graphicspath{{figures/}}

\usepackage{xspace}
\newcommand{\ms}{\,ms\xspace}
\makeatletter
\NewCommandCopy\@origtexttt\texttt
\def\@ttbreakhyphens#1-#2\@nil{#1\if\relax\detokenize{#2}\relax\else-\discretionary{}{}{}\@ttbreakhyphens#2\@nil\fi}
\DeclareRobustCommand{\texttt}[1]{\@origtexttt{\@ttbreakhyphens#1-\@nil}}
\makeatother

\usepackage{rotating}
\usepackage{placeins}
\usepackage{flafter}
\definecolor{bluewrap}{RGB}{0,80,200}
\definecolor{oursrow}{RGB}{232,236,252}%

\newcommand{\Fone}[1]{\ensuremath{\mathrm{F1}_{#1}}}
\makeatletter
\renewenvironment{table}{\@float{table}}{\end@float}
\let\@origmakecaption\@makecaption
\renewcommand{\@makecaption}[2]{\ifdim\f@size pt=10.95pt\small\fi\@origmakecaption{#1}{#2}}
\makeatother

\title{\textup{\texttt{cohere-transcribe-2.0}}: robust speech recognition with timestamps}
\author{Julian Mack, Ekagra Ranjan, Shaun Cassini, Bharat Venkitesh,\\ \textbf{Dhruti Joshi, Pierre Richemond, Acyr Locatelli}\\ Cohere}
\date{}
\renewcommand{\headeright}{}%
\renewcommand{\undertitle}{}%

\begin{document}

\maketitle

\begin{abstract}
    We introduce cohere-transcribe-2.0, a family of two open
    automatic speech recognition models with 2B and 0.5B parameters,
    supporting 14 languages and released under the Apache 2.0 license.
    The 2B model ranks first among open models (third overall) on the
    Open ASR Leaderboard and also leads on the
    Far-field ASR Leaderboard.
    Both models produce high-precision, robust word-level timestamps from the same forward pass as the transcription by upsampling the encoder's frame output from an 80\ms resolution to a 10\ms resolution.
    Our timestamp prediction method also enables the encoder to operate as a standalone
    forced aligner. The model family tops the ranked FA-Bench leaderboard in both timestamping its own transcriptions and forced alignment.
    Both models additionally support automatic language identification
    and controllable verbatim and clean transcription.
    Through a redesigned architecture, both models lie on the accuracy--throughput Pareto frontier
    for open ASR models. When serving with word timestamps in vLLM, the 2B and 0.5B models deliver
    4.3$\times$ and 6.6$\times$ the throughput of the fastest competing open model.
\end{abstract}

\begin{figure}[!h]
\centering
\includegraphics[width=\textwidth]{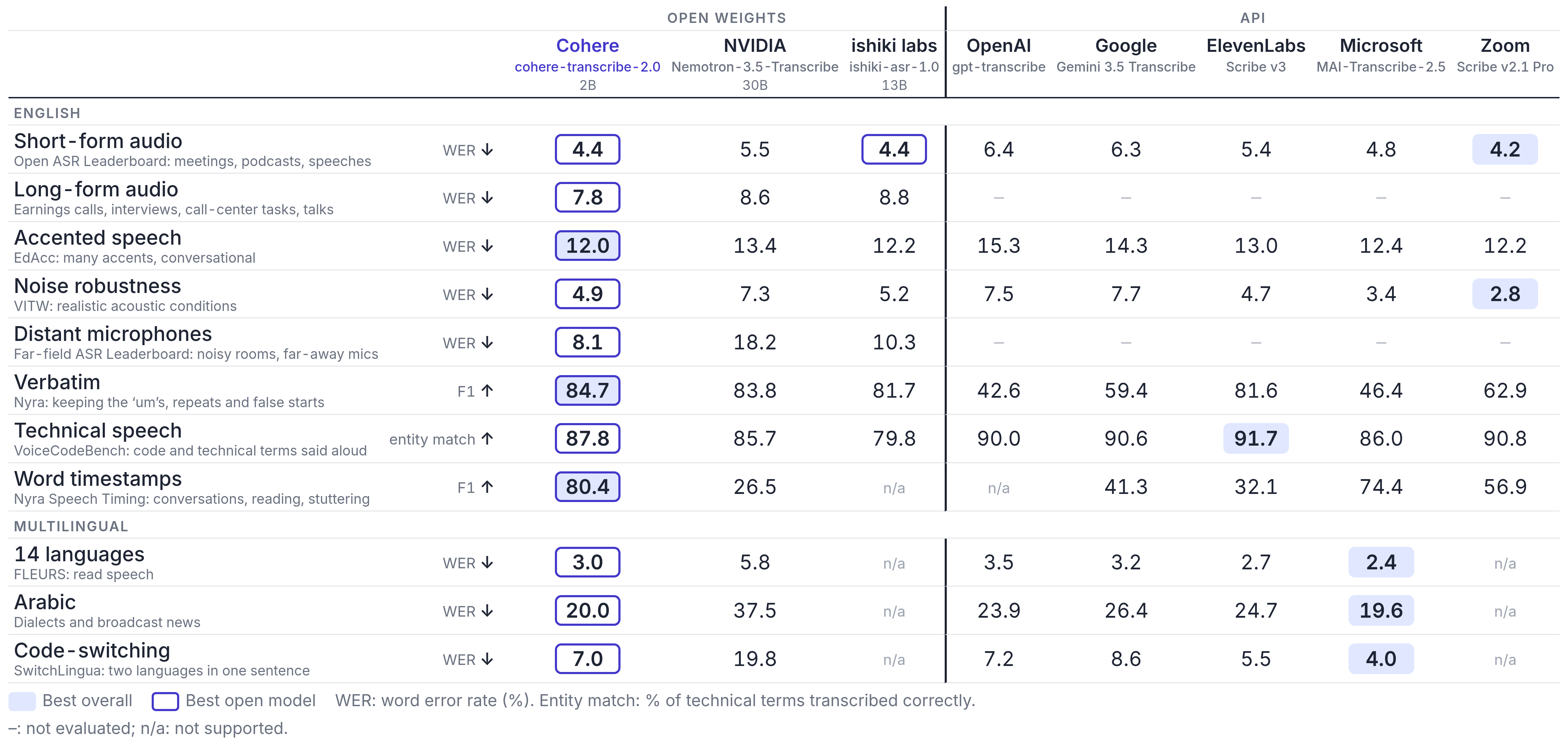}
\caption{\texttt{cohere-transcribe-2.0} outperforms the best open competitors across a range of speech recognition capabilities and we are competitive on many of these capabilities with commercial systems. Highlights denote the best-performing model overall and the best-performing open model within the comparison set.}
\label{fig:summary}
\end{figure}

\section*{1. Introduction}

\begin{figure}[!b]
    \centering
    \includegraphics[width=0.85\textwidth]{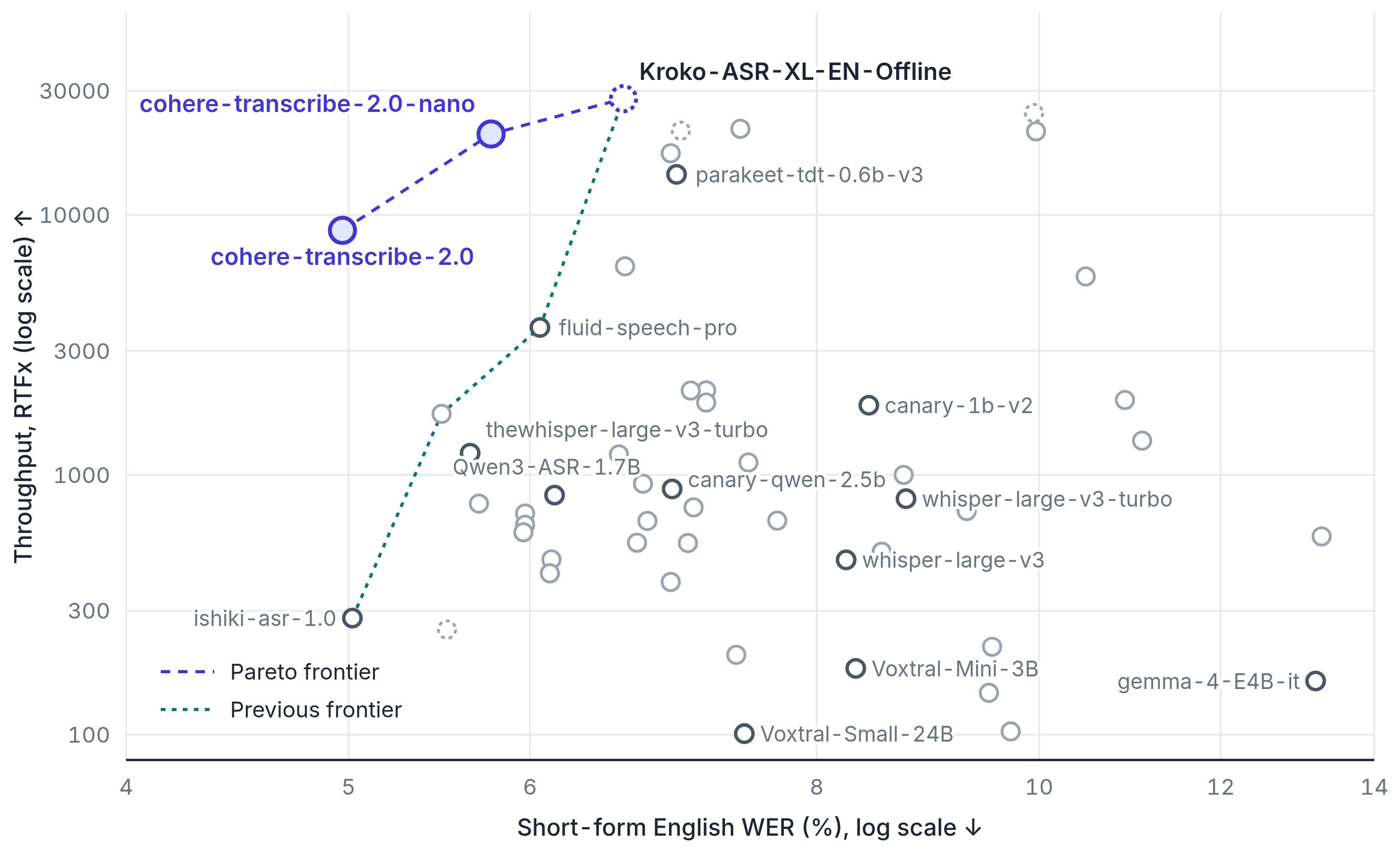}
    \caption{Open-weights batch-offline Pareto frontier: the Open ASR Leaderboard's published 9-set average English short-form WER \citep{srivastav2026openasrleaderboardreproducible} against the fastest published RTFx implementation for each model on 1$\times$H200 (competitor results at leaderboard version 1.18.0, 4 December 2026). Note that both axes use a log scale. All open-weights models on the leaderboard are shown, including those with non-commercial licenses, which have dashed outlines.}
    \label{fig:pareto}
\end{figure}

In this report we describe the latest additions to the cohere-transcribe model family: \texttt{cohere-transcribe-2.0}, a 2B-parameter model, and \texttt{cohere-transcribe-2.0-nano}, a 0.5B-parameter model. Both of these models are released under the Apache 2.0 license. Our flagship model \texttt{cohere-transcribe-2.0} outperforms all other open-weights models and is competitive with the best commercial systems across a wide range of recognition capabilities on public benchmarks as shown in Figure~\ref{fig:summary}. On the Open ASR Leaderboard \citep{srivastav2026openasrleaderboardreproducible}, \texttt{cohere-transcribe-2.0} is the top open model, and third overall, and it has the lowest mean WER over the leaderboard's two held-out test sets across both commercial and open-weights models. Both cohere-transcribe-2.0 models lie on the accuracy-throughput Pareto frontier (Figure~\ref{fig:pareto}). On our internal English human preference evaluations, \texttt{cohere-transcribe-2.0}'s predictions are preferred on average against all open and closed competitors apart from \texttt{MAI-Transcribe-2} and ElevenLabs Scribe v3.

\textbf{The successor to \texttt{cohere-transcribe-03-2026} \citep{mack2026coheretranscribe032026}}, the cohere-transcribe-2.0 models add a number of new features including ASR timestamp prediction. Their encoders are also standalone forced aligners, meaning they can add timestamps to a provided text transcript. We refer to the three tasks as ASR, ASR+TS (ASR with a predicted timestamp for every word of the model's own transcript) and FA (forced alignment). At the time of publication, they rank first on the FA-Bench leaderboard from Olewave \citep{chu2026fabenchbenchmarkphonewordlevel} in both FA and ASR+TS, and lead both tracks by mean \Fone{50} on the independently verified Nyra Speech Timing Benchmark \citep{nyrahealth2026nyraspeechtimingbenchmark}. Before this release, the best open model in each of these three categories was a different model, but here we unify state-of-the-art performance on these tasks in a single model family. In addition, the new models now automatically detect the language of the audio and add the ability to switch between `clean' and `verbatim' transcription modes depending on the use case. Both models support 14 languages: Arabic, Chinese (Mandarin), Dutch, English, French, German, Greek, Italian, Japanese, Korean, Polish, Portuguese, Spanish, and Vietnamese.
    
\textbf{These models are built for production use} and are already deployed for dictation in North, Cohere's enterprise agent platform, and also in Compass, our multimodal enterprise search and retrieval system. The models are robust across real-world conditions including background noise, reverberation, and far-field conditions as evidenced by holding the top position on the independently verified Far-field ASR Leaderboard on private test sets. Both models handle accented and technical speech well. Moreover, in Arabic, both models are more accurate than every other commercially usable open model, including Cohere's specialist Arabic model \texttt{cohere-transcribe-arabic-07-2026} \citep{cassini2026coheretranscribearabic072026}; the only open model ahead of them on the Open Universal Arabic ASR Leaderboard is \texttt{Sirocco-ASR-v1}, a non-commercial fine-tune of \texttt{cohere-transcribe-arabic-07-2026}. \texttt{cohere-transcribe-2.0} is also the best open-weights code-switching model in the supported languages, although, unlike with the other evaluated capabilities, there is a sizable gap here to the best API system.

\textbf{These models are designed with efficiency in mind}. Like the \texttt{cohere-transcribe-03-2026} release, these 2.0 models have a lightweight decoder, but the latest version's architecture is designed from the ground up to improve inference efficiency further. We significantly improve quality without increasing the serving footprint, and the smaller \texttt{cohere-transcribe-2.0-nano} model beats or matches the previous release across all languages on FLEURS \citep{conneau2022fleursfewshotlearningevaluation} with just 25\% of the parameters.

The contributions of this release are as follows:

\begin{itemize}
\item \texttt{cohere-transcribe-2.0} is the best open-weights ASR model overall on a range of public benchmarks and our internal human preference evaluations. Moreover, it is competitive with the best commercial systems.
\item Both models sit on the open model ASR accuracy-throughput Pareto frontier. We detail many of the inference optimizations we made in Section~2.4.
\item Our word-level timestamping method gives the most accurate word timestamps of any open model on both public timestamp benchmarks, and of any system we evaluated under noise and reverberation.
\item We release both cohere-transcribe-2.0 models with launch-day integration across a wide range of open-source projects.
\end{itemize}
\section*{2. Methods}

\subsection*{2.1 Model architecture}

After the 1.0 generation, we redesigned the model architecture to improve both inference and training efficiency. At the 2B scale, our latest model is 1.58$\times$ faster on long audio than the previous generation (Section~3.3). Although these architectural changes were not made with the intention of improving model quality, we found that they improved training stability, enabling the use of a substantially higher learning rate. This, in turn, resulted in a meaningful improvement in model quality.

The \texttt{cohere-transcribe-03-2026} architecture is a scaled-up Canary model \citep{sekoyan2025canary1bv2parakeettdt06bv3efficient} consisting of an Attention-based Encoder-Decoder (AED) transformer, with a FastConformer \citep{rekesh2023fastconformerlinearlyscalable} encoder. cohere-transcribe-2.0 makes a series of changes including replacing the relative positional embeddings with RoPE \citep{su2023roformerenhancedtransformerrotary} (enabling FlashAttention \citep{dao2022flashattentionfastmemoryefficientexact}), adding SwiGLU \citep{shazeer2020gluvariantsimprovetransformer} and QK-norm \citep{henry2020querykeynormalizationtransformers}, replacing LayerNorm layers with RMSNorm \citep{zhang2019rootmeansquarelayer} and using GQA \citep{ainslie2023gqatraininggeneralizedmultiquery} in the decoder.

While cohere-transcribe-2.0 models do not support streaming inference, they run at very low latency at low batch sizes: the 2B model takes just 0.14\,s to transcribe 60\,s of audio using \texttt{fast-gpu-asr} \citep{soundsgoodai2026fastgpuasr} at batch size 1 on one NVIDIA B200 GPU. Our vLLM \citep{kwon2023efficientmemorymanagementlarge} implementation uses Silero VAD \citep{silero2026vad} to detect pauses and we then stream segments back to the user over a websocket connection.

\subsection*{2.2 Timestamp prediction}

\begin{figure}[t]
\centering
\includegraphics[width=\textwidth]{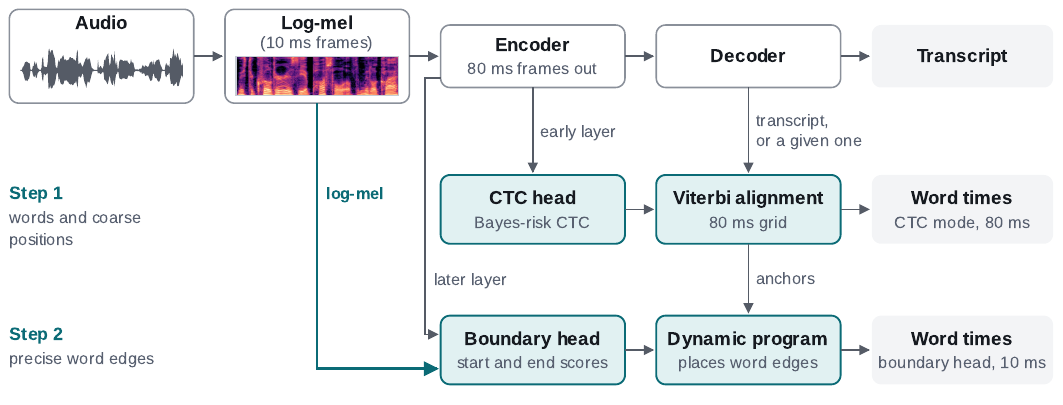}
\caption{Timestamp prediction in cohere-transcribe-2.0. Step~1 aligns the predicted or reference transcript on the 80\ms encoder grid with an auxiliary CTC head; optional Step~2 refines each boundary on a 10\ms grid (Section~2.2).}
\label{fig:ts-pipeline}
\end{figure}

Our model predicts timestamps from the same encoder forward pass that produces the transcript, in one of two modes: a Connectionist Temporal Classification (CTC) mode \citep{Graves_2006} with 80\ms resolution, and a boundary-head mode with 10\ms resolution. The CTC alignment predicts each word's approximate position, and the optional boundary head then refines CTC's word boundary predictions on a higher-resolution grid (Figure~\ref{fig:ts-pipeline}). The encoder can run as a standalone forced aligner in either mode.

One benefit of using a FastConformer encoder is that it downsamples the 10\ms log-mel frames to 80\ms encoder frames, making the encoder significantly cheaper to run. However, this also caps the resolution of the CTC-head timestamps. An 80\ms frame puts a floor of about 20\ms on the average error per word boundary: between 0 and 40\ms for each boundary in the best case. For many use cases, including audio citations, subtitles and captioning, we find that the CTC mode's word boundary error of 28.6\ms in ASR+TS on TIMIT (Table~\ref{tab:ts-mbe}) is sufficiently accurate.\footnote{Netflix states that a subtitle onset within 1--2 frames is acceptable \citep{netflix2020timedtextsubtitletiming}, which is 42--83\ms at 24 frames per second.} But for the most demanding ASR+TS and FA use cases, the boundary head improves accuracy further at the cost of a marginally more expensive and more complex inference routine. 

\paragraph{CTC mode.} An auxiliary CTC head predicts a distribution over a CTC vocabulary for each 80\ms encoder frame. After ASR decoding, we normalize the AED transcript, tokenize it with the existing tokenizer, map the tokens to the CTC vocabulary, and run forced alignment with the Viterbi algorithm \citep{Viterbi_1967} to find the most likely alignment that emits this exact token sequence. We then get word-level timestamps by taking the span of the tokens within a word; Chinese and Japanese, which are written without spaces, are timed at the token level. We normalize by running NFKC normalization, case folding, and punctuation and symbol removal so that the CTC head does not have to emit the elements that are not spoken. The CTC vocabulary is a deterministic mapping of the AED vocabulary with the normalization applied to every token and duplicates merged, which takes it from 16,384 tokens to 14,964 plus the blank. 

\paragraph{Boundary-head mode.} The boundary head is a small dilated convolutional network. It takes as input the sum of an encoder layer output upsampled to 10\ms and a convolution of the log-mel features, and outputs two logits $a_t$ and $b_t$ whose sigmoids predict the probabilities of a word starting or ending on frame $t$ (Appendix~A). A dynamic program then places all word boundaries monotonically. With the CTC word starts and ends $\hat{s}_i$ and $\hat{e}_i$ of the $N$ words as anchors, it picks the starts $s_i$ and ends $e_i$ that maximize
\begin{equation}
\sum_{i=1}^{N} \Big[ \log \sigma(a_{s_i}) + \log \sigma(b_{e_i}) - \lambda \big( |s_i - \hat{s}_i| + |e_i - \hat{e}_i| \big) \Big]
\end{equation}
subject to $s_1 < e_1 \le s_2 < e_2 \le \dots \le s_N < e_N$, a minimum word length and a window around each CTC boundary, where $\lambda$ is a penalty per frame of distance from the CTC boundary. We chose $\lambda$, the window and the minimum word length on held-out LibriSpeech speakers \citep{Panayotov_2015}. In ASR+TS on Buckeye, the boundary head lowers the word boundary error of \texttt{cohere-transcribe-2.0} from 32.7\ms in CTC mode to 19.7\ms (Table~\ref{tab:ts-mbe}).

\paragraph{Related work.} There are various methods to perform ASR+TS and FA, including forced alignment with hidden Markov model or CTC acoustic models and alignment from the attention of an encoder-decoder model. Forced aligners time a known transcript: the Montreal Forced Aligner (MFA) \citep{McAuliffe_2017} with Kaldi acoustic models, and CTC segmentation \citep{kurzinger2020ctcsegmentationlargecorporagerman}, the NeMo Forced Aligner \citep{rastorgueva23_interspeech} and MMS-FA \citep{pratap2023scalingspeechtechnology1000} from the posteriors of a CTC model. Whisper predicts segment timestamps quantized to 20\ms, but the model itself predicts no word timestamps \citep{radford2022robustspeechrecognitionlargescale}, and CrisperWhisper \citep{wagner2024crisperwhisperaccuratetimestampsverbatim} adds them by dynamic time warping on the decoder's cross-attention, with an adjusted tokenizer. Many ASR+TS systems prefer to use a separate forced alignment model: for example, WhisperX \citep{bain2023whisperxtimeaccuratespeechtranscription} aligns Whisper's transcript with a separate phoneme recognition model, and Qwen3-ASR pairs its ASR models with a non-autoregressive aligner, Qwen3-ForcedAligner \citep{shi2026qwen3asrtechnicalreport}. Concurrently with our work, \texttt{NVIDIA-Nemotron-3.5-Transcribe-30B-A4B} predicts word timestamps with a separate CTC head of two transformer layers, on encoder states upsampled to a 40\ms grid \citep{nvidia2026nemotron35transcribetechnicalreport}. Like our CTC mode, the head is trained on the frozen ASR encoder and force-aligns the generated transcript using the shared encoder forward pass, but it is trained with plain CTC, and Nemotron has no counterpart to our boundary head.

The closest approaches to our boundary head are those that refine a coarse forced alignment with a local boundary classifier -- an established idea in phonetic segmentation, where \citet{Toledano_2003} refine each phone boundary of an HMM forced alignment with a classifier. \citet{chen23c_interspeech} train a frame-level word timing classifier that takes as input filterbank features and encoder outputs of an end-to-end ASR model, and add label priors \citep{zeyer2021doesctcresultpeaky} to its CTC loss to make the alignments less peaky, a problem we instead address with Bayes-risk CTC (Section~2.3.2).

\subsection*{2.3 Training methodology}

Our models are trained from scratch in just two stages. In the first stage, the model learns to perform multilingual speech recognition and in the second we freeze the ASR weights and train the timestamp heads.

\subsubsection*{2.3.1 ASR training}

The first stage uses large-scale supervised speech and transcript data in the vein of Whisper \citep{radford2022robustspeechrecognitionlargescale} and OWSM \citep{peng2023reproducingwhisperstyletrainingusing}. The transcript targets are designed to be as close to written form text as possible.

The decoder sees a short text prompt of special tokens in order to condition the model's behavior. These models do not support unstructured prompting or instruction following. In order to train the \texttt{language=auto} mode, we randomly replace the explicit language token with a loss-masked \texttt{<unklang>} token in the language token slot 10\% of the time. Early in development, we experimented with predicting the language token explicitly before ASR decoding, but found that this degraded quality and resulted in more catastrophic failures because the model found it harder to recover if it made an incorrect language prediction at the start of decoding.

Some ASR applications require verbatim transcripts -- particularly for legal and compliance use cases -- but for others, such as dictation, users generally prefer to see a cleaned-up transcript. In order to train the \texttt{transcript\_mode=verbatim|clean} modes, we collected data with and without stutters, false starts and filler words (`um', `uh', etc.) and asked the model to produce a different transcript depending on the mode it runs in. In this way, the model learns to omit these disfluencies when decoding in \texttt{transcript\_mode=clean}. 

During this first stage of training, we train with cross-entropy on transcript targets with an auxiliary CTC encoder head in order to give the model basic text-audio alignment understanding. After this first stage, it is already possible to run the model in CTC timestamping mode and these predictions are already robust under noise (Section~3.2) at this point, albeit with worse starting accuracy.

\subsubsection*{2.3.2 Timestamp training}

Since the second stage freezes the encoder and decoder, the ASR quality is unchanged after the first stage. We train the two heads separately, in all 14 languages the model supports, with word-level timestamp supervision for a small subset of the ASR training data: just 15k hours. We do not train on TIMIT \citep{timit1993}, Buckeye \citep{Pitt_2005}, FluencyBank \citep{Romana_2024}, DoReCo \citep{seifart2024doreco} or IFA \citep{son01_eurospeech}, the corpora we evaluate timestamps on in Section~3.2, nor tune or select any parameters on any of their splits, validation or test. Appendix~A lists the settings.

\paragraph{CTC head.} After the first stage of training, the CTC-trained head produces peaky alignments \citep{zeyer2021doesctcresultpeaky}, meaning each token has its probability mass concentrated on just a small number of frames. Viterbi decoding makes this worse since it selects the single best path and uses that as the predicted alignment. In stage two, we therefore train the head with Bayes-risk CTC \citep{tian2023bayesriskctccontrollable}. Intuitively, plain CTC is indifferent to when tokens are emitted as long as they appear in the right order, whereas Bayes-risk CTC shifts the model's probability mass onto valid alignments whose first and last tokens for each word land on the target word boundaries. Concretely, let $\mathcal{B}$ be the CTC collapse function, which merges repeated tokens and removes blanks, so that $\mathcal{B}^{-1}(y)$ is the set of frame-level paths $\pi$ that collapse to the token sequence $y$. Instead of giving every path in $\mathcal{B}^{-1}(y)$ the same weight, Bayes-risk CTC weights each by $\exp(-\beta\, C(\pi))$, where $C(\pi)$ is the total distance in encoder frames between the word starts and ends that $\pi$ implies and the target word times. We minimize
\begin{equation}
\mathcal{L} = -\log \sum_{\pi \in \mathcal{B}^{-1}(y)} p(\pi \mid x, y)\, \exp(-\beta\, C(\pi)),
\end{equation}
where $p(\pi \mid x, y)$ is the CTC posterior over alignments for audio $x$. For small $\beta$ the loss approaches the expected boundary error $\beta \sum_{\pi} p(\pi \mid x, y)\, C(\pi)$. The CTC head is trained with this Bayes-risk loss alone -- without a standard CTC recognition loss -- since the head only ever aligns a known transcript. The encoder layer is selected empirically by comparing per-layer timestamp quality from earlier checkpoints against MFA alignments of LibriSpeech, not on any of the evaluation corpora.

\paragraph{Boundary head.} We train the boundary head to predict whether any word is starting or ending independently at each frame, using binary cross-entropy. The targets are soft, $q_t = \max_i \exp\big(-(t - s^*_i)^2/2\big)$ for the starts, which puts a Gaussian with a standard deviation of one frame (10\ms) at each target word start $s^*_i$, and likewise for the ends. The two heads only meet at inference, where the CTC word spans anchor the dynamic program.

\subsection*{2.4 Inference}

We make our model available through an official vLLM Docker image. The architectural choices described above lend themselves to efficient serving: the use of RoPE in the encoder (Section~2.1) enables FlashAttention, while the timestamp heads (Section~2.2) reuse the encoder pass for transcription, avoiding redundant computation. To fully realize these benefits in a high-throughput serving environment, we design our implementation around the execution model of vLLM \citep{kwon2023efficientmemorymanagementlarge}, which serves many requests at once, so the encoder sees batches of audio chunks of different lengths, and work that waits on the GPU, or blocks the CPU, slows every request in flight. Section~2.4.1 describes how the encoder runs on the packed valid frames of such a batch, and Section~2.4.2 how word timestamps are produced without stalling decoding or the API server. Appendix~B covers how long recordings are split into chunks, and Section~2.4.3 batch offline inference outside vLLM. Section~3.3 measures the serving throughput that results.

\subsubsection*{2.4.1 Packed encoder frames}

\begin{figure}[t]
    \centering
    \includegraphics[width=\textwidth]{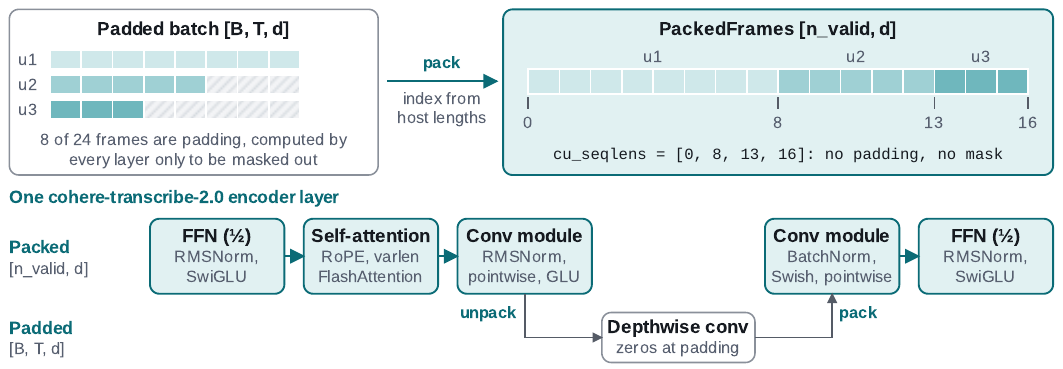}
    \caption{vLLM inference: packed encoder frames in cohere-transcribe-2.0. Top: a padded batch packed into one tensor. Bottom: one encoder layer, which runs on the packed frames except for the depthwise convolution.}
    \label{fig:packed-frames}
    \end{figure}

A padded encoder, as in \texttt{cohere-transcribe-03-2026}, runs every layer on the full $[B, T, d]$ tensor of such a batch and masks the padding in attention, so a padding frame costs as much compute as a frame of speech. The cohere-transcribe-2.0 encoder instead runs on the packed batch: just the valid frames, without padding (Figure~\ref{fig:packed-frames}). After subsampling, the valid frames of all chunks in the batch are gathered into one $[n_{\mathrm{valid}}, d]$ tensor. The index for this gather is built from the chunk lengths on the host, so building it never waits for the GPU. The RMSNorm layers, the merged QKV and output projections, the SwiGLU feed-forward layers and the pointwise convolutions are then matrix multiplications over the $n_{\mathrm{valid}}$ rows only. Attention uses variable-length FlashAttention \citep{dao2022flashattentionfastmemoryefficientexact}: the cumulative chunk lengths (\texttt{cu\_seqlens}) delimit the chunks, so each chunk attends only to itself and no mask tensor is built, and the same index gives the RoPE positions. Only the depthwise convolution needs the time axis: it unpacks the frames with zeros at the padding, convolves and packs again. The packed encoder output splits straight into the per-request encoder states for the decoder's cross-attention. The saving grows with the spread of chunk lengths in a batch.

\subsubsection*{2.4.2 Word timestamps in vLLM}

\begin{figure}[t]
\centering
\includegraphics[width=\textwidth]{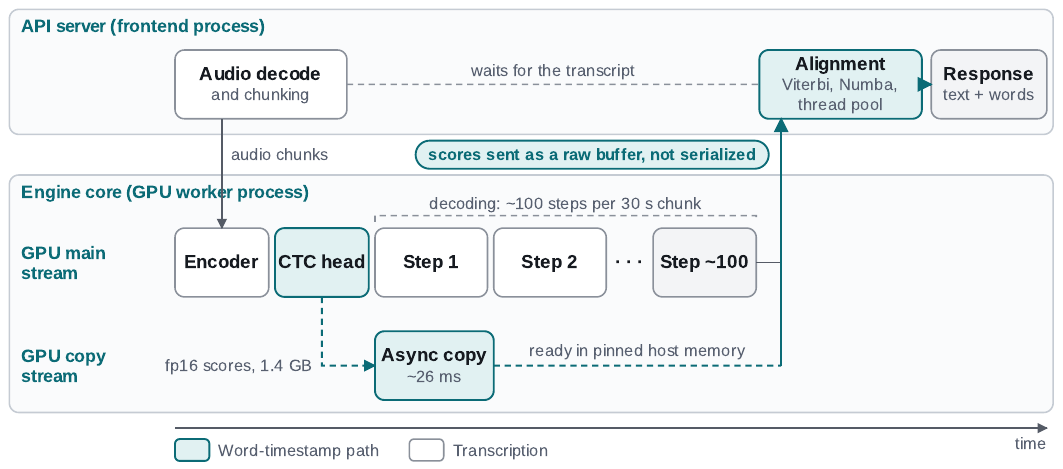}
\caption{vLLM inference: lifecycle of a batch across the API server and engine core, which run as separate processes. The shaded boxes are the word-timestamp path.}
\label{fig:vllm-ts-flow}
\end{figure}

In vLLM, word timestamps come from the CTC mode (Section~2.2), at 80\ms resolution. vLLM serves the model with two processes (Figure~\ref{fig:vllm-ts-flow}). The API server, or frontend, decodes and chunks the audio, can run voice activity detection, detokenizes and returns the responses. The engine core schedules the requests and runs the model on the GPU. With asynchronous scheduling, the engine prepares the next step while the GPU runs the current one, so CPU work in its loop, or a GPU-to-CPU synchronization, stalls every request in flight. The Viterbi forced alignment is CPU work, and it needs the request's full transcript, so it runs in the frontend after decoding. The CTC log-probabilities therefore have to travel from the GPU to the frontend process.

\paragraph{Hiding the log-probability transfer.} The CTC head's output is large: one score per class of the CTC vocabulary for every encoder frame. For a batch of 128 chunks of 30\,s ($T = 375$ frames, $V = 14{,}965$ classes), it takes 2.9\,GB in fp32, three times the weights of \texttt{cohere-transcribe-2.0-nano} (0.9\,GB in bf16) and two-thirds of those of \texttt{cohere-transcribe-2.0} (4.3\,GB). There are two ways to handle this. The worker can send the encoder states that the head reads instead, and the frontend then projects them onto the transcript's tokens and the blank only, once the transcript is known. This makes the transfer 12 to 19 times smaller (the ratio of the CTC vocabulary to the encoder width) but adds a matrix multiplication per request to the frontend, which already does all the CPU work above. We instead run the full projection on the GPU, as a single matrix multiplication, and leave only the alignment to the frontend. To shrink the transfer, the head computes its scores in fp32, subtracting each frame's maximum, and casts them to fp16, which halves it to 1.4\,GB per batch; the frontend converts only the columns of the transcript's tokens and the blank back to fp32 for the alignment. What remains is to keep a transfer of this size off the critical path.

The dependencies leave room to hide this transfer (Figure~\ref{fig:vllm-ts-flow}). The log-probabilities depend only on the encoder output, and the frontend needs them only after decoding has finished. We therefore run the CTC head on the main stream right after the encoder, and issue a non-blocking copy of its scores into pinned host memory on a second CUDA stream, which waits only for the head's output. A CUDA event recorded after the copy marks its completion, while decoding continues on the main stream. A 30\,s chunk of speech takes about 100 decoder steps (our models emit about 3.3 tokens per second of audio on Earnings-22), and under full load a step takes tens of milliseconds. The copy of a full batch takes about 26\ms on an H100 (55\,GB/s from device to pinned host memory), less than one of those steps. The worker polls the event on each step and hands the payload over once the copy is complete. If a request stops, at its end-of-sequence token or its token limit, before its copy has finished, the worker waits on the event at that step, so correctness never depends on timing. Each pinned buffer is freed as soon as its payload reaches the frontend. Against a blocking copy in the encoder step, the asynchronous copy raised throughput with word timestamps by 67\%, and by another 2--3\% on its own stream.

\begin{figure}[t]
\centering
\includegraphics[width=\textwidth]{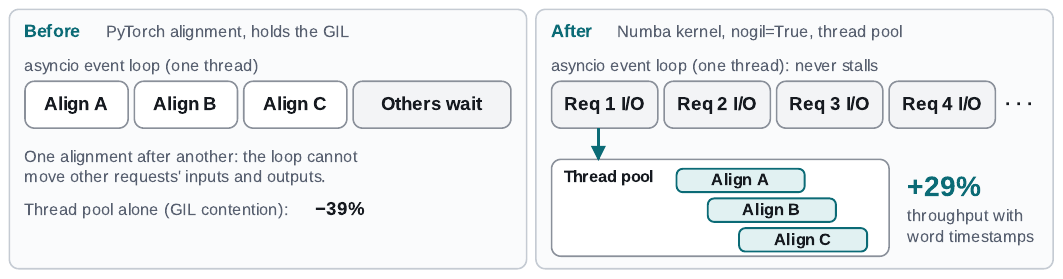}
\caption{vLLM inference: forced alignment in the API server (frontend), before and after the Numba kernel.}
\label{fig:vllm-ts-viterbi}
\end{figure}

\paragraph{Forced alignment off the event loop.} The Viterbi alignment runs in the frontend, which handles all concurrent requests on a single-threaded Python event loop (moving audio, outputs and responses between clients and the engine; Figure~\ref{fig:vllm-ts-viterbi}). For one request the Viterbi alignment is small. As PyTorch code, it was dominated by per-operation overhead and a Viterbi backtracking loop in Python, all holding Python's global interpreter lock (GIL). Run inline, each alignment blocks the event loop. Moved to a thread pool on its own, the threads contend for the GIL, and throughput with timestamps fell by 39\%. We therefore implemented the Viterbi dynamic program and traceback as one Numba kernel compiled with \texttt{nogil=True} \citep{Lam_2015}. The kernel releases the GIL, so alignments run in parallel in a thread pool and the event loop never stalls. This raised throughput with word timestamps by 29\%. The kernel is compiled at server startup, so the first request does not pay for it.

\subsubsection*{2.4.3 Batch offline inference}

For batch offline inference, users can run the models with \texttt{transformers} \citep{wolf-etal-2020-transformers} or, for the highest throughput at large batch sizes, with \texttt{fast-gpu-asr} \citep{soundsgoodai2026fastgpuasr} via our \texttt{cohere-transcribe-2.0} integration \citep{cohere2026fastgpuasrpr}. Our \texttt{fast-gpu-asr} implementation uses continuous batching to keep decoder slots occupied, FP8 encoder GEMMs, and CUDA graphs with a custom decode-attention kernel.
\section*{3. Results}

We performed extensive evaluation of the cohere-transcribe-2.0 models in order to understand their capabilities and limitations. In particular, we were interested in evaluating quality for ASR, ASR+TS and FA and also the inference efficiency. We present the results of these evaluations in the following sections.

\subsection*{3.1 Speech recognition accuracy}

Our ASR results are summarized in Table~\ref{tab:asr} (full breakdowns in Appendix~C). Unless otherwise stated, our models run with \texttt{language=auto} and in \texttt{transcript\_mode=verbatim}; we report CER for Chinese, Japanese and Korean and WER for all other languages; and all error rates are computed after applying our evaluation text normalizers (Appendix~D) to both reference and hypothesis. The verified third-party leaderboard results, as well as any additional runs we make of these benchmarks, deviate from these default settings since they use the respective leaderboard's protocol.

Appendix~C gives the full ASR results, including a comparison of the verbatim and clean transcription modes (Appendix~C.1) and the difference when decoding with and without the \texttt{<unklang>} token (Appendix~C.1, Table~\ref{tab:lang-mode}).

\begin{table}[t]
\centering
\fontsize{6.5pt}{8pt}\selectfont
\setlength{\tabcolsep}{1.4pt}
\begin{tabular}{@{}lr@{\hspace{4.5pt}}rrrrrr@{\hspace{4.5pt}}r@{\hspace{4.5pt}}rrr@{\hspace{4.5pt}}rrr@{}}
\toprule
 &  & \multicolumn{6}{c}{English short-form} & \shortstack{English\\long-form} & \multicolumn{3}{c}{Multilingual} & \multicolumn{3}{c}{Misc.\ capabilities} \\
\cmidrule(lr){3-8}\cmidrule(lr){9-9}\cmidrule(lr){10-12}\cmidrule(lr){13-15}
Model & \shortstack{Params\\(B)} & \shortstack{HF\\Avg (9)$^{\ddagger}$}$\downarrow$ & \shortstack{HF\\Avg (7)$^{\ddagger}$}$\downarrow$ & EdAcc$\downarrow$ & CHiME-6$\downarrow$ & VITW$\downarrow$ & FFASR$^{\ddagger}$$\downarrow$ & Avg$\downarrow$ & FLEURS$\downarrow$ & Arabic$^{\ddagger}$$\downarrow$ & CS$\downarrow$ & VCB$^{\ddagger}$$\uparrow$ & \shortstack{Nyra\\F1}$\uparrow$ & HB$\downarrow$ \\
\midrule
\multicolumn{15}{l}{\textit{Open models, 1B parameters and above}} \\
\rowcolor{oursrow}cohere-transcribe-2.0 & 2.0 & \textbf{4.97} & \textbf{4.39} & \textbf{11.99} & 13.26 & \textbf{4.86} & \textbf{8.13} & \textbf{7.77} & \textbf{2.99} & \textbf{19.96} & \textbf{7.05} & 87.79 & \textbf{84.65} & \textbf{0.00} \\
ishiki-asr-1.0 \citep{ishikilabs2026ishikiasr10} & 13.3 & 5.02 & 4.42 & 12.17 & 12.36 & 5.17 & 10.34 & 8.80 & n/a & n/a & n/a & 79.76 & 81.65 & 15.02 \\
oruk-fourier-2b$^{\dagger}$ \citep{oruk2026orukfourier2b} & 2.0 & 5.52 & 4.95 & 12.58 & \textbf{11.15} & 6.44 & 11.39 & 8.74 & n/a & n/a & n/a & \textbf{90.01} & 51.06 & 23.37 \\
Musci-ASR \citep{muscires2026musciasr} & 2.0 & 5.70 & 5.15 & 12.91 & 13.21 & 7.14 & 12.81 & 8.73 & 7.74 & \textit{33.43} & 12.73 & 89.88 & 55.33 & 18.82 \\
Nemotron-3.5-Transcribe-30B \citep{nvidia2026nemotron35transcribetechnicalreport} & 33.7 & 6.13 & 5.51 & 13.39 & 17.43 & 7.27 & 18.23 & 8.56 & 5.75 & 37.55 & 19.77 & 85.70 & 83.80 & 45.68 \\
Qwen3-ASR-1.7B \citep{shi2026qwen3asrtechnicalreport} & 2.4 & 6.15 & 5.75 & 13.46 & 14.57 & 7.60 & 13.41 & 8.75 & 6.83 & 33.36 & 20.26 & 86.64 & 52.56 & \textbf{0.00} \\
\rowcolor{oursrow}cohere-transcribe-03-2026 \citep{mack2026coheretranscribe032026} & 2.0 & 6.72 & 6.26 & 14.28 & 16.02 & 7.42 & 15.03 & 14.07 & 5.33 & \textit{29.19} & 17.31 & 79.62 & 73.69 & 48.71 \\
Voxtral-Small-24B \citep{liu2025voxtral} & 24.3 & 7.44 & 6.90 & 18.02 & 16.83 & 8.28 & -- & 24.55 & 6.00 & 34.47 & 26.80 & 88.06 & 7.04 & 64.19 \\
whisper-large-v3 \citep{radford2022robustspeechrecognitionlargescale} & 1.5 & 8.24 & 7.84 & 18.03 & 20.29 & 8.99 & 18.02 & 10.89 & 5.31 & 36.86 & 36.63 & 87.31 & 9.89 & 32.63 \\
\midrule
\multicolumn{15}{l}{\textit{Open models below 1B parameters}} \\
\rowcolor{oursrow}cohere-transcribe-2.0-nano & 0.5 & 5.77 & 5.22 & 12.84 & 14.92 & \textbf{5.57} & \textbf{12.95} & \textbf{8.20} & \textbf{4.51} & \textbf{22.29} & 14.91 & \textbf{86.64} & 84.42 & \textbf{0.61} \\
thewhisper-large-v3-turbo \citep{thestageai2025thewhisperlargev3turbo} & 0.8 & \textbf{5.65} & \textbf{4.96} & \textbf{12.82} & \textbf{13.81} & 6.45 & 14.54 & 9.27 & 4.58 & \textit{24.09} & \textbf{12.97} & 83.13 & 84.35 & 2.58 \\
parakeet-ultra \citep{moondream2026parakeetultra} & 0.6 & 6.56 & 6.05 & 13.76 & 15.27 & 8.61 & -- & 8.83 & n/a & n/a & n/a & 84.41 & 84.36 & 1.06 \\
Rumble-2-Flash \citep{reson82026rumble2flash} & 0.5 & 6.60 & 6.08 & 14.03 & 14.52 & 7.53 & 16.20 & 8.90 & 6.58 & \textit{34.97} & 17.14 & 85.29 & 40.89 & 9.56 \\
parakeet-tdt-0.6b-v3 \citep{sekoyan2025canary1bv2parakeettdt06bv3efficient} & 0.6 & 6.95 & 6.38 & 14.13 & 16.37 & 8.77 & 18.26 & 10.13 & n/a & n/a & n/a & 77.67 & \textbf{85.47} & 1.21 \\
Qwen3-ASR-0.6B \citep{shi2026qwen3asrtechnicalreport} & 0.9 & 7.07 & 6.60 & 15.04 & 15.52 & 9.80 & 16.97 & 9.93 & 11.82 & 42.19 & 21.30 & 80.84 & 71.61 & 1.37 \\
granite-5.0-470m-turboctc \citep{kingsbury2026designibmgranite50} & 0.5 & 7.41 & 6.84 & 17.19 & 17.38 & 9.56 & 15.89 & -- & n/a & n/a & n/a & 58.03 & 9.26 & 2.28 \\
\midrule
\multicolumn{15}{l}{\textit{APIs}} \\
yoob ASR Pro v1 & -- & \textbf{4.47} & \textbf{3.68} & 12.79 & 12.81 & 3.96 & -- & -- & 5.38 & \textit{23.61} & 12.90 & 84.21 & 57.42 & 20.43 \\
Zoom Scribe v2.1 Pro & -- & 4.87 & 4.19 & 12.25 & 11.85 & \textbf{2.83} & -- & -- & n/a & n/a & n/a & 90.82 & 62.94 & 10.17 \\
MAI-Transcribe-2.5 & -- & -- & \textit{4.81} & 12.42 & 14.52 & 3.42 & -- & -- & \textbf{2.38} & \textbf{\textit{19.57}} & \textbf{3.95} & \textit{85.96} & 46.40 & 0.46 \\
Qwen3.1 ASR Flash & -- & -- & \textit{5.15} & 14.29 & 17.58 & 3.92 & -- & -- & 4.81 & \textit{32.24} & 14.79 & \textit{85.56} & 68.07 & -- \\
Voxtral Small Transcribe 3 & -- & 5.89 & 5.31 & 15.37 & 13.96 & 5.39 & -- & -- & 2.80 & \textit{25.72} & 16.32 & 89.47 & 66.81 & 1.37 \\
ElevenLabs Scribe v3 & -- & -- & \textit{5.38} & 12.99 & 21.50 & 4.73 & -- & -- & 2.74 & \textit{24.69} & 5.50 & \textbf{\textit{91.70}} & 81.62 & 0.61 \\
Gemini 3.5 Transcribe & -- & -- & \textit{6.31} & 14.27 & 17.43 & 7.74 & -- & -- & 3.24 & \textit{26.39} & 8.61 & \textit{90.62} & 59.39 & 0.15 \\
OpenAI gpt-transcribe & -- & 6.80 & 6.38 & 15.31 & 14.26 & 7.45 & -- & -- & 3.54 & \textit{23.87} & 7.21 & 90.01 & 42.63 & 0.30 \\
\bottomrule
\end{tabular}
\caption[Speech recognition accuracy]{Speech recognition accuracy across English short-form, English long-form, multilingual and auxiliary benchmarks (WER, \%, unless noted). Both cohere-transcribe-2.0 models lead their size classes across this broad suite, often outperforming much larger, or monolingual competitors. Best result in each section is in \textbf{bold} (APIs are not bolded where an open model is better). Columns marked $^{\ddagger}$ default to published leaderboard values, with our own runs in \textit{italics}; all other columns are our runs (see Table~\ref{tab:run-settings} for run settings). $^{\dagger}$Non-commercial license (CC BY-NC 4.0).

Benchmarks: \textbf{HF Avg 9/7}, Open ASR Leaderboard \citep{srivastav2026openasrleaderboardreproducible} over all nine sets (two hidden) and the seven public sets (Table~\ref{tab:app-hf}); \textbf{EdAcc} \citep{sanabria2023edinburghinternationalaccentsenglish}, accented English; \textbf{CHiME-6} \citep{watanabe2020chime6challengetacklingmultispeakerspeech}, spontaneous far-field speech; \textbf{VITW} \citep{xie2026megaasrinthewild2speechrecognition}, eight acoustic conditions; \textbf{FFASR} \citep{saini2026ffasrbenchmarkingfarfieldautomatic}, Far-field ASR Leaderboard (Table~\ref{tab:app-ffasr}); \textbf{English long-form Avg}, six long-form sets (Table~\ref{tab:app-longform}); \textbf{FLEURS} \citep{conneau2022fleursfewshotlearningevaluation}, 14 languages (CER for ja, ko, zh; Table~\ref{tab:fleurs}); \textbf{Arabic} \citep{wang2024openuniversalarabicasr}, Open Universal Arabic ASR Leaderboard (Table~\ref{tab:app-arabic}); \textbf{CS}, SwitchLingua \citep{xie2025switchlingualargescalemultilingualmultiethnic}, eight code-switching pairs with English (CER for ja, ko, zh; Table~\ref{tab:app-cs}); \textbf{VCB}, VoiceCodeBench \citep{baumgartner2026voicecodebenchevaluatingexactstructuredtoken} entity match (\%, Table~\ref{tab:app-hf}); \textbf{Nyra F1} \citep{nyrahealth2026nyraverbatimspeechbenchmark}, English disfluency F1 (Table~\ref{tab:nyra}); \textbf{HB}, HushBench \citep{udgamlabs2026hushbench} non-speech hallucination rate (\%, Table~\ref{tab:app-hush-lang}).}
\label{tab:asr}
\end{table}

\subsubsection*{3.1.1 English}

\paragraph{Noise and far-field speech.} The Far-field ASR Leaderboard \citep{saini2026ffasrbenchmarkingfarfieldautomatic} evaluated our models independently on unseen data. \texttt{cohere-transcribe-2.0} has the lowest WER on the leaderboard, 8.13\%, ahead of all 65 competing open-weights models, the best of which is \texttt{ishiki-asr-1.0} at 10.34\%. On VITW \citep{xie2026megaasrinthewild2speechrecognition}, which records English speech under eight realistic acoustic conditions, \texttt{cohere-transcribe-2.0} is the most accurate open model we evaluated and to our knowledge, \texttt{cohere-transcribe-2.0-nano}, at 5.57\%, is ahead of all open models with less than 1B parameters.

\paragraph{English long-form.} Across six varied public long-form benchmarks, the two cohere-transcribe-2.0 models are the most accurate open models on average (Table~\ref{tab:app-longform}), and our 2B model places first among open models on the Open ASR long-form Leaderboard, which uses three of these six datasets.

\paragraph{English short-form.} \texttt{cohere-transcribe-2.0} debuts as the top open-weights model on the Open ASR Leaderboard, and third overall behind yoob ASR Pro v1 and Zoom Scribe v2.1 Pro. On a wider set of challenging short-form benchmarks (EdAcc, CHiME-6, VITW, and the hidden-test FFASR leaderboard) for which, when available, we did not train on in-domain splits, we also perform strongly. For a discussion of the Open ASR Leaderboard's test sets and associated training data, please see Appendix~E.

\paragraph{Hallucination.} We fixed the tendency of \texttt{cohere-transcribe-03-2026} to hallucinate on audio without speech, as shown by the HushBench results in Table~\ref{tab:asr}, where the model is run on silence, noise, music and non-verbal sounds \citep{udgamlabs2026hushbench}. A perfect score here is 0.0\% (no hallucination).

\begin{figure}[t]
\centering
\includegraphics[width=\textwidth]{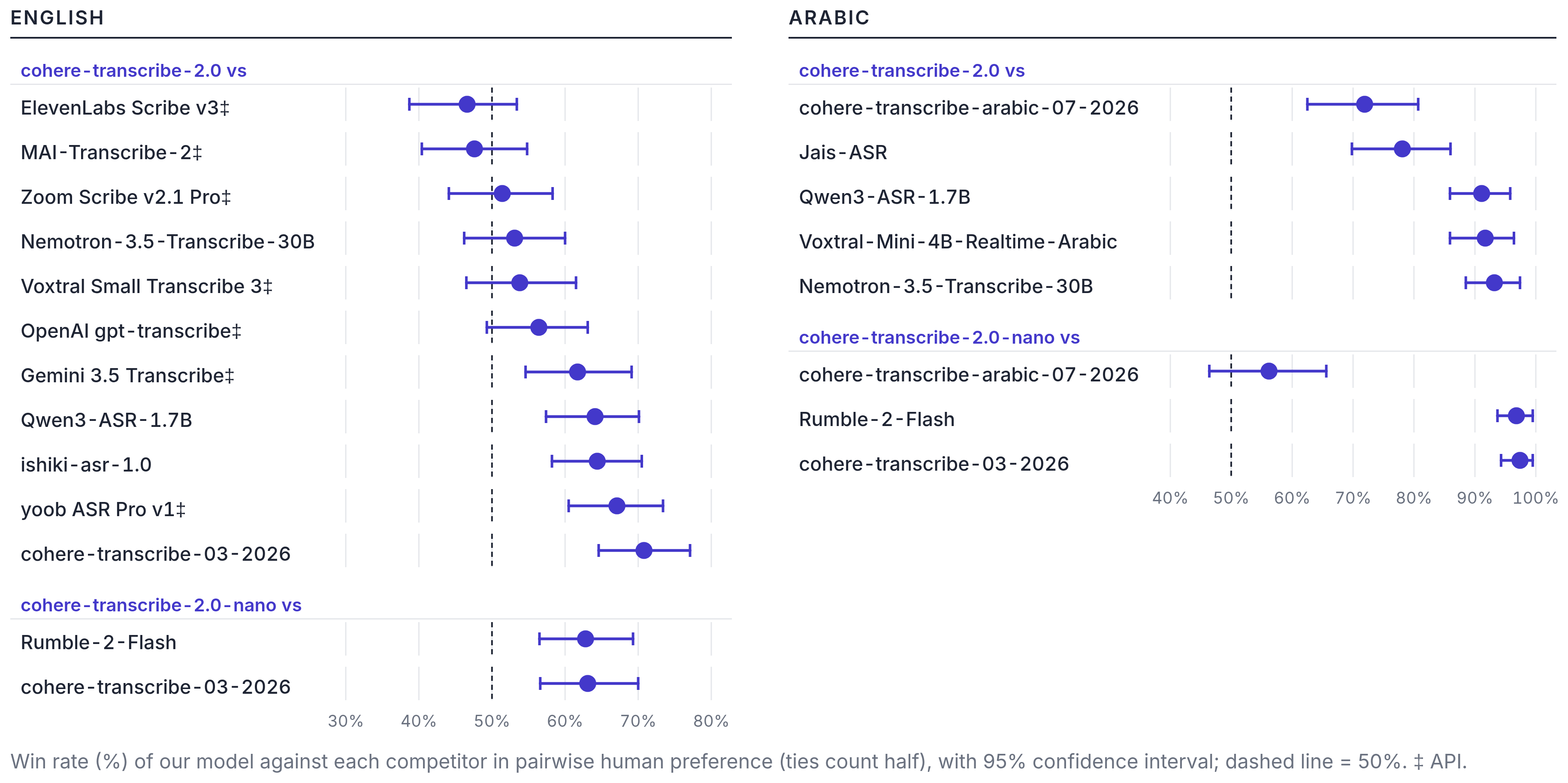}
\caption{Human preference win rates of \texttt{cohere-transcribe-2.0} and \texttt{cohere-transcribe-2.0-nano} against each competitor, in English and Arabic with 95\% confidence intervals. All models are evaluated with the known language passed and, where relevant, punctuation on. \texttt{MAI-Transcribe-2.5} was released on 3 December 2026, shortly before publication, so we report \texttt{MAI-Transcribe-2} results.}
\label{fig:human-eval}
\end{figure}

\paragraph{Human preference evaluation.} In Figure~\ref{fig:human-eval}, we compare our models with competitors in a pairwise human preference evaluation on real-world audio samples across a range of difficulties (see Table~\ref{tab:app-human} for full results). For each audio sample, a trained rater sees the transcripts from two models with model order randomly shuffled and is asked to state a preference between them. All pairs are seen by two people: first by the rater, and then by a separate reviewer. The rating rubric prioritizes, in this order:
\begin{enumerate*}
\item meaning preservation,
\item accuracy of proper nouns, numbers and dates,
\item completeness, meaning no omissions of clearly audible speakers or filler words, and
\item formatting and readability of the transcripts (as a tie-breaker).
\end{enumerate*}
In English, raters prefer \texttt{cohere-transcribe-2.0} to 9 of the 11 models we evaluated, and its win rate is significantly above 50\% against models including \texttt{cohere-transcribe-03-2026} (at 70.8\%), Gemini 3.5 Transcribe, and yoob ASR Pro v1, the model currently at the top of the Open ASR Leaderboard (we also lead Zoom Scribe v2.1 Pro at number two). Against ElevenLabs Scribe v3 and \texttt{MAI-Transcribe-2} we are slightly behind, at 46.6\% and 47.6\%, though the 95\% confidence intervals include 50\% for those two as well as for Zoom Scribe v2.1 Pro.

\subsubsection*{3.1.2 Multilingual}

\paragraph{FLEURS \citep{conneau2022fleursfewshotlearningevaluation}.} Averaged over our 14 supported languages, \texttt{cohere-transcribe-2.0} is the most accurate open model we evaluate by a wide margin, at 2.99\%: the next non-Cohere open model is \texttt{thewhisper-large-v3-turbo} \citep{thestageai2025thewhisperlargev3turbo} at 4.58\%. \texttt{cohere-transcribe-2.0-nano}, at 4.51\%, beats \texttt{cohere-transcribe-03-2026}, at 5.33\%, with a quarter of the parameters. See Table~\ref{tab:fleurs} for a per-language breakdown.

\begin{table}[t]
\centering
\scriptsize
\setlength{\tabcolsep}{2.4pt}
\begin{tabular}{@{}lrrrrrrrrrrrrrrr@{}}
\toprule
 &  & \multicolumn{14}{c}{Language} \\
\cmidrule(lr){3-16}
Model & Avg & en & es & fr & de & it & pt & nl & pl & el & ar & ja & ko & vi & zh \\
\midrule
\multicolumn{16}{l}{\textit{Open models, 1B parameters and above}} \\
\rowcolor{oursrow}cohere-transcribe-2.0 & \textbf{2.99} & 2.98 & 2.06 & \textbf{2.73} & \textbf{2.45} & \textbf{1.21} & 2.57 & \textbf{3.48} & \textbf{2.72} & \textbf{4.05} & \textbf{3.23} & \textbf{2.28} & \textbf{2.28} & \textbf{3.05} & \textbf{6.84} \\
Musci-ASR \citep{muscires2026musciasr} & 7.74 & 3.60 & 3.01 & 4.98 & 4.46 & 2.90 & 4.17 & 7.98 & 13.46 & 30.75 & 9.76 & 6.76 & 2.85 & 5.46 & 8.21 \\
Nemotron-3.5-Transcribe-30B \citep{nvidia2026nemotron35transcribetechnicalreport} & 5.75 & 3.13 & 2.45 & 3.93 & 3.69 & 1.69 & 3.44 & 4.47 & 4.61 & 26.36 & 5.58 & 4.05 & 3.12 & 6.03 & 8.00 \\
Qwen3-ASR-1.7B \citep{shi2026qwen3asrtechnicalreport} & 6.83 & 3.06 & 2.73 & 4.10 & 3.93 & 2.31 & 3.70 & 6.86 & 12.04 & 26.95 & 9.02 & 5.28 & 2.67 & 5.57 & 7.39 \\
\rowcolor{oursrow}cohere-transcribe-03-2026 \citep{mack2026coheretranscribe032026} & 5.33 & 5.54 & 3.32 & 4.29 & 4.05 & 2.50 & 4.18 & 5.64 & 5.25 & 7.86 & 7.27 & 4.05 & 3.78 & 6.26 & 10.68 \\
Voxtral-Small-24B \citep{liu2025voxtral} & 6.00 & \textbf{2.85} & \textbf{1.95} & 2.96 & 2.63 & 1.42 & \textbf{2.27} & 3.86 & 8.27 & 16.13 & 7.87 & 7.85 & 6.75 & 7.70 & 11.47 \\
whisper-large-v3 \citep{radford2022robustspeechrecognitionlargescale} & 5.31 & 3.95 & 2.53 & 5.01 & 3.77 & 2.09 & 3.37 & 5.39 & 4.49 & 11.11 & 9.50 & 4.61 & 2.69 & 8.17 & 7.61 \\
\midrule
\multicolumn{16}{l}{\textit{Open models below 1B parameters}} \\
\rowcolor{oursrow}cohere-transcribe-2.0-nano & \textbf{4.51} & \textbf{3.95} & 2.68 & 4.31 & 3.68 & 1.73 & 3.55 & \textbf{4.80} & 5.44 & \textbf{7.38} & \textbf{4.35} & \textbf{4.17} & \textbf{2.67} & 5.54 & 8.83 \\
thewhisper-large-v3-turbo \citep{thestageai2025thewhisperlargev3turbo} & 4.58 & 4.05 & \textbf{2.55} & \textbf{4.21} & \textbf{3.64} & \textbf{1.68} & \textbf{3.28} & 5.09 & \textbf{4.32} & 9.48 & 5.71 & 4.27 & 2.68 & \textbf{5.18} & 7.96 \\
parakeet-ultra \citep{moondream2026parakeetultra} & n/a & 4.18 & 2.79 & 4.34 & 4.35 & 2.12 & 3.84 & 6.57 & 5.93 & 31.69 & n/a & n/a & n/a & n/a & n/a \\
Rumble-2-Flash \citep{reson82026rumble2flash} & 6.58 & 4.67 & 3.22 & 5.88 & 5.29 & 2.72 & 4.13 & 7.14 & 7.04 & 10.86 & 14.20 & 7.65 & 3.47 & 6.89 & 9.02 \\
parakeet-tdt-0.6b-v3 \citep{sekoyan2025canary1bv2parakeettdt06bv3efficient} & n/a & 4.84 & 3.43 & 4.81 & 5.01 & 2.75 & 4.60 & 7.49 & 7.14 & 34.76 & n/a & n/a & n/a & n/a & n/a \\
Qwen3-ASR-0.6B \citep{shi2026qwen3asrtechnicalreport} & 11.82 & 4.11 & 4.35 & 6.97 & 6.43 & 4.98 & 5.91 & 13.98 & 24.44 & 48.13 & 17.99 & 8.50 & 3.28 & 8.68 & \textbf{7.73} \\
granite-5.0-470m-turboctc \citep{kingsbury2026designibmgranite50} & n/a & 4.60 & 3.99 & 6.01 & 4.98 & 3.33 & 6.42 & n/a & n/a & n/a & n/a & 5.00 & n/a & n/a & n/a \\
\midrule
\multicolumn{16}{l}{\textit{APIs}} \\
yoob ASR Pro v1 & 5.38 & 3.15 & 2.17 & 3.53 & 3.31 & 1.70 & 3.17 & 3.85 & 3.70 & 25.19 & 5.50 & 6.05 & 2.66 & 4.24 & 7.09 \\
Zoom Scribe v2.1 Pro & n/a & 2.80 & n/a & n/a & n/a & n/a & n/a & n/a & n/a & n/a & n/a & n/a & n/a & n/a & n/a \\
MAI-Transcribe-2.5 & \textbf{2.38} & 2.39 & 1.56 & \textbf{2.15} & 2.31 & \textbf{0.85} & 1.85 & \textbf{2.82} & \textbf{1.60} & \textbf{2.97} & 3.28 & 1.65 & 2.08 & \textbf{2.28} & 5.46 \\
Qwen3.1 ASR Flash & 4.81 & \textbf{1.64} & \textbf{1.01} & 3.14 & 3.61 & 1.44 & \textbf{1.46} & 5.88 & 6.59 & 21.39 & 8.42 & \textbf{0.89} & \textbf{1.77} & 4.85 & \textbf{5.18} \\
Voxtral Small Transcribe 3 & 2.80 & 2.44 & 1.59 & 2.27 & \textbf{2.18} & 0.88 & 1.96 & 3.07 & 2.09 & 3.54 & 3.90 & 2.63 & 2.50 & 3.39 & 6.72 \\
ElevenLabs Scribe v3 & 2.74 & 2.49 & 1.66 & 2.62 & 2.32 & 1.15 & 2.48 & 2.97 & 2.06 & 3.72 & 4.08 & 2.16 & 2.18 & 2.44 & 6.09 \\
Gemini 3.5 Transcribe & 3.24 & 2.86 & 1.72 & 3.19 & 2.69 & 0.91 & 2.14 & 3.57 & 2.84 & 6.20 & 3.75 & 3.15 & 2.48 & 2.49 & 7.33 \\
OpenAI gpt-transcribe & 3.54 & 2.94 & 2.02 & 3.47 & 2.98 & 1.52 & 2.95 & 3.81 & 3.01 & 4.64 & 4.95 & 3.84 & 2.53 & 3.55 & 7.35 \\
\bottomrule
\end{tabular}
\caption{FLEURS \citep{conneau2022fleursfewshotlearningevaluation} measures multilingual speech recognition on read Wikipedia sentences. Results by language (WER, \%; CER for ja, ko and zh). Our runs. See Appendix~D for details of the evaluation normalizers. Best result in each section is in \textbf{bold} (APIs are not bolded where an open model is better).}
\label{tab:fleurs}
\end{table}

\paragraph{Arabic.} On the Open Universal Arabic ASR Leaderboard \citep{wang2024openuniversalarabicasr}, \texttt{cohere-transcribe-2.0} averages 19.96\% and \texttt{cohere-transcribe-2.0-nano} 22.29\%, the two lowest WERs of any open model whose license allows commercial use, followed by \texttt{Jais-ASR} \citep{jaisasr2026} at 22.82\%. The one open model ahead of ours is \texttt{Sirocco-ASR-v1} \citep{ai71_sirocco_asr_v1_2026}, at 19.34\%. Both our models are ahead of \texttt{cohere-transcribe-arabic-07-2026}, at 24.19\%, meaning we can now deploy a single model for all languages. This benchmark does not accept closed model submissions. In our own runs, \texttt{cohere-transcribe-2.0} is more accurate than every API we evaluated except \texttt{MAI-Transcribe-2.5}, at 19.57\%. See Table~\ref{tab:app-arabic} for the full results.

\paragraph{Human evaluation.} As shown in Figure~\ref{fig:human-eval}, in Arabic \texttt{cohere-transcribe-2.0} wins 71.9\% against \texttt{cohere-transcribe-arabic-07-2026} and 78--93\% against the open models we evaluated. With limited Arabic annotator capacity, we prioritized getting comparisons against open competitors rather than APIs. We were unable to include \texttt{Sirocco-ASR-v1}, as it was released on 1 December 2026, which was too late to run these evaluations.
\texttt{cohere-transcribe-2.0-nano} beats our previous 2B releases across all nine languages for which we have trained annotators (full results in Table~\ref{tab:app-human}).

\paragraph{Code-switching.} On SwitchLingua \citep{xie2025switchlingualargescalemultilingualmultiethnic}, a benchmark with eight (X, en) language pairs, \texttt{cohere-transcribe-2.0} is the most accurate open model, at 7.05\%, significantly ahead of the next, \texttt{Musci-ASR}, at 12.73\%. The nano model has more than double the code-switching error rate of the 2B model despite being trained on the same data mix. We did not explicitly train for code-switching, so we would expect targeted fine-tuning to improve this capability. See Table~\ref{tab:app-cs} for more details.

\subsection*{3.2 ASR+TS and FA results}

Table~\ref{tab:ts-suite} uses FA-Bench's word timestamp F1 at 20\ms, \Fone{20} \citep{chu2026fabenchbenchmarkphonewordlevel}. This metric scores each word's start and end as separate timestamps, and a timestamp is a hit when its word matches the reference and it lies within 20\ms of the reference time. In ASR+TS, misrecognized, missing and inserted words cannot score hits and are penalized for both the word start and end, so scores are generally lower for ASR+TS than for FA. Our models top the independently verified FA-Bench leaderboard, although only because Olewave's own model Olign is unranked, and lead the independently verified Nyra Speech Timing Benchmark from nyra labs by mean \Fone{50} in both FA and ASR+TS (see the final two columns of Table~\ref{tab:ts-suite}, and Appendix~A). 

For the other columns, we score TIMIT core test \citep{timit1993} and Buckeye test \citep{Pitt_2005} using FA-Bench's splits -- clean, under our white-noise sweep (30 to $-5$\,dB SNR), and under six levels of real-room reverberation using impulse responses from the variable-acoustics room Arni \citep{Prawda_2022} and the ACE Challenge corpus \citep{Eaton_2016}. We use stuttered speech from FluencyBank \citep{Romana_2024}, as the Nyra Speech Timing Benchmark selects it \citep{nyrahealth2026nyraspeechtimingbenchmark}, spontaneous English and French from DoReCo \citep{seifart2024doreco,schiborr2024englishdoreco,avanzi2024frenchdoreco} and Dutch from the IFA corpus \citep{son01_eurospeech}. We report both timestamp modes, since our vLLM integration and API serve the CTC mode today. 

\begin{table}[t]
\centering
\scriptsize
\setlength{\tabcolsep}{3pt}
\begin{tabular}{lrrrrrrrrrrrr}
\toprule
 & \multicolumn{3}{c}{TIMIT} & \multicolumn{3}{c}{Buckeye} & FluencyBank & \multicolumn{2}{c}{DoReCo} & IFA & \multicolumn{2}{c}{Benchmarks} \\
\cmidrule(lr){2-4}\cmidrule(lr){5-7}\cmidrule(lr){8-8}\cmidrule(lr){9-10}\cmidrule(lr){11-11}\cmidrule(lr){12-13}
Model & clean & noise & reverb. & clean & noise & reverb. & stuttering & en & fr & nl & FA-Bench & Nyra \\
 & \Fone{20}$\uparrow$ & \Fone{20}$\uparrow$ & \Fone{20}$\uparrow$ & \Fone{20}$\uparrow$ & \Fone{20}$\uparrow$ & \Fone{20}$\uparrow$ & \Fone{20}$\uparrow$ & \Fone{20}$\uparrow$ & \Fone{20}$\uparrow$ & \Fone{20}$\uparrow$ & \Fone{20}$\uparrow$ & \Fone{50}$\uparrow$ \\
\midrule
\multicolumn{13}{l}{\textbf{ASR+TS}} \\
\multicolumn{13}{l}{\textit{Open models}} \\
\rowcolor{oursrow}cohere-transcribe-2.0, boundary head & \textbf{73.9} & 64.3 & 66.9 & 66.1 & 54.0 & 58.8 & 55.3 & \textbf{53.6} & \textbf{60.5} & \textbf{63.9} & 68.3 & \textbf{80.4} \\
\rowcolor{oursrow}cohere-transcribe-2.0-nano, boundary head & 73.6 & \textbf{64.9} & \textbf{68.6} & \textbf{66.9} & \textbf{54.7} & \textbf{60.4} & \textbf{55.9} & 52.2 & 58.7 & 62.3 & \textbf{68.5} & 80.1 \\
\rowcolor{oursrow}cohere-transcribe-2.0, CTC mode & 41.8 & 37.6 & 39.4 & 36.7 & 31.9 & 34.2 & 39.2 & 32.3 & 37.6 & 38.5 & 38.9 & 65.4 \\
\rowcolor{oursrow}cohere-transcribe-2.0-nano, CTC mode & 40.9 & 37.2 & 38.7 & 38.2 & 33.1 & 35.3 & 38.1 & 31.0 & 35.0 & 37.4 & 39.2 & 64.2 \\
CrisperWhisper 2.0$^{\dagger}$ \citep{wagner2026transcriptionpolicylatentvariable} & 47.6 & 31.6 & 36.7 & 49.3 & 27.6 & 30.7 & 35.1 & 23.1 & 18.8 & 35.6 & 44.6 & 54.5 \\
Granite Speech 4.1 Plus \citep{ibmgranite2026granitespeech41plus,Fan_2026} & 60.1 & 54.9 & 44.9 & 45.1 & 36.8 & 29.4 & 12.8 & 35.9 & 23.4 & n/a & 48.9 & 49.6 \\
Qwen3-ASR + Qwen3-ForcedAligner \citep{shi2026qwen3asrtechnicalreport} & 40.8 & 26.6 & 29.6 & 40.5 & 25.2 & 28.1 & 36.4 & 31.2 & 34.6 & n/a & 38.8 & 57.3 \\
Nemotron-3.5-Transcribe-30B \citep{nvidia2026nemotron35transcribetechnicalreport} & 20.9 & 18.4 & 17.4 & 30.1 & 23.9 & 26.2 & 22.4 & 19.3 & 27.6 & 24.5 & 24.7 & 26.5 \\
Whisper large-v3 + WhisperX \citep{radford2022robustspeechrecognitionlargescale,bain2023whisperxtimeaccuratespeechtranscription} & 29.3 & 21.1 & 16.5 & 21.0 & 14.6 & 13.3 & 18.4 & 20.3 & 11.4 & 23.5 & 23.4 & 25.9 \\
Parakeet-TDT-0.6B-v3 \citep{sekoyan2025canary1bv2parakeettdt06bv3efficient,xu2023efficientsequencetransductionjointly} & 17.0 & 15.2 & 14.6 & 15.6 & 13.6 & 14.8 & 12.9 & 13.8 & 14.2 & 15.8 & 16.4 & 16.2 \\
\midrule
\multicolumn{13}{l}{\textit{APIs}} \\
Olign v1 & \textbf{80.4} & 55.5 & 47.7 & \textbf{70.2} & 47.6 & 41.3 & 35.4 & 48.7 & n/a & n/a & \textbf{71.2} & 70.1 \\
MAI-Transcribe-2.5 & 62.7 & 57.6 & 56.3 & 60.1 & 47.3 & 47.7 & 46.8 & 48.3 & 58.8 & 56.6 & 60.2 & 74.4 \\
Google Chirp 2 & 48.8 & 42.1 & 44.1 & 49.2 & 38.0 & 42.8 & 45.8 & 39.2 & 46.5 & 47.5 & 48.6 & 66.6 \\
Modulate Velma-2 English VFast & 30.5 & 27.0 & 29.3 & 29.7 & 24.6 & 24.8 & 20.2 & 23.4 & n/a & n/a & 29.5 & 39.1 \\
ElevenLabs Scribe v2 & 32.2 & 29.1 & 28.7 & 28.8 & 24.9 & 24.1 & 28.3 & 27.9 & 35.1 & 31.1 & 28.1 & 32.7 \\
\specialrule{\lightrulewidth}{\aboverulesep}{1pt}\specialrule{\lightrulewidth}{0pt}{\belowrulesep}
\multicolumn{13}{l}{\textbf{FA}} \\
\multicolumn{13}{l}{\textit{Open models}} \\
\rowcolor{oursrow}cohere-transcribe-2.0, boundary head & \textbf{75.1} & 67.8 & 68.0 & 70.3 & 60.9 & 63.2 & 58.2 & 64.3 & \textbf{66.4} & \textbf{71.4} & 71.0 & 83.1 \\
\rowcolor{oursrow}cohere-transcribe-2.0-nano, boundary head & \textbf{75.1} & \textbf{69.3} & \textbf{70.5} & 71.0 & \textbf{62.1} & \textbf{65.2} & 59.2 & 64.3 & 65.7 & 70.3 & \textbf{71.4} & \textbf{83.4} \\
\rowcolor{oursrow}cohere-transcribe-2.0, CTC mode & 42.6 & 40.6 & 40.3 & 39.2 & 37.0 & 36.9 & 41.3 & 40.0 & 41.5 & 42.6 & 40.7 & 67.7 \\
\rowcolor{oursrow}cohere-transcribe-2.0-nano, CTC mode & 41.9 & 40.8 & 40.0 & 41.0 & 39.3 & 38.9 & 40.3 & 39.5 & 40.0 & 42.0 & 41.3 & 67.1 \\
nyra-FA$^{\dagger}$ \citep{wagner2026noiserobustforcedalignmentspontaneous} & 68.4 & 53.8 & 45.9 & \textbf{73.1} & 54.4 & 49.5 & 60.0 & 60.4 & n/a & n/a & 68.8 & 78.8 \\
PocketSphinx \citep{Huggins_Daines_2006} & 64.6 & 43.1 & 41.9 & 72.7 & 42.9 & 47.1 & 47.4 & 62.5 & 59.8 & 61.0 & 64.8 & 68.7 \\
MFA 3.4 \citep{McAuliffe_2017} & 68.7 & 42.9 & 47.5 & 70.7 & 37.6 & 41.5 & 50.4 & \textbf{66.4} & 61.0 & 49.1 & 65.8 & 69.6 \\
BFA 2.1 \citep{rehman2026bfamultilingualneuralforced} & 68.4 & 46.5 & 39.8 & 61.4 & 41.3 & 35.4 & 36.2 & 52.5 & 49.2 & 55.9 & 59.8 & 64.7 \\
FuseAlign \citep{vaidya2026fusealignforcedalignmentwild,zyphra2026fusealign} & 47.3 & 47.9 & 39.3 & 54.6 & 53.5 & 43.6 & \textbf{75.9} & 52.1 & 46.7 & 53.7 & 50.4 & 82.1 \\
Qwen3-ForcedAligner \citep{shi2026qwen3asrtechnicalreport} & 41.6 & 26.9 & 31.0 & 42.6 & 26.8 & 32.1 & 36.0 & 38.9 & 39.4 & n/a & 40.2 & 57.9 \\
MMS-FA$^{\dagger}$ \citep{pratap2023scalingspeechtechnology1000} & 35.3 & 33.1 & 33.9 & 34.4 & 31.2 & 27.9 & 25.4 & 32.1 & 30.3 & 36.2 & 34.5 & 47.0 \\
WhisperX aligner \citep{bain2023whisperxtimeaccuratespeechtranscription} & 28.0 & 22.2 & 21.0 & 28.1 & 21.0 & 18.9 & 25.0 & 28.2 & 17.8 & 30.3 & 27.1 & 32.9 \\
\midrule
\multicolumn{13}{l}{\textit{APIs}} \\
Olign v1 & \textbf{82.4} & 57.9 & 49.1 & \textbf{77.5} & 54.5 & 45.5 & 39.5 & 63.5 & n/a & n/a & \textbf{75.9} & 73.2 \\
ElevenLabs Cue & 32.1 & 31.7 & 29.1 & 31.8 & 31.1 & 27.3 & 31.1 & 37.0 & 40.3 & 35.9 & 29.5 & 32.9 \\
\bottomrule
\end{tabular}
\caption{Word timestamp \Fone{20} (\%) using FA-Bench's scorer (Section~3.2), alongside the FA-Bench leaderboard headline score (Table~\ref{tab:ts-fabench}) and Nyra mean \Fone{50} (Table~\ref{tab:ts-nyra}). Noise averages white noise from 30 to $-5$\,dB SNR, and reverb. averages six levels of real room reverberation (Appendix~A). FluencyBank, FA-Bench, and Nyra use published results where available (Nyra's predictions for FluencyBank) and our runs otherwise, as marked in Tables~\ref{tab:ts-fabench} and~\ref{tab:ts-nyra}; all other columns are our runs. Best result in each section is in \textbf{bold} (APIs are not bolded where an open model is better). $^{\dagger}$Open weights under a non-commercial license.}
\label{tab:ts-suite}
\end{table}

With the boundary head, our models are the best open models in ASR+TS across all test sets and conditions in Table~\ref{tab:ts-suite}. For the FA task, we are ahead of open models on most sets, except in spontaneous and stuttered English (clean Buckeye, DoReCo English and FluencyBank). Olewave's commercial API Olign \citep{olewave2026olign} beats us on clean TIMIT and Buckeye.

\begin{figure}[htbp]
\centering
\includegraphics[width=\textwidth]{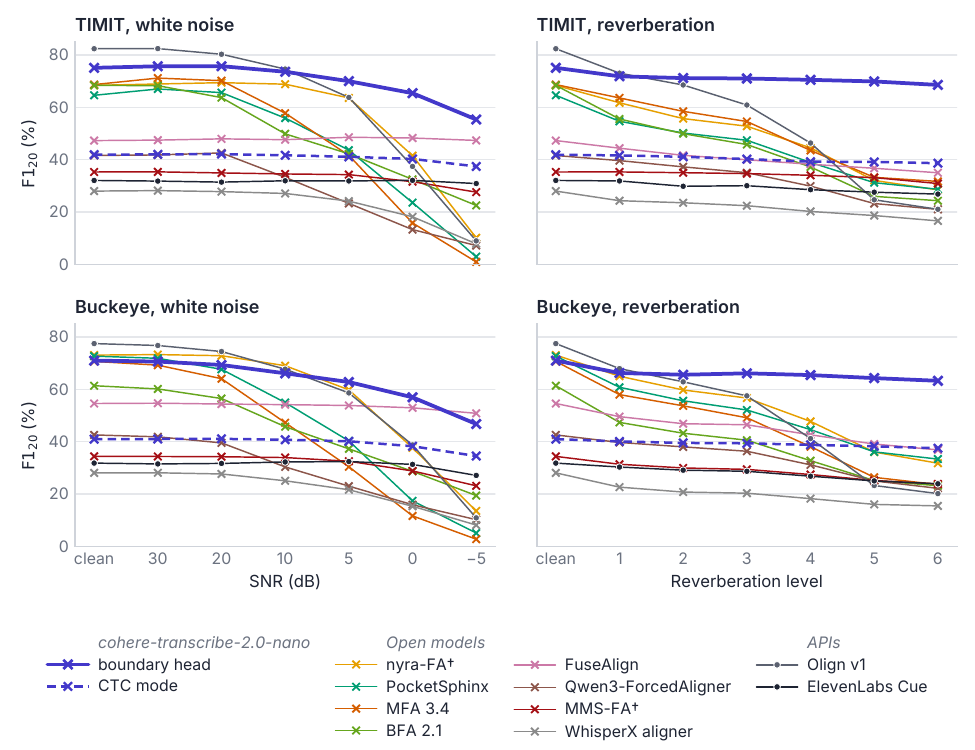}
\caption{Word timestamp \Fone{20} (\%) in FA as the audio degrades, on TIMIT core test and Buckeye test with FA-Bench's scorer. Noise is white noise at each SNR. Reverberation uses measured room impulse responses at six levels (Appendix~A). The noise and reverberation columns of Table~\ref{tab:ts-suite} are the means of these levels. $^{\dagger}$Open weights under a non-commercial license.}
\label{fig:ts-robustness}
\end{figure}

Timestamps are often needed for audio recorded in noisy and reverberant conditions, for example to caption meetings and lectures, to search long calls, or to redact sensitive words, where a misplaced boundary leaves part of the word audible. A known failure mode of many existing ASR+TS and FA systems is that they degrade sharply under strong noise or reverberation, where noise masks the speech and reverberation smears its energy over time in the spectrogram \citep{Purushothaman_2020}. For example, on Buckeye with white noise at 0\,dB several widely used aligners place word boundaries 0.3 to 2.7\,s from the reference on average \citep{wagner2026noiserobustforcedalignmentspontaneous}. Figure~\ref{fig:ts-robustness} breaks the noise and reverberation columns of Table~\ref{tab:ts-suite} down by level, in FA, for \texttt{cohere-transcribe-2.0-nano} and the other aligners. With the boundary head, it still scores 55.4\% on TIMIT and 46.8\% on Buckeye at $-5$\,dB, where no other aligner except FuseAlign reaches 31\%, and 68.6\% and 63.3\% at the strongest reverberation level, where none reaches 37\%. Olign leads our model only in the mildest conditions (down to 10\,dB, and at the mildest reverberation level), and falls to 9 to 21\% at the hardest levels. FuseAlign changes little with the noise level and passes our model only at $-5$\,dB on Buckeye. We leave to future work whether this robustness carries over to speech recorded in reverberant rooms, rather than clean speech convolved with measured impulse responses.

In CTC mode, \Fone{20} is 16 to 33 points lower than with the boundary head, and the mean word boundary error is 6 to 13\ms higher (Table~\ref{tab:ts-mbe}). At the coarser 50\ms tolerance of Nyra, where the 80\ms frame grid is less limiting, CTC mode reaches 65.4\% in ASR+TS -- still ahead of every other open model in Table~\ref{tab:ts-suite}.

\FloatBarrier
\subsection*{3.3 vLLM online inference throughput}

\begin{figure}[t]
    \centering
    \includegraphics[width=0.92\textwidth]{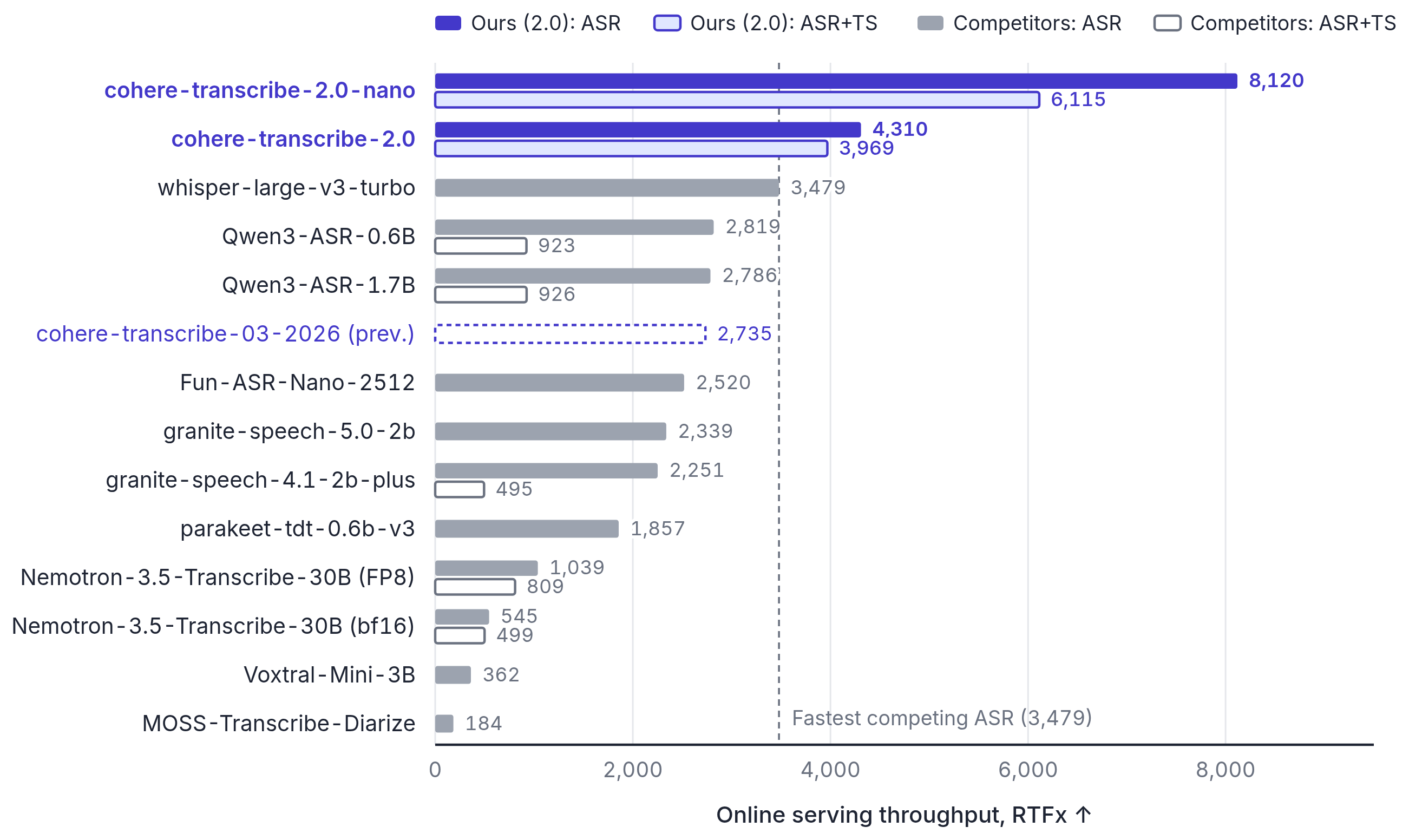}
    \caption{Online serving throughput on vLLM (RTFx, higher is better) for ASR and ASR+TS systems. Full results are in Table~\ref{tab:vllm-rtfx}; see Section~3.3 and Appendix~B for setup details.}
    \label{fig:vllm-rtfx}
    \end{figure}
    
We measure online serving throughput on long audio, with each model served by vLLM and put under load by vLLM's benchmark client (Figure~\ref{fig:vllm-rtfx}; full table in Appendix~B, Table~\ref{tab:vllm-rtfx}).

\paragraph{Setup.} Each model is served on one H100 80GB GPU, with the server limited to 16 vCPUs. A pass sends 128 whole Earnings-22 recordings \citep{delrio2022earnings22practicalbenchmarkaccents,artificialanalysis2026earnings22cleaned} of about 20 minutes each (41.2 hours of audio) at a concurrency of 128, without streaming and with uncapped output except for one model (Appendix~B), and each model's server applies its own long-audio handling. RTFx is the pass's total audio duration divided by its wall-clock time, averaged over up to 8 measured passes on freshly started servers. Competitor models run on unmodified upstream vLLM 0.33 (Nemotron also on vLLM 0.32 with NVIDIA's NeMo vLLM plugin) and ours with the official vLLM Docker image, each with its best settings from a per-model sweep. See Appendix~B for the full details.

\paragraph{Results.} Among the open-weights models we served with vLLM, \texttt{cohere-transcribe-2.0-nano} (8,120 RTFx) and \texttt{cohere-transcribe-2.0} (4,310) lead all competitors, ahead of \texttt{whisper-large-v3-turbo} (3,479), with \texttt{cohere-transcribe-2.0} 1.5$\times$ faster than \texttt{Qwen3-ASR-1.7B} (2,786) and \texttt{cohere-transcribe-2.0-nano} 2.9--4.4$\times$ faster than \texttt{Qwen3-ASR-0.6B} (2,819) and \texttt{parakeet-tdt-0.6b-v3} (1,857). In the most controlled comparison -- identical vLLM build and serving settings against our previous 2B release, \texttt{cohere-transcribe-03-2026} (2,735) -- \texttt{cohere-transcribe-2.0} is 1.58$\times$ faster without timestamps and 1.45$\times$ faster even with word timestamps enabled.

With word timestamps (in 80\ms CTC mode), \texttt{cohere-transcribe-2.0} (3,969) and \texttt{cohere-transcribe-2.0-nano} (6,115) both remain faster than every other model's throughput without timestamps, and are 4.3$\times$ and 6.6$\times$ faster than the fastest competing vLLM timestamp pipeline (\texttt{Qwen3-ASR-1.7B} with \texttt{Qwen3-ForcedAligner}, at 926).

\section*{4. Conclusion}
We present cohere-transcribe-2.0: a model family that sets a new state-of-the-art in ASR, ASR+TS and FA among open-weights models. We demonstrate that a very simple two-stage training recipe is sufficient to achieve state-of-the-art performance on all three tasks when training from scratch. We optimized inference performance at all levels of the stack, including at the model architecture design stage, resulting in highly efficient models that give substantial improvements over the existing Pareto frontier. In addition to timestamps, the models now also decode without an explicit language tag and have the option to switch between clean and verbatim transcripts. By releasing under an open-source license, we hope researchers and developers will build on this work. We have worked with partners and open-source projects across the ecosystem in order to make these models as easy to use and as widely available as possible.

\bibliographystyle{plainnat-trunc}
{\small\sloppy
\bibliography{references}

\begin{thebibliography}{118}
\providecommand{\natexlab}[1]{#1}
\providecommand{\url}[1]{\texttt{#1}}
\expandafter\ifx\csname urlstyle\endcsname\relax
  \providecommand{\doi}[1]{doi: #1}\else
  \providecommand{\doi}{doi: \begingroup \urlstyle{rm}\Url}\fi

\bibitem[Srivastav et~al.(2026)Srivastav, Zheng, Bezzam, Bihan, Koluguri, {\.{Z}}elasko, Majumdar, Moumen, and Gandhi]{srivastav2026openasrleaderboardreproducible}
Vaibhav Srivastav, Steven Zheng, Eric Bezzam, et~al.
\newblock {Open ASR Leaderboard}: Towards reproducible and transparent multilingual and long-form speech recognition evaluation.
\newblock In \emph{Proceedings of Interspeech}, pages 6692--6697, 2026.
\newblock \doi{10.21437/Interspeech.2026-1902}.

\bibitem[Mack et~al.(2026)Mack, Ranjan, Beller-Morales, Venkitesh, and Richemond]{mack2026coheretranscribe032026}
Julian Mack, Ekagra Ranjan, Walter Beller-Morales, Bharat Venkitesh, and Pierre Richemond.
\newblock {cohere-transcribe-03-2026}.
\newblock Hugging Face model card, 2026.
\newblock \doi{10.57967/HF/8653}.

\bibitem[Chu et~al.(2026)Chu, Dong, Tan, Han, Zhou, Fan, Mu, Li, Shetty, Bisht, Qiu, Baali, Singh, and Raj]{chu2026fabenchbenchmarkphonewordlevel}
Wei Chu, Yuanzhe Dong, Ke~Tan, et~al.
\newblock {FA-Bench}: A benchmark for phone- and word-level timestamp accuracy in forced alignment and {ASR} on clean and noisy speech.
\newblock arXiv preprint arXiv:2609.32396, 2026.
\newblock URL \url{https://arxiv.org/abs/2609.32396}.

\bibitem[Wagner(2026)]{nyrahealth2026nyraspeechtimingbenchmark}
Laurin Wagner.
\newblock {Nyra Speech Timing Benchmark}.
\newblock GitHub repository, commit 126afb1, 2026.
\newblock URL \url{https://github.com/nyrahealth/nyra_speech_timing_benchmark/tree/126afb10e4dda556b18bd8d2b1570628d33610ab}.
\newblock Accessed 2026-12-06.

\bibitem[Cassini et~al.(2026)Cassini, Vincent, Lu, Mack, Joshi, and Richemond]{cassini2026coheretranscribearabic072026}
Shaun Cassini, Sebastian Vincent, Xiaolu Lu, et~al.
\newblock {cohere-transcribe-arabic-07-2026}.
\newblock Hugging Face model card, 2026.
\newblock \doi{10.57967/HF/9549}.

\bibitem[Conneau et~al.(2023)Conneau, Ma, Khanuja, Zhang, Axelrod, Dalmia, Riesa, Rivera, and Bapna]{conneau2022fleursfewshotlearningevaluation}
Alexis Conneau, Min Ma, Simran Khanuja, et~al.
\newblock {FLEURS}: Few-shot learning evaluation of universal representations of speech.
\newblock In \emph{Proceedings of the IEEE Spoken Language Technology Workshop (SLT)}, pages 798--805, 2023.
\newblock \doi{10.1109/SLT54892.2023.10023141}.

\bibitem[Sekoyan et~al.(2025)Sekoyan, Koluguri, Tadevosyan, Zelasko, Bartley, Karpov, Balam, and Ginsburg]{sekoyan2025canary1bv2parakeettdt06bv3efficient}
Monica Sekoyan, Nithin~Rao Koluguri, Nune Tadevosyan, et~al.
\newblock {Canary-1B-v2} \& {Parakeet-TDT-0.6B-v3}: Efficient and high-performance models for multilingual {ASR} and {AST}.
\newblock arXiv preprint arXiv:2509.14128, 2025.
\newblock URL \url{https://arxiv.org/abs/2509.14128}.

\bibitem[Rekesh et~al.(2023)Rekesh, Koluguri, Kriman, Majumdar, Noroozi, Huang, Hrinchuk, Puvvada, Kumar, Balam, and Ginsburg]{rekesh2023fastconformerlinearlyscalable}
Dima Rekesh, Nithin~Rao Koluguri, Samuel Kriman, et~al.
\newblock Fast {Conformer} with linearly scalable attention for efficient speech recognition.
\newblock In \emph{Proceedings of the IEEE Automatic Speech Recognition and Understanding Workshop (ASRU)}, pages 1--8, 2023.
\newblock \doi{10.1109/ASRU57964.2023.10389701}.

\bibitem[Su et~al.(2024)Su, Ahmed, Lu, Pan, Bo, and Liu]{su2023roformerenhancedtransformerrotary}
Jianlin Su, Murtadha Ahmed, Yu~Lu, et~al.
\newblock {RoFormer}: Enhanced transformer with rotary position embedding.
\newblock \emph{Neurocomputing}, 568:\penalty0 127063, 2024.
\newblock \doi{10.1016/j.neucom.2023.127063}.

\bibitem[Dao et~al.(2022)Dao, Fu, Ermon, Rudra, and R{\'e}]{dao2022flashattentionfastmemoryefficientexact}
Tri Dao, Dan Fu, Stefano Ermon, Atri Rudra, and Christopher R{\'e}.
\newblock {FlashAttention}: Fast and memory-efficient exact attention with {IO}-awareness.
\newblock In \emph{Advances in Neural Information Processing Systems (NeurIPS)}, volume~35, pages 16344--16359, 2022.
\newblock \doi{10.52202/068431-1189}.

\bibitem[Shazeer(2020)]{shazeer2020gluvariantsimprovetransformer}
Noam Shazeer.
\newblock {GLU} variants improve {Transformer}.
\newblock arXiv preprint arXiv:2002.05202, 2020.
\newblock URL \url{https://arxiv.org/abs/2002.05202}.

\bibitem[Henry et~al.(2020)Henry, Dachapally, Pawar, and Chen]{henry2020querykeynormalizationtransformers}
Alex Henry, Prudhvi~Raj Dachapally, Shubham~Shantaram Pawar, and Yuxuan Chen.
\newblock Query-key normalization for {Transformers}.
\newblock In \emph{Findings of the Association for Computational Linguistics: {EMNLP}}, pages 4246--4253, 2020.
\newblock \doi{10.18653/v1/2020.findings-emnlp.379}.

\bibitem[Zhang and Sennrich(2019)]{zhang2019rootmeansquarelayer}
Biao Zhang and Rico Sennrich.
\newblock Root mean square layer normalization.
\newblock In \emph{Advances in Neural Information Processing Systems (NeurIPS)}, volume~32, 2019.
\newblock URL \url{https://proceedings.neurips.cc/paper_files/paper/2019/hash/1e8a19426224ca89e83cef47f1e7f53b-Abstract.html}.

\bibitem[Ainslie et~al.(2023)Ainslie, Lee-Thorp, de~Jong, Zemlyanskiy, Lebr{\'o}n, and Sanghai]{ainslie2023gqatraininggeneralizedmultiquery}
Joshua Ainslie, James Lee-Thorp, Michiel de~Jong, et~al.
\newblock {GQA}: Training generalized multi-query {Transformer} models from multi-head checkpoints.
\newblock In \emph{Proceedings of the Conference on Empirical Methods in Natural Language Processing (EMNLP)}, pages 4895--4901, 2023.
\newblock \doi{10.18653/v1/2023.emnlp-main.298}.

\bibitem[{SoundsGoodAI}(2026)]{soundsgoodai2026fastgpuasr}
{SoundsGoodAI}.
\newblock {fast-gpu-asr}: High-throughput batched {ASR} for {NVIDIA} {GPUs}.
\newblock GitHub repository, 2026.
\newblock URL \url{https://github.com/SoundsGoodAI/fast-gpu-asr}.
\newblock Accessed 2026-12-06.

\bibitem[Kwon et~al.(2023)Kwon, Li, Zhuang, Sheng, Zheng, Yu, Gonzalez, Zhang, and Stoica]{kwon2023efficientmemorymanagementlarge}
Woosuk Kwon, Zhuohan Li, Siyuan Zhuang, et~al.
\newblock Efficient memory management for large language model serving with {PagedAttention}.
\newblock In \emph{Proceedings of the 29th Symposium on Operating Systems Principles (SOSP)}, pages 611--626, 2023.
\newblock \doi{10.1145/3600006.3613165}.

\bibitem[{Silero Team}(2026)]{silero2026vad}
{Silero Team}.
\newblock {Silero VAD}: pre-trained enterprise-grade voice activity detector ({VAD}), number detector and language classifier.
\newblock GitHub repository, commit 446da2a, 2026.
\newblock URL \url{https://github.com/snakers4/silero-vad/tree/446da2ad95fc90d67a3b12e12ea3f5410b9b3ec4}.
\newblock Accessed 2026-12-05.

\bibitem[Graves et~al.(2006)Graves, Fern{\'a}ndez, Gomez, and Schmidhuber]{Graves_2006}
Alex Graves, Santiago Fern{\'a}ndez, Faustino Gomez, and J{\"u}rgen Schmidhuber.
\newblock Connectionist temporal classification: labelling unsegmented sequence data with recurrent neural networks.
\newblock In \emph{Proceedings of the 23rd International Conference on Machine Learning (ICML)}, pages 369--376, 2006.
\newblock \doi{10.1145/1143844.1143891}.

\bibitem[{Netflix}(2020)]{netflix2020timedtextsubtitletiming}
{Netflix}.
\newblock Timed text style guide: Subtitle timing guidelines.
\newblock Netflix Partner Help Center, 2020.
\newblock URL \url{https://partnerhelp.netflixstudios.com/hc/en-us/articles/360051554394-Timed-Text-Style-Guide-Subtitle-Timing-Guidelines}.
\newblock Accessed 2026-11-27.

\bibitem[Viterbi(1967)]{Viterbi_1967}
A.~Viterbi.
\newblock Error bounds for convolutional codes and an asymptotically optimum decoding algorithm.
\newblock \emph{{IEEE} Transactions on Information Theory}, 13\penalty0 (2):\penalty0 260--269, 1967.
\newblock \doi{10.1109/TIT.1967.1054010}.

\bibitem[Panayotov et~al.(2015)Panayotov, Chen, Povey, and Khudanpur]{Panayotov_2015}
Vassil Panayotov, Guoguo Chen, Daniel Povey, and Sanjeev Khudanpur.
\newblock {LibriSpeech}: An {ASR} corpus based on public domain audio books.
\newblock In \emph{Proceedings of the IEEE International Conference on Acoustics, Speech and Signal Processing (ICASSP)}, pages 5206--5210, 2015.
\newblock \doi{10.1109/ICASSP.2015.7178964}.

\bibitem[McAuliffe et~al.(2017)McAuliffe, Socolof, Mihuc, Wagner, and Sonderegger]{McAuliffe_2017}
Michael McAuliffe, Michaela Socolof, Sarah Mihuc, Michael Wagner, and Morgan Sonderegger.
\newblock {Montreal Forced Aligner}: Trainable text-speech alignment using {Kaldi}.
\newblock In \emph{Proceedings of Interspeech}, pages 498--502, 2017.
\newblock \doi{10.21437/Interspeech.2017-1386}.

\bibitem[K{\"u}rzinger et~al.(2020)K{\"u}rzinger, Winkelbauer, Li, Watzel, and Rigoll]{kurzinger2020ctcsegmentationlargecorporagerman}
Ludwig K{\"u}rzinger, Dominik Winkelbauer, Lujun Li, Tobias Watzel, and Gerhard Rigoll.
\newblock {CTC}-segmentation of large corpora for {German} end-to-end speech recognition.
\newblock In \emph{Speech and Computer (SPECOM)}, Lecture Notes in Computer Science, pages 267--278, 2020.
\newblock \doi{10.1007/978-3-030-60276-5_27}.

\bibitem[Rastorgueva et~al.(2023)Rastorgueva, Lavrukhin, and Ginsburg]{rastorgueva23_interspeech}
Elena Rastorgueva, Vitaly Lavrukhin, and Boris Ginsburg.
\newblock {NeMo Forced Aligner} and its application to word alignment for subtitle generation.
\newblock In \emph{Proceedings of Interspeech}, pages 5257--5258, 2023.
\newblock URL \url{https://www.isca-archive.org/interspeech_2023/rastorgueva23_interspeech.html}.

\bibitem[Pratap et~al.(2024)Pratap, Tjandra, Shi, Tomasello, Babu, Kundu, Elkahky, Ni, Vyas, Fazel-Zarandi, Baevski, Adi, Zhang, Hsu, Conneau, and Auli]{pratap2023scalingspeechtechnology1000}
Vineel Pratap, Andros Tjandra, Bowen Shi, et~al.
\newblock Scaling speech technology to 1,000+ languages.
\newblock \emph{Journal of Machine Learning Research}, 25\penalty0 (97):\penalty0 1--52, 2024.
\newblock URL \url{https://jmlr.org/papers/v25/23-1318.html}.

\bibitem[Radford et~al.(2023)Radford, Kim, Xu, Brockman, McLeavey, and Sutskever]{radford2022robustspeechrecognitionlargescale}
Alec Radford, Jong~Wook Kim, Tao Xu, et~al.
\newblock Robust speech recognition via large-scale weak supervision.
\newblock In \emph{Proceedings of the 40th International Conference on Machine Learning (ICML)}, volume 202 of \emph{Proceedings of Machine Learning Research}, pages 28492--28518, 2023.
\newblock URL \url{https://proceedings.mlr.press/v202/radford23a.html}.

\bibitem[Zusag et~al.(2024)Zusag, Wagner, and Thallinger]{wagner2024crisperwhisperaccuratetimestampsverbatim}
Mario Zusag, Laurin Wagner, and Bernhard Thallinger.
\newblock {CrisperWhisper}: Accurate timestamps on verbatim speech transcriptions.
\newblock In \emph{Proceedings of Interspeech}, pages 1265--1269, 2024.
\newblock \doi{10.21437/Interspeech.2024-731}.

\bibitem[Bain et~al.(2023)Bain, Huh, Han, and Zisserman]{bain2023whisperxtimeaccuratespeechtranscription}
Max Bain, Jaesung Huh, Tengda Han, and Andrew Zisserman.
\newblock {WhisperX}: Time-accurate speech transcription of long-form audio.
\newblock In \emph{Proceedings of Interspeech}, pages 4489--4493, 2023.
\newblock \doi{10.21437/Interspeech.2023-78}.

\bibitem[Shi et~al.(2026)Shi, Wang, Guo, Wang, Zhang, Zhang, Guo, Hao, Xi, Yang, Xu, Zhou, and Lin]{shi2026qwen3asrtechnicalreport}
Xian Shi, Xiong Wang, Zhifang Guo, et~al.
\newblock {Qwen3-ASR} technical report.
\newblock arXiv preprint arXiv:2601.21337, 2026.
\newblock URL \url{https://arxiv.org/abs/2601.21337}.

\bibitem[{NVIDIA}(2026)]{nvidia2026nemotron35transcribetechnicalreport}
{NVIDIA}.
\newblock {Nemotron 3.5 Transcribe} technical report.
\newblock Technical report, 2026.
\newblock URL \url{https://research.nvidia.com/labs/nemotron/files/NVIDIA-Nemotron-3.5-Transcribe-Technical-Report.pdf}.
\newblock Accessed 2026-11-29.

\bibitem[Toledano et~al.(2003)Toledano, Gomez, and Grande]{Toledano_2003}
D.~T. Toledano, L.~A.~Hernandez Gomez, and L.~V. Grande.
\newblock Automatic phonetic segmentation.
\newblock \emph{{IEEE} Transactions on Speech and Audio Processing}, 11\penalty0 (6):\penalty0 617--625, 2003.
\newblock \doi{10.1109/TSA.2003.813579}.

\bibitem[Chen et~al.(2023)Chen, Lin, Wang, He, and Ma]{chen23c_interspeech}
Xianzhao Chen, Yist~Y. Lin, Kang Wang, Yi~He, and Zejun Ma.
\newblock Improving frame-level classifier for word timings with non-peaky {CTC} in end-to-end automatic speech recognition.
\newblock In \emph{Proceedings of Interspeech}, pages 2908--2912, 2023.
\newblock \doi{10.21437/Interspeech.2023-144}.

\bibitem[Zeyer et~al.(2021)Zeyer, Schl{\"u}ter, and Ney]{zeyer2021doesctcresultpeaky}
Albert Zeyer, Ralf Schl{\"u}ter, and Hermann Ney.
\newblock Why does {CTC} result in peaky behavior?
\newblock arXiv preprint arXiv:2105.14849, 2021.
\newblock URL \url{https://arxiv.org/abs/2105.14849}.

\bibitem[Peng et~al.(2023)Peng, Tian, Yan, Berrebbi, Chang, Li, Shi, Arora, Chen, Sharma, Zhang, Sudo, Shakeel, Jung, Maiti, and Watanabe]{peng2023reproducingwhisperstyletrainingusing}
Yifan Peng, Jinchuan Tian, Brian Yan, et~al.
\newblock Reproducing {Whisper}-style training using an open-source toolkit and publicly available data.
\newblock In \emph{Proceedings of the IEEE Automatic Speech Recognition and Understanding Workshop (ASRU)}, pages 1--8, 2023.
\newblock \doi{10.1109/ASRU57964.2023.10389676}.

\bibitem[Garofolo et~al.(1993)Garofolo, Lamel, Fisher, Pallett, Dahlgren, Zue, and Fiscus]{timit1993}
John~S. Garofolo, Lori~F. Lamel, William~M. Fisher, et~al.
\newblock {TIMIT} acoustic-phonetic continuous speech corpus.
\newblock Linguistic Data Consortium, LDC93S1, 1993.
\newblock \doi{10.35111/17GK-BN40}.

\bibitem[Pitt et~al.(2005)Pitt, Johnson, Hume, Kiesling, and Raymond]{Pitt_2005}
Mark~A. Pitt, Keith Johnson, Elizabeth Hume, Scott Kiesling, and William Raymond.
\newblock The {Buckeye} corpus of conversational speech: labeling conventions and a test of transcriber reliability.
\newblock \emph{Speech Communication}, 45\penalty0 (1):\penalty0 89--95, 2005.
\newblock \doi{10.1016/j.specom.2004.09.001}.

\bibitem[Romana et~al.(2024)Romana, Niu, Perez, and Provost]{Romana_2024}
Amrit Romana, Minxue Niu, Matthew Perez, and Emily~Mower Provost.
\newblock {FluencyBank Timestamped}: An updated data set for disfluency detection and automatic intended speech recognition.
\newblock \emph{Journal of Speech, Language, and Hearing Research}, 67\penalty0 (11):\penalty0 4203--4215, 2024.
\newblock \doi{10.1044/2024_JSLHR-24-00070}.

\bibitem[Seifart et~al.(2024)Seifart, Paschen, and Stave]{seifart2024doreco}
Frank Seifart, Ludger Paschen, and Matthew Stave.
\newblock {Language Documentation Reference Corpus (DoReCo) 2.0}.
\newblock Lyon: Laboratoire Dynamique Du Langage (UMR5596, CNRS \& Universit{\'e} Lyon 2), 2024.
\newblock \doi{10.34847/NKL.7CBFQ779}.

\bibitem[van Son et~al.(2001)van Son, Binnenpoorte, van~den Heuvel, and Pols]{son01_eurospeech}
Rob J. J.~H. van Son, Diana Binnenpoorte, Henk van~den Heuvel, and Louis C.~W. Pols.
\newblock The {IFA} corpus: a phonemically segmented {Dutch} ``open source'' speech database.
\newblock In \emph{Proceedings of the 7th European Conference on Speech Communication and Technology (Eurospeech)}, pages 2051--2054, 2001.
\newblock \doi{10.21437/Eurospeech.2001-484}.

\bibitem[Tian et~al.(2023)Tian, Yan, Yu, Weng, Yu, and Watanabe]{tian2023bayesriskctccontrollable}
Jinchuan Tian, Brian Yan, Jianwei Yu, et~al.
\newblock Bayes risk {CTC}: Controllable {CTC} alignment in sequence-to-sequence tasks.
\newblock In \emph{Proceedings of the International Conference on Learning Representations (ICLR)}, 2023.
\newblock URL \url{https://openreview.net/forum?id=Bd7GueaTxUz}.

\bibitem[Lam et~al.(2015)Lam, Pitrou, and Seibert]{Lam_2015}
Siu~Kwan Lam, Antoine Pitrou, and Stanley Seibert.
\newblock {Numba}: a {LLVM}-based {Python} {JIT} compiler.
\newblock In \emph{Proceedings of the Second Workshop on the {LLVM} Compiler Infrastructure in {HPC}}, pages 1--6, 2015.
\newblock \doi{10.1145/2833157.2833162}.

\bibitem[Wolf et~al.(2020)Wolf, Debut, Sanh, Chaumond, Delangue, Moi, Cistac, Rault, Louf, Funtowicz, Davison, Shleifer, von Platen, Ma, Jernite, Plu, Xu, Scao, Gugger, Drame, Lhoest, and Rush]{wolf-etal-2020-transformers}
Thomas Wolf, Lysandre Debut, Victor Sanh, et~al.
\newblock {Transformers}: State-of-the-art natural language processing.
\newblock In \emph{Proceedings of the Conference on Empirical Methods in Natural Language Processing: System Demonstrations}, pages 38--45, 2020.
\newblock \doi{10.18653/v1/2020.emnlp-demos.6}.

\bibitem[Mack(2026)]{cohere2026fastgpuasrpr}
Julian Mack.
\newblock Add {Cohere Transcribe 2.0} runtime support.
\newblock GitHub pull request \#2, SoundsGoodAI/fast-gpu-asr, 2026.
\newblock URL \url{https://github.com/SoundsGoodAI/fast-gpu-asr/pull/2}.
\newblock Opened 2026-12-07.

\bibitem[{Ishiki Labs}(2026)]{ishikilabs2026ishikiasr10}
{Ishiki Labs}.
\newblock {Ishiki-ASR-1.0}.
\newblock Hugging Face model card, revision 902d5c8, 2026.
\newblock URL \url{https://huggingface.co/ishiki-labs/ishiki-asr-1.0}.
\newblock Accessed 2026-12-03.

\bibitem[{oruk}(2026)]{oruk2026orukfourier2b}
{oruk}.
\newblock {oruk-fourier-2b}.
\newblock Hugging Face model card, revision 78609f6, 2026.
\newblock URL \url{https://huggingface.co/oruk/oruk-fourier-2b}.
\newblock Accessed 2026-12-03.

\bibitem[{Musci Research}(2026)]{muscires2026musciasr}
{Musci Research}.
\newblock {Musci-ASR-qwen-1019-hf}.
\newblock Hugging Face model card, revision 90caacb, 2026.
\newblock URL \url{https://huggingface.co/Musci-research/Musci-ASR-qwen-1019-hf}.
\newblock Accessed 2026-12-03.

\bibitem[Liu et~al.(2025)Liu, Ehrenberg, Lo, Denoix, Barreau, Lample, Delignon, Chandu, von Platen, Muddireddy, Gandhi, Ghosh, Mishra, Foubert, Rastogi, Yang, Jiang, Sablayrolles, H{\'e}liou, Martin, Agarwal, Roux, Darcet, Mensch, Bout, Rozi{\`e}re, Monicault, Bamford, Wallenwein, Renaudin, Lanfranchi, Dabert, Chaplot, Mizelle, de~las Casas, Chane-Sane, Fugier, Hanna, Berrada, Delerce, Guinet, Novikov, Martin, Jaju, Ludziejewski, Rute, Chabran, Chudnovsky, Studnia, Barmentlo, Amar, Roberts, Denize, Saxena, Yadav, Khandelwal, Jain, Lavaud, Blier, Zhao, Martin, Saulnier, Gao, Pellat, Guillaumin, Felardos, Dinot, Darrin, Augustin, Seznec, Gupta, Raghuraman, Duchenne, Wang, Saffer, Jacob, Wambergue, Kurylowicz, Chagniot, Stock, Agrawal, Delacourt, Sauvestre, Soletskyi, Vaze, Subramanian, Garg, Dalal, Gandhi, Aithal, Antoniak, Scao, Schueller, Lavril, Robert, Wang, Lacroix, Bewley, Nemychnikova, Paltz, Richard, Li, Marshall, Zhang, Wan, and Tang]{liu2025voxtral}
Alexander~H. Liu, Andy Ehrenberg, Andy Lo, et~al.
\newblock {Voxtral}.
\newblock arXiv preprint arXiv:2507.13264, 2025.
\newblock URL \url{https://arxiv.org/abs/2507.13264}.

\bibitem[{TheStage AI}(2026)]{thestageai2025thewhisperlargev3turbo}
{TheStage AI}.
\newblock {thewhisper-large-v3-turbo}.
\newblock Hugging Face model card, revision 2b945f9, 2026.
\newblock URL \url{https://huggingface.co/TheStageAI/thewhisper-large-v3-turbo}.
\newblock Accessed 2026-12-06.

\bibitem[{Moondream}(2026)]{moondream2026parakeetultra}
{Moondream}.
\newblock {Moondream Parakeet Ultra}.
\newblock Hugging Face model card, revision 73175eb, 2026.
\newblock URL \url{https://huggingface.co/moondream/parakeet-ultra}.
\newblock Accessed 2026-12-03.

\bibitem[{Reson8}(2026)]{reson82026rumble2flash}
{Reson8}.
\newblock {Rumble-2-Flash}.
\newblock Hugging Face model card, revision 95bd5f9, 2026.
\newblock URL \url{https://huggingface.co/Reson8/Rumble-2-Flash}.
\newblock Accessed 2026-12-03.

\bibitem[Kingsbury et~al.(2026)Kingsbury, Saon, Suzuki, Kuo, Fukuda, Thomas, Sunder, and Dekel]{kingsbury2026designibmgranite50}
Brian Kingsbury, George Saon, Masayuki Suzuki, et~al.
\newblock Design of the {IBM Granite 5.0 TurboCTC ASR} model.
\newblock arXiv preprint arXiv:2609.20104, 2026.
\newblock URL \url{https://arxiv.org/abs/2609.20104}.

\bibitem[Sanabria et~al.(2023)Sanabria, Bogoychev, Markl, Carmantini, Klejch, and Bell]{sanabria2023edinburghinternationalaccentsenglish}
Ramon Sanabria, Nikolay Bogoychev, Nina Markl, et~al.
\newblock The {Edinburgh} international accents of {English} corpus: Towards the democratization of {English} {ASR}.
\newblock In \emph{Proceedings of the IEEE International Conference on Acoustics, Speech and Signal Processing (ICASSP)}, pages 1--5, 2023.
\newblock \doi{10.1109/ICASSP49357.2023.10095057}.

\bibitem[Watanabe et~al.(2020)Watanabe, Mandel, Barker, Vincent, Arora, Chang, Khudanpur, Manohar, Povey, Raj, Snyder, Subramanian, Trmal, Yair, Boeddeker, Ni, Fujita, Horiguchi, Kanda, Yoshioka, and Ryant]{watanabe2020chime6challengetacklingmultispeakerspeech}
Shinji Watanabe, Michael Mandel, Jon Barker, et~al.
\newblock {CHiME-6} challenge: Tackling multispeaker speech recognition for unsegmented recordings.
\newblock In \emph{Proceedings of the 6th International Workshop on Speech Processing in Everyday Environments (CHiME)}, pages 1--7, 2020.
\newblock \doi{10.21437/CHiME.2020-1}.

\bibitem[Xie et~al.(2026)Xie, Pang, Zhang, Ye, Hu, Yan, and Miao]{xie2026megaasrinthewild2speechrecognition}
Zhifei Xie, Kaiyu Pang, Haobin Zhang, et~al.
\newblock Mega-{ASR}: Towards in-the-wild$^2$ speech recognition via scaling up real-world acoustic simulation.
\newblock arXiv preprint arXiv:2605.19833, 2026.
\newblock URL \url{https://arxiv.org/abs/2605.19833}.

\bibitem[Saini et~al.(2026)Saini, Bezzam, G{\"o}tz, Milo, Gu{\dh}j{\'o}nsson, Gkanos, Pind, and Nielsen]{saini2026ffasrbenchmarkingfarfieldautomatic}
Shivam Saini, Eric Bezzam, Georg G{\"o}tz, et~al.
\newblock {FFASR}: Benchmarking far-field automatic speech recognition using high-fidelity simulated {RIRs}.
\newblock arXiv preprint arXiv:2609.38897, 2026.
\newblock URL \url{https://arxiv.org/abs/2609.38897}.

\bibitem[Wang et~al.(2025)Wang, Alhmoud, and Alqurishi]{wang2024openuniversalarabicasr}
Yingzhi Wang, Anas Alhmoud, and Muhammad Alqurishi.
\newblock {Open Universal Arabic ASR Leaderboard}.
\newblock In \emph{Proceedings of Interspeech}, pages 1168--1172, 2025.
\newblock \doi{10.21437/Interspeech.2025-184}.

\bibitem[Xie et~al.(2025)Xie, Liu, Bie, Chan, Song, Wang, Chen, and Chen]{xie2025switchlingualargescalemultilingualmultiethnic}
Peng Xie, Xingyuan Liu, Yequan Bie, et~al.
\newblock {SwitchLingua}: The first large-scale multilingual and multi-ethnic code-switching dataset.
\newblock In \emph{Advances in Neural Information Processing Systems (NeurIPS)}, volume~38, pages 56182--56211, 2025.
\newblock \doi{10.52202/085713-1683}.

\bibitem[Baumgartner et~al.(2026)Baumgartner, Tai, Kaelin-Martin, Fan, Debaupte, Wang, and Zhong]{baumgartner2026voicecodebenchevaluatingexactstructuredtoken}
Tyler Baumgartner, Brandon Tai, Lisa Kaelin-Martin, et~al.
\newblock {VoiceCodeBench}: Evaluating exact structured-token recovery in automatic speech recognition.
\newblock arXiv preprint arXiv:2608.28916, 2026.
\newblock URL \url{https://arxiv.org/abs/2608.28916}.

\bibitem[{Nyra Health}(2026)]{nyrahealth2026nyraverbatimspeechbenchmark}
{Nyra Health}.
\newblock {Nyra Verbatim Speech Benchmark}.
\newblock GitHub repository, commit 8a12969, 2026.
\newblock URL \url{https://github.com/nyrahealth/nyra_verbatim_speech_benchmark/tree/8a1296964f67859252678ecf43dabb4f82ed8c2b}.
\newblock Accessed 2026-12-02.

\bibitem[{Udgam Labs}(2026)]{udgamlabs2026hushbench}
{Udgam Labs}.
\newblock {Hush-Bench}: words invented by speech-to-text models on audio with no speech.
\newblock Hugging Face dataset card, 2026.
\newblock URL \url{https://huggingface.co/datasets/udgamlabs/hush-bench}.
\newblock Accessed 2026-12-06.

\bibitem[{IFM Team}(2026)]{jaisasr2026}
{IFM Team}.
\newblock Introducing {Jais-ASR}: {Arabic} speech recognition for every dialect.
\newblock Hugging Face model card, 2026.
\newblock URL \url{https://huggingface.co/IFM/Jais-ASR}.
\newblock Accessed 2026-12-06.

\bibitem[Sharaf and Alaoui(2026)]{ai71_sirocco_asr_v1_2026}
Abdelrahman Sharaf and Mamoun Alaoui.
\newblock {Sirocco-ASR-v1}: {Arabic} speech recognition for {Modern Standard Arabic} and dialects.
\newblock Hugging Face model card, 2026.
\newblock URL \url{https://huggingface.co/AI71ai/Sirocco-ASR-v1}.
\newblock Accessed 2026-12-06.

\bibitem[Prawda et~al.(2022)Prawda, Schlecht, and V{\"a}lim{\"a}ki]{Prawda_2022}
Karolina Prawda, Sebastian~J. Schlecht, and Vesa V{\"a}lim{\"a}ki.
\newblock Dataset of impulse responses from variable acoustics room {Arni} at {Aalto Acoustic Labs}.
\newblock Zenodo, 2022.
\newblock \doi{10.5281/ZENODO.6985104}.

\bibitem[Eaton et~al.(2016)Eaton, Gaubitch, Moore, and Naylor]{Eaton_2016}
James Eaton, Nikolay~D. Gaubitch, Alastair~H. Moore, and Patrick~A. Naylor.
\newblock Estimation of room acoustic parameters: The {ACE} challenge.
\newblock \emph{{IEEE/ACM} Transactions on Audio, Speech, and Language Processing}, 24\penalty0 (10):\penalty0 1681--1693, 2016.
\newblock \doi{10.1109/TASLP.2016.2577502}.

\bibitem[Schiborr(2024)]{schiborr2024englishdoreco}
Nils~Norman Schiborr.
\newblock {English (Southern England) DoReCo} dataset.
\newblock In Frank Seifart, Ludger Paschen and Matthew Stave (eds.), Language Documentation Reference Corpus (DoReCo) 2.0. Lyon: Laboratoire Dynamique Du Langage (UMR5596, CNRS \& Universit{\'e} Lyon 2), 2024.
\newblock \doi{10.34847/NKL.9C271U5G}.

\bibitem[Avanzi et~al.(2024)Avanzi, B{\'e}guelin, Corminboeuf, Di{\'e}moz, and Johnsen]{avanzi2024frenchdoreco}
Mathieu Avanzi, Marie-Jos{\'e} B{\'e}guelin, Gilles Corminboeuf, Federica Di{\'e}moz, and Laure~Anne Johnsen.
\newblock {French (Swiss) DoReCo} dataset.
\newblock In Frank Seifart, Ludger Paschen and Matthew Stave (eds.), Language Documentation Reference Corpus (DoReCo) 2.0. Lyon: Laboratoire Dynamique Du Langage (UMR5596, CNRS \& Universit{\'e} Lyon 2), 2024.
\newblock \doi{10.34847/NKL.3520L685}.

\bibitem[Wagner et~al.(2026)Wagner, Zusag, and Thallinger]{wagner2026transcriptionpolicylatentvariable}
Laurin Wagner, Mario Zusag, and Bernhard Thallinger.
\newblock Transcription policy as a latent variable: Activating controllable verbatim {ASR} with word-level timing.
\newblock arXiv preprint arXiv:2607.18934, 2026.
\newblock URL \url{https://arxiv.org/abs/2607.18934}.

\bibitem[{IBM Granite Speech Team}(2026)]{ibmgranite2026granitespeech41plus}
{IBM Granite Speech Team}.
\newblock {Granite-Speech-4.1-2B-Plus}.
\newblock Hugging Face model card, 2026.
\newblock URL \url{https://huggingface.co/ibm-granite/granite-speech-4.1-2b-plus}.
\newblock Accessed 2026-11-29.

\bibitem[Fan et~al.(2026)Fan, Sunder, Thomas, Hasegawa-Johnson, Kingsbury, and Saon]{Fan_2026}
Xulin Fan, Vishal Sunder, Samuel Thomas, et~al.
\newblock {In-Sync}: Adaptation of speech aware large language models for {ASR} with word level timestamp predictions.
\newblock In \emph{Proceedings of the IEEE International Conference on Acoustics, Speech and Signal Processing (ICASSP)}, pages 16642--16646, 2026.
\newblock \doi{10.1109/ICASSP55912.2026.11462062}.

\bibitem[Xu et~al.(2023)Xu, Jia, Majumdar, Huang, Watanabe, and Ginsburg]{xu2023efficientsequencetransductionjointly}
Hainan Xu, Fei Jia, Somshubra Majumdar, et~al.
\newblock Efficient sequence transduction by jointly predicting tokens and durations.
\newblock In \emph{Proceedings of the 40th International Conference on Machine Learning (ICML)}, volume 202 of \emph{Proceedings of Machine Learning Research}, pages 38462--38484, 2023.
\newblock URL \url{https://proceedings.mlr.press/v202/xu23g.html}.

\bibitem[Wagner and Zusag(2026)]{wagner2026noiserobustforcedalignmentspontaneous}
Laurin Wagner and Mario Zusag.
\newblock Noise-robust forced alignment for spontaneous speech.
\newblock arXiv preprint arXiv:2610.22583, 2026.
\newblock URL \url{https://arxiv.org/abs/2610.22583}.

\bibitem[Huggins-Daines et~al.(2006)Huggins-Daines, Kumar, Chan, Black, Ravishankar, and Rudnicky]{Huggins_Daines_2006}
D.~Huggins-Daines, M.~Kumar, A.~Chan, et~al.
\newblock {Pocketsphinx}: A free, real-time continuous speech recognition system for hand-held devices.
\newblock In \emph{Proceedings of the IEEE International Conference on Acoustics, Speech and Signal Processing (ICASSP)}, volume~1, pages I\char45 185--I\char45 188, 2006.
\newblock \doi{10.1109/ICASSP.2006.1659988}.

\bibitem[Rehman et~al.(2026)Rehman, Cai, Zhang, and Yang]{rehman2026bfamultilingualneuralforced}
Abdul Rehman, Jingyao Cai, Jian-Jun Zhang, and Xiaosong Yang.
\newblock {BFA}: Multilingual neural forced alignment with boundary-trained phone posteriors.
\newblock arXiv preprint arXiv:2509.23147, 2026.
\newblock URL \url{https://arxiv.org/abs/2509.23147}.

\bibitem[Vaidya et~al.(2026)Vaidya, Bailey, Badam, Bendel, and He]{vaidya2026fusealignforcedalignmentwild}
Mithilesh Vaidya, Stephen Bailey, Sumukh Badam, Matthew Bendel, and Xingzhe He.
\newblock {FuseAlign}: Forced alignment in the wild.
\newblock arXiv preprint arXiv:2609.33650, 2026.
\newblock URL \url{https://arxiv.org/abs/2609.33650}.

\bibitem[{Zyphra}(2026)]{zyphra2026fusealign}
{Zyphra}.
\newblock {FuseAlign} multilingual (noisy student, step 60,000).
\newblock Hugging Face model card, 2026.
\newblock URL \url{https://huggingface.co/Zyphra/fusealign}.
\newblock Accessed 2026-11-29.

\bibitem[{Olewave}(2026)]{olewave2026olign}
{Olewave}.
\newblock {Olign} --- {Olewave}'s lancet-accurate speech-to-text forced alignment service.
\newblock Olewave website, 2026.
\newblock URL \url{https://olewave.com/en/olign-olewaves-lancet-accurate-speech-to-text-forced-alignment-service/}.
\newblock Accessed 2026-11-29.

\bibitem[Purushothaman et~al.(2020)Purushothaman, Sreeram, Kumar, and Ganapathy]{Purushothaman_2020}
Anurenjan Purushothaman, Anirudh Sreeram, Rohit Kumar, and Sriram Ganapathy.
\newblock Deep learning based dereverberation of temporal envelopes for robust speech recognition.
\newblock In \emph{Proceedings of Interspeech}, pages 1688--1692, 2020.
\newblock \doi{10.21437/Interspeech.2020-2283}.

\bibitem[{Del Rio} et~al.(2022){Del Rio}, Ha, McNamara, Miller, and Chandra]{delrio2022earnings22practicalbenchmarkaccents}
Miguel {Del Rio}, Peter Ha, Quinten McNamara, Corey Miller, and Shipra Chandra.
\newblock {Earnings-22}: A practical benchmark for accents in the wild.
\newblock arXiv preprint arXiv:2203.15591, 2022.
\newblock URL \url{https://arxiv.org/abs/2203.15591}.

\bibitem[{Artificial Analysis}(2026)]{artificialanalysis2026earnings22cleaned}
{Artificial Analysis}.
\newblock {Earnings22-Cleaned-AA}: Cleaned ground truth transcripts for {Earnings22 English} test set.
\newblock Artificial Analysis website, 2026.
\newblock URL \url{https://artificialanalysis.ai/articles/aa-wer-v2}.
\newblock Accessed 2026-12-06.

\bibitem[Yu and Koltun(2016)]{yu2016multiscalecontextaggregationdilated}
Fisher Yu and Vladlen Koltun.
\newblock Multi-scale context aggregation by dilated convolutions.
\newblock In \emph{Proceedings of the International Conference on Learning Representations (ICLR)}, 2016.
\newblock URL \url{https://arxiv.org/abs/1511.07122}.

\bibitem[Hwang et~al.(2023)Hwang, Hira, Chen, Zhang, Ni, Sun, Ma, Huang, Pratap, Zhang, Kumar, Yu, Zhu, Liu, Kahn, Ravanelli, Sun, Watanabe, Shi, and Tao]{hwang2023torchaudio21advancingspeech}
Jeff Hwang, Moto Hira, Caroline Chen, et~al.
\newblock {TorchAudio} 2.1: Advancing speech recognition, self-supervised learning, and audio processing components for {PyTorch}.
\newblock In \emph{Proceedings of the IEEE Automatic Speech Recognition and Understanding Workshop (ASRU)}, pages 1--9, 2023.
\newblock \doi{10.1109/ASRU57964.2023.10389648}.

\bibitem[Louradour(2023)]{lintoai2023whispertimestamped}
J{\'e}r{\^o}me Louradour.
\newblock {whisper-timestamped}.
\newblock GitHub repository, 2023.
\newblock URL \url{https://github.com/linto-ai/whisper-timestamped}.
\newblock Accessed 2026-12-06.

\bibitem[Li et~al.(2022)Li, Meng, Wu, Meng, Tian, Wang, and Wang]{li2022neufaneuralnetworkbased}
Jingbei Li, Yi~Meng, Zhiyong Wu, et~al.
\newblock {NeuFA}: Neural network based end-to-end forced alignment with bidirectional attention mechanism.
\newblock In \emph{Proceedings of the IEEE International Conference on Acoustics, Speech and Signal Processing (ICASSP)}, pages 8007--8011, 2022.
\newblock \doi{10.1109/ICASSP43922.2022.9747085}.

\bibitem[Zhu et~al.(2022)Zhu, Zhang, and Jurgens]{zhu2022phonetoaudioalignmenttextsemisupervised}
Jian Zhu, Cong Zhang, and David Jurgens.
\newblock Phone-to-audio alignment without text: A semi-supervised approach.
\newblock In \emph{Proceedings of the IEEE International Conference on Acoustics, Speech and Signal Processing (ICASSP)}, pages 8167--8171, 2022.
\newblock \doi{10.1109/ICASSP43922.2022.9746112}.

\bibitem[Kelley et~al.(2024)Kelley, Perry, and Tucker]{kelley2023masonalbertaphoneticsegmenterforced}
Matthew~C. Kelley, Scott~James Perry, and Benjamin~V. Tucker.
\newblock The {Mason-Alberta Phonetic Segmenter}: a forced alignment system based on deep neural networks and interpolation.
\newblock \emph{Phonetica}, 81\penalty0 (5):\penalty0 451--508, 2024.
\newblock \doi{10.1515/phon-2024-0015}.

\bibitem[Glockner(2026)]{glockner2026rumblex}
Edward Glockner.
\newblock {rumblex}: Transcription with word timestamps, speaker labels and subtitles on {Reson8/Rumble-2-Flash}.
\newblock GitHub repository, 2026.
\newblock URL \url{https://github.com/EdwardGlockner/rumblex}.
\newblock Accessed 2026-12-06.

\bibitem[{Seamless Communication} et~al.(2023){Seamless Communication}, Barrault, Chung, Meglioli, Dale, Dong, Duppenthaler, Duquenne, Ellis, Elsahar, Haaheim, Hoffman, Hwang, Inaguma, Klaiber, Kulikov, Li, Licht, Maillard, Mavlyutov, Rakotoarison, Sadagopan, Ramakrishnan, Tran, Wenzek, Yang, Ye, Evtimov, Fernandez, Gao, Hansanti, Kalbassi, Kallet, Kozhevnikov, Gonzalez, Roman, Touret, Wong, Wood, Yu, Andrews, Balioglu, Chen, Costa-juss{\`a}, Elbayad, Gong, Guzm{\'a}n, Heffernan, Jain, Kao, Lee, Ma, Mourachko, Peloquin, Pino, Popuri, Ropers, Saleem, Schwenk, Sun, Tomasello, Wang, Wang, Wang, and Williamson]{communication2023seamlessmultilingualexpressivestreaming}
{Seamless Communication}, Lo{\"\i}c Barrault, Yu-An Chung, et~al.
\newblock {Seamless}: Multilingual expressive and streaming speech translation.
\newblock arXiv preprint arXiv:2312.05187, 2023.
\newblock URL \url{https://arxiv.org/abs/2312.05187}.

\bibitem[{Olewave}(2026)]{olewave2026fabenchleaderboard}
{Olewave}.
\newblock {FA-Bench} leaderboard.
\newblock Olewave website, 2026.
\newblock URL \url{https://olewave.com/en/leaderboard/fa-bench}.
\newblock Accessed 2026-12-06.

\bibitem[An et~al.(2025)An, Chen, Chen, Deng, Du, Gao, Gao, Gong, Li, Li, Liu, Lv, Ji, Jiang, Ma, Luo, Ni, Pan, Peng, Peng, Wang, Wang, Wang, Wang, Wang, Wu, Tian, Tan, Yang, Yuan, Ye, Yu, Zhang, Zou, Zhao, Zhao, Zhou, and Zhu]{an2025funasrtechnicalreport}
Keyu An, Yanni Chen, Zhigao Chen, et~al.
\newblock {Fun-ASR} technical report.
\newblock arXiv preprint arXiv:2509.12508, 2025.
\newblock URL \url{https://arxiv.org/abs/2509.12508}.

\bibitem[{IBM Granite Speech Team}(2026)]{granite-speech-5.0-2b}
{IBM Granite Speech Team}.
\newblock {Granite 5.0 Speech}.
\newblock Hugging Face model card, 2026.
\newblock URL \url{https://huggingface.co/ibm-granite/granite-speech-5.0-2b}.
\newblock Accessed 2026-12-06.

\bibitem[{MOSI.AI} et~al.(2026){MOSI.AI}, Yu, Lin, Chen, Yang, Zhang, Chen, Chen, Fan, Jiang, Zhu, Li, Wang, Wang, Xu, Jiang, Gong, Zhang, Zhang, Wang, Wu, Fei, Cheng, Li, and Qiu]{ai2026mosstranscribediarizetechnical}
{MOSI.AI}, Donghua Yu, Zhengyuan Lin, et~al.
\newblock {MOSS Transcribe Diarize} technical report.
\newblock arXiv preprint arXiv:2601.01554, 2026.
\newblock URL \url{https://arxiv.org/abs/2601.01554}.

\bibitem[Ardila et~al.(2020)Ardila, Branson, Davis, Kohler, Meyer, Henretty, Morais, Saunders, Tyers, and Weber]{ardila-etal-2020-common}
Rosana Ardila, Megan Branson, Kelly Davis, et~al.
\newblock {Common Voice}: A massively-multilingual speech corpus.
\newblock In \emph{Proceedings of the Twelfth Language Resources and Evaluation Conference (LREC)}, pages 4218--4222, 2020.
\newblock URL \url{https://aclanthology.org/2020.lrec-1.520/}.

\bibitem[{Mistral AI}(2026)]{mistral2026voxtralmini4brealtimearabic}
{Mistral AI}.
\newblock {Voxtral Mini 4B Realtime Arabic}.
\newblock Hugging Face model card, revision 9c6bfcd, 2026.
\newblock URL \url{https://huggingface.co/mistralai/Voxtral-Mini-4B-Realtime-Arabic}.
\newblock Accessed 2026-12-03.

\bibitem[{Del Rio} et~al.(2021){Del Rio}, Delworth, Westerman, Huang, Bhandari, Palakapilly, McNamara, Dong, {\.{Z}}elasko, and Jett{\'e}]{delrio2021earnings21practicalbenchmarkasr}
Miguel {Del Rio}, Natalie Delworth, Ryan Westerman, et~al.
\newblock {Earnings-21}: A practical benchmark for {ASR} in the wild.
\newblock In \emph{Proceedings of Interspeech}, pages 3465--3469, 2021.
\newblock \doi{10.21437/Interspeech.2021-1915}.

\bibitem[Kendall and Farrington(2023)]{kendall2023coraal}
Tyler Kendall and Charlie Farrington.
\newblock The {Corpus of Regional African American Language}.
\newblock Version 2023.06. Eugene, OR: The Online Resources for African American Language Project, 2023.
\newblock \doi{10.7264/1ad5-6t35}.

\bibitem[Beck et~al.(2026)Beck, Beranek, Moothiringote, Mann, Michel, Nguyen, and Tragemann]{beck2026apptekcallcenterdialoguesmultiaccent}
Eugen Beck, Sarah Beranek, Uma Moothiringote, et~al.
\newblock {AppTek} call-center dialogues: A multi-accent long-form benchmark for {English} {ASR}.
\newblock In \emph{Proceedings of Interspeech}, pages 7179--7183, 2026.
\newblock \doi{10.21437/Interspeech.2026-2047}.

\bibitem[Hernandez et~al.(2018)Hernandez, Nguyen, Ghannay, Tomashenko, and Est{\`e}ve]{hernandez2019tedlium3twicedata}
Fran{\c{c}}ois Hernandez, Vincent Nguyen, Sahar Ghannay, Natalia Tomashenko, and Yannick Est{\`e}ve.
\newblock {TED-LIUM} 3: Twice as much data and corpus repartition for experiments on speaker adaptation.
\newblock In \emph{Speech and Computer (SPECOM)}, Lecture Notes in Computer Science, pages 198--208, 2018.
\newblock \doi{10.1007/978-3-319-99579-3_21}.

\bibitem[kareem Al-Banna and Al-Banna(2026)]{albanna2026sygma}
Abedal kareem Al-Banna and Basel~A. Al-Banna.
\newblock {Sygma ASR Arabic}: Improving dialectal speech recognition through length-corrected {N}-best decoding.
\newblock ResearchGate preprint, 2026.
\newblock \doi{10.13140/RG.2.2.33818.20164}.

\bibitem[{Audar AI Team}(2026)]{audar-asr-turbo-2026}
{Audar AI Team}.
\newblock {Audar-ASR-V1}: A multilingual, {Arabic}-first generative speech recognition foundation model.
\newblock Technical report, 2026.
\newblock URL \url{https://github.com/AudarAI/Audar-ASR-V1/blob/main/report/Audar-ASR-V1-Technical-Report.pdf}.
\newblock Audar-ASR-V1-Turbo. Accessed 2026-12-06.

\bibitem[Alharbi et~al.(2024)Alharbi, Alowisheq, T{\"u}ske, Darwish, Alrajeh, Alrowithi, Tamran, Ibrahim, Aloraini, Alnajim, Alkahtani, Almuasaad, Alrasheed, Alsubaie, and Alonaizan]{alharbi2024sada}
Sadeen Alharbi, Areeb Alowisheq, Zolt{\'a}n T{\"u}ske, et~al.
\newblock {SADA}: {Saudi} audio dataset for {Arabic}.
\newblock In \emph{Proceedings of the IEEE International Conference on Acoustics, Speech and Signal Processing (ICASSP)}, pages 10286--10290, 2024.
\newblock \doi{10.1109/ICASSP48485.2024.10446243}.

\bibitem[Al-Fetyani et~al.(2023)Al-Fetyani, Al-Barham, Abandah, Alsharkawi, and Dawas]{alfetyani2023masc}
Mohammad Al-Fetyani, Muhammad Al-Barham, Gheith Abandah, Adham Alsharkawi, and Maha Dawas.
\newblock {MASC}: Massive {Arabic} speech corpus.
\newblock In \emph{Proceedings of the IEEE Spoken Language Technology Workshop (SLT)}, pages 1006--1013, 2023.
\newblock \doi{10.1109/SLT54892.2023.10022652}.

\bibitem[Ali et~al.(2016)Ali, Bell, Glass, Messaoui, Mubarak, Renals, and Zhang]{ali2016mgb2}
Ahmed Ali, Peter Bell, James Glass, et~al.
\newblock The {MGB-2} challenge: {Arabic} multi-dialect broadcast media recognition.
\newblock In \emph{Proceedings of the IEEE Spoken Language Technology Workshop (SLT)}, pages 279--284, 2016.
\newblock \doi{10.1109/SLT.2016.7846277}.

\bibitem[Talafha et~al.(2024)Talafha, Kadaoui, Magdy, Habiboullah, Chafei, El-Shangiti, Zayed, Tourad, Alhamouri, Assi, Alraeesi, Mohamed, Alwajih, Mohamed, Mekki, Nagoudi, Saadia, Alsayadi, Al-Dhabyani, Shatnawi, Ech-chammakhy, Makouar, Berrachedi, Jarrar, Shehata, Berrada, and Abdul-Mageed]{talafha2024casablanca}
Bashar Talafha, Karima Kadaoui, Samar~Mohamed Magdy, et~al.
\newblock {Casablanca}: Data and models for multidialectal {Arabic} speech recognition.
\newblock In \emph{Proceedings of the Conference on Empirical Methods in Natural Language Processing (EMNLP)}, pages 21745--21758, 2024.
\newblock \doi{10.18653/v1/2024.emnlp-main.1211}.

\bibitem[Sheth(2026)]{sheth2026tiroqwen3asrv2}
Rohan Sheth.
\newblock {tiro-qwen3-asr-1.7b-v2}.
\newblock Hugging Face model card, revision 88d9055, 2026.
\newblock URL \url{https://huggingface.co/rohansheth/tiro-qwen3-asr-1.7b-v2}.
\newblock Accessed 2026-12-03.

\bibitem[Huang et~al.(2026)Huang, He, Duan, Li, Cheng, and Duan]{huang2026confucius4r2t2stableprefixstreamingasr}
Daniel Huang, Qi~He, Shaoxiong Duan, et~al.
\newblock {Confucius4-R2T2}: A stable-prefix streaming {ASR} model for real real-time transcription.
\newblock arXiv preprint arXiv:2611.06043, 2026.
\newblock URL \url{https://arxiv.org/abs/2611.06043}.

\bibitem[Dekel et~al.(2026)Dekel, Thomas, Fukada, and Saon]{dekel2026nlenonautoregressivellmbasedasr}
Avihu Dekel, Samuel Thomas, Takashi Fukada, and George Saon.
\newblock {NLE}: Non-autoregressive {LLM}-based {ASR} by transcript editing.
\newblock arXiv preprint arXiv:2603.08397, 2026.
\newblock URL \url{https://arxiv.org/abs/2603.08397}.

\bibitem[Sheth(2026)]{sheth2026tiroqwen3asrffasr}
Rohan Sheth.
\newblock {Tiro Qwen3-ASR 1.7B (FFASR)}.
\newblock Hugging Face model card, revision 92a9675, 2026.
\newblock URL \url{https://huggingface.co/rohansheth/tiro-qwen3-asr-1.7b-ffasr-v1}.
\newblock Accessed 2026-12-03.

\bibitem[{IBM Granite Speech Team}(2026)]{granite-speech-4.1-2b}
{IBM Granite Speech Team}.
\newblock {Granite 4.1 Speech}.
\newblock Hugging Face model card, 2026.
\newblock URL \url{https://huggingface.co/ibm-granite/granite-speech-4.1-2b}.
\newblock Accessed 2026-12-06.

\bibitem[{Salesforce Sovereign Intelligence}(2026)]{salesforce2026sovtranscribe1}
{Salesforce Sovereign Intelligence}.
\newblock {SOV-Transcribe-1}.
\newblock Hugging Face model card, revision 505d8fa, 2026.
\newblock URL \url{https://huggingface.co/salesforce-sovereign-intelligence/SOV-Transcribe-1}.
\newblock Accessed 2026-12-03.

\bibitem[{FluidVoice}(2026)]{fluidspeechpro2026}
{FluidVoice}.
\newblock {Fluid Speech Pro}.
\newblock Hugging Face model card, 2026.
\newblock URL \url{https://huggingface.co/FluidVoice-Labs/fluid-speech-pro}.
\newblock Accessed 2026-12-06.

\bibitem[{\.{Z}}elasko(2026)]{zelasko2026kaldialign}
Piotr {\.{Z}}elasko.
\newblock {kaldialign}: {Python} wrappers for {Kaldi} {Levenshtein} distance and alignment.
\newblock GitHub repository, 2026.
\newblock URL \url{https://github.com/pzelasko/kaldialign}.
\newblock Accessed 2026-12-06.

\bibitem[Carletta et~al.(2006)Carletta, Ashby, Bourban, Flynn, Guillemot, Hain, Kadlec, Karaiskos, Kraaij, Kronenthal, Lathoud, Lincoln, Lisowska, McCowan, Post, Reidsma, and Wellner]{carletta2006ami}
Jean Carletta, Simone Ashby, Sebastien Bourban, et~al.
\newblock The {AMI} meeting corpus: A pre-announcement.
\newblock In \emph{Machine Learning for Multimodal Interaction (MLMI)}, pages 28--39, 2006.
\newblock \doi{10.1007/11677482_3}.

\bibitem[Chen et~al.(2021)Chen, Chai, Wang, Du, Zhang, Weng, Su, Povey, Trmal, Zhang, Jin, Khudanpur, Watanabe, Zhao, Zou, Li, Yao, Wang, You, and Yan]{chen2021gigaspeechevolvingmultidomainasr}
Guoguo Chen, Shuzhou Chai, Guan-Bo Wang, et~al.
\newblock {GigaSpeech}: An evolving, multi-domain {ASR} corpus with 10,000 hours of transcribed audio.
\newblock In \emph{Proceedings of Interspeech}, pages 3670--3674, 2021.
\newblock \doi{10.21437/Interspeech.2021-1965}.

\bibitem[O'Neill et~al.(2021)O'Neill, Lavrukhin, Majumdar, Noroozi, Zhang, Kuchaiev, Balam, Dovzhenko, Freyberg, Shulman, Ginsburg, Watanabe, and Kucsko]{oneill2021spgispeech5000hourstranscribed}
Patrick~K. O'Neill, Vitaly Lavrukhin, Somshubra Majumdar, et~al.
\newblock {SPGISpeech}: 5,000 hours of transcribed financial audio for fully formatted end-to-end speech recognition.
\newblock In \emph{Proceedings of Interspeech}, pages 1434--1438, 2021.
\newblock \doi{10.21437/Interspeech.2021-1860}.

\bibitem[Zhang et~al.(2024)Zhang, Scheibler, Saijo, Cornell, Li, Ni, Pirklbauer, Sach, Watanabe, Fingscheidt, and Qian]{zhang2024urgent}
Wangyou Zhang, Robin Scheibler, Kohei Saijo, et~al.
\newblock {URGENT} challenge: Universality, robustness, and generalizability for speech enhancement.
\newblock In \emph{Proceedings of Interspeech}, pages 4868--4872, 2024.
\newblock \doi{10.21437/Interspeech.2024-1239}.

\bibitem[{VoiceArena}(2026)]{voicearena2026monsoon}
{VoiceArena}.
\newblock {MonsoonASR}: Conversational {Indian English} {ASR} benchmark.
\newblock Hugging Face dataset card, 2026.
\newblock URL \url{https://huggingface.co/datasets/VoiceArena/MonsoonASR-Open-ASR-leaderboard-en-IN}.
\newblock Accessed 2026-12-06.

\bibitem[Wang et~al.(2021)Wang, Riviere, Lee, Wu, Talnikar, Haziza, Williamson, Pino, and Dupoux]{wang-etal-2021-voxpopuli}
Changhan Wang, Morgane Riviere, Ann Lee, et~al.
\newblock {VoxPopuli}: A large-scale multilingual speech corpus for representation learning, semi-supervised learning and interpretation.
\newblock In \emph{Proceedings of the 59th Annual Meeting of the Association for Computational Linguistics and the 11th International Joint Conference on Natural Language Processing (Volume 1: Long Papers)}, pages 993--1003, 2021.
\newblock \doi{10.18653/v1/2021.acl-long.80}.

\bibitem[Gandhi et~al.(2022)Gandhi, von Platen, and Rush]{gandhi2022esbbenchmarkmultidomainendtoend}
Sanchit Gandhi, Patrick von Platen, and Alexander~M. Rush.
\newblock {ESB}: A benchmark for multi-domain end-to-end speech recognition.
\newblock arXiv preprint arXiv:2210.13352, 2022.
\newblock URL \url{https://arxiv.org/abs/2210.13352}.

\end{thebibliography}
}

\clearpage
\renewcommand{\topfraction}{0.9}\renewcommand{\bottomfraction}{0.8}\renewcommand{\textfraction}{0.07}
\renewcommand{\floatpagefraction}{0.8}\setcounter{topnumber}{3}\setcounter{bottomnumber}{2}\setcounter{totalnumber}{4}

\section*{Appendix A: Timestamps}

\begin{figure}[htbp]
\centering
\includegraphics[width=\textwidth]{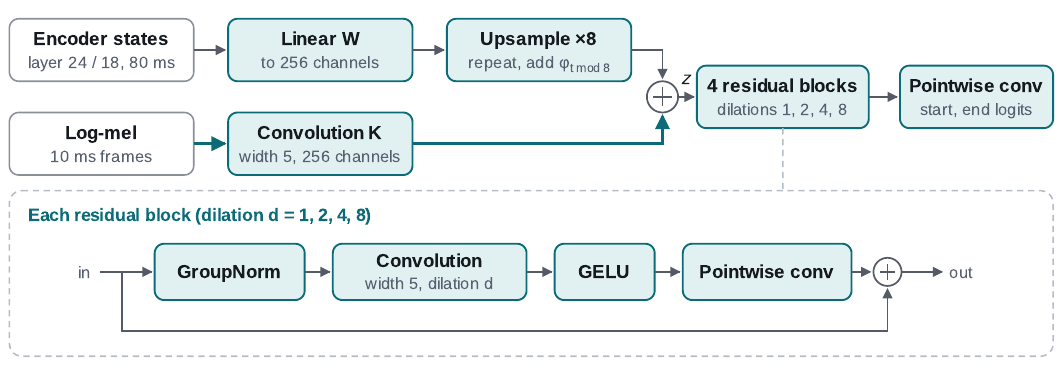}
\caption{Architecture of the boundary head (see Table~\ref{tab:ts-settings} for settings).}
\label{fig:ts-boundary-head}
\end{figure}

\paragraph{Boundary head.} The head (Figure~\ref{fig:ts-boundary-head}) takes two inputs, the output $h$ of an encoder layer (layer 24 in \texttt{cohere-transcribe-2.0}, layer 18 in \texttt{cohere-transcribe-2.0-nano}) and the log-mel features $m$. The encoder output is projected, upsampled $8\times$ and added to a convolution of the log-mel features, so the input at each 10\ms frame $t$ is
\begin{equation}
z_t = W h_{\lfloor t/8 \rfloor} + \phi_{t \bmod 8} + (K * m)_t,
\end{equation}
where $h_{\lfloor t/8 \rfloor}$ is the encoder frame that contains frame $t$, $\phi_0, \dots, \phi_7$ are learned embeddings of the position within that encoder frame, and $W$ and $K$ are the projection and the convolution. The eight 10\ms frames of an encoder frame get the same projected encoder state and differ only in $\phi$, so the log-mel term is what tells them apart acoustically. Four residual blocks of dilated convolutions \citep{yu2016multiscalecontextaggregationdilated}, with dilations 1, 2, 4 and 8, give each output 650\ms of log-mel context, and a pointwise convolution turns the result into a word-start logit $a_t$ and a word-end logit $b_t$ for every frame. The whole head has about 2M parameters.

\paragraph{Settings.} Table~\ref{tab:ts-settings} lists the settings of the two heads and of the boundary placement.

\begin{table}[htbp]
\centering
\small
\begin{tabular}{@{}lp{0.7\textwidth}@{}}
\toprule
\multicolumn{2}{@{}l}{\textit{CTC head}} \\
Input & encoder layer 8 \\
Vocabulary & 14,964 tokens plus the blank \\
Initialization & the ASR model's CTC head on layer 24 / 12, composed with a linear map from layer-8 features to that layer's features, fitted by least squares on unlabeled audio \\
Loss & Bayes-risk CTC alone, $\beta = 1$ \\
\midrule
\multicolumn{2}{@{}l}{\textit{Boundary head}} \\
Inputs & encoder layer 24 / 18, projected to 256 channels; log-mel features (10\ms frames) through a convolution of width 5 \\
Network & four residual blocks (group norm, dilated convolution of width 5, GELU, pointwise convolution) with dilations 1, 2, 4 and 8; about 2M parameters \\
Loss & binary cross-entropy against Gaussian targets with a standard deviation of 10\ms \\
\midrule
\multicolumn{2}{@{}l}{\textit{Boundary placement}} \\
Window & $\pm$480\ms around each CTC boundary \\
Penalty $\lambda$ & 0.05 per 10\ms frame \\
Minimum word length & 60\ms \\
\bottomrule
\end{tabular}
\caption{Timestamp settings. Encoder layers are numbered from 0, of 48 in \texttt{cohere-transcribe-2.0} and 24 in \texttt{cohere-transcribe-2.0-nano}. Where the two models differ, the nano value follows the slash.}
\label{tab:ts-settings}
\end{table}

\paragraph{Reverberation.} Reverberation uses impulse responses measured in Arni \citep{Prawda_2022}, under many configurations of its absorbing panels, and in ACE's offices, meeting rooms, lecture rooms and building lobby \citep{Eaton_2016}, binned into six levels by reverberation time (T20); the median T20 rises from 0.43\,s at level 1 to 1.15\,s at level 6.

\paragraph{ElevenLabs APIs.} For ElevenLabs Cue and Scribe v2, we report clean and reverberant TIMIT and Buckeye from 6 December 2026 (consistent with our 1 December noise runs; DoReCo and IFA were queried on 30 October 2026 and reflect the October API). Both APIs updated their word timings between October and December, which accounts for small differences against FA-Bench's and Nyra's published values.

\paragraph{Public benchmarks.} Tables~\ref{tab:ts-fabench} and~\ref{tab:ts-nyra} give FA-Bench and the Nyra Speech Timing Benchmark in full, each with its own scorer and its published results. Nyra does not publish its references, so we rebuilt them from the original corpora, and they reproduce every published result. Six of the 300 FluencyBank clips can no longer be obtained, so our runs are scored on the remaining 294 clips (published Nyra results cover all 300). Where FA-Bench ran the same version, our runs come within 0.4 points of its clean TIMIT and Buckeye results (apart from ElevenLabs Scribe v2 and Cue, which differ by 1.8--2.5 points due to the API updates noted above). On Nyra's Buckeye clips, our run of ElevenLabs Cue similarly scores 34.3\% against the 32.4\% Nyra published. Granite Speech 4.1 Plus places words increasingly early as a clip goes on, which FA-Bench's short clips barely show but which lowers its scores on Nyra's longer Buckeye clips and on FluencyBank.

\begin{table}[t]
\centering
\scriptsize
\setlength{\tabcolsep}{3pt}
\begin{minipage}[t]{0.497\textwidth}
\centering
\setlength{\tabcolsep}{2.5pt}
\begin{tabular}[t]{@{}l@{\hspace{4pt}}rrrrr@{}}
\toprule
\multicolumn{6}{l}{\textbf{ASR+TS}} \\
 & \multicolumn{2}{c}{TIMIT} & \multicolumn{2}{c}{Buckeye} & Mean \\
\cmidrule(lr){2-3}\cmidrule(lr){4-5}
Model & clean & noisy & clean & noisy & \Fone{20} \\
\midrule
\multicolumn{6}{l}{\textit{Open models}} \\
\rowcolor{oursrow}cohere-transcribe-2.0-nano, boundary head & \textbf{73.8} & \textbf{71.4} & \textbf{66.9} & \textbf{61.8} & \textbf{68.5} \\
\rowcolor{oursrow}cohere-transcribe-2.0, boundary head & \textbf{73.8} & \textbf{71.4} & 66.2 & 61.7 & 68.3 \\
\rowcolor{oursrow}cohere-transcribe-2.0, CTC mode & \textit{41.9} & \textit{41.4} & \textit{36.7} & \textit{35.7} & \textit{38.9} \\
\rowcolor{oursrow}cohere-transcribe-2.0-nano, CTC mode & \textit{40.9} & \textit{40.7} & \textit{38.3} & \textit{36.9} & \textit{39.2} \\
Granite Speech 4.1 Plus \citep{ibmgranite2026granitespeech41plus,Fan_2026} & 59.7 & 53.1 & 45.0 & 37.9 & 48.9 \\
CrisperWhisper$^{\dagger\S}$ \citep{wagner2024crisperwhisperaccuratetimestampsverbatim} & 48.4 & 47.2 & 46.3 & 39.9 & 45.5 \\
CrisperWhisper 2.0$^{\dagger}$ \citep{wagner2026transcriptionpolicylatentvariable} & \textit{47.6} & \textit{42.2} & \textit{49.3} & \textit{39.3} & \textit{44.6} \\
Qwen3-ASR + Qwen3-ForcedAligner \citep{shi2026qwen3asrtechnicalreport} & \textit{40.8} & \textit{38.4} & \textit{40.4} & \textit{35.7} & \textit{38.8} \\
Nemotron-3.5-Transcribe-30B \citep{nvidia2026nemotron35transcribetechnicalreport} & \textit{20.9} & \textit{19.7} & \textit{30.1} & \textit{28.3} & \textit{24.7} \\
Whisper large-v3 + WhisperX \citep{radford2022robustspeechrecognitionlargescale,bain2023whisperxtimeaccuratespeechtranscription} & \textit{29.3} & \textit{25.2} & \textit{21.0} & \textit{18.2} & \textit{23.4} \\
TorchAudio (ASR) \citep{hwang2023torchaudio21advancingspeech} & 25.4 & 21.3 & 21.1 & 15.9 & 20.9 \\
Parakeet-TDT-0.6B-v3 \citep{sekoyan2025canary1bv2parakeettdt06bv3efficient,xu2023efficientsequencetransductionjointly} & 17.2 & 17.4 & 15.6 & 15.3 & 16.4 \\
Whisper large-v3 \citep{radford2022robustspeechrecognitionlargescale} & 2.9 & 2.9 & 6.7 & 6.9 & 4.9 \\
Whisper-timestamped \citep{lintoai2023whispertimestamped,radford2022robustspeechrecognitionlargescale} & 2.1 & 2.2 & 7.5 & 7.6 & 4.9 \\
\midrule
\multicolumn{6}{l}{\textit{APIs}} \\
Olign v1 (unranked) & \textbf{80.4} & \textbf{72.6} & \textbf{70.2} & 61.5 & \textbf{71.2} \\
MAI-Transcribe-2.5 & \textit{62.7} & \textit{62.0} & \textit{60.1} & \textit{55.9} & \textit{60.2} \\
Google Chirp 2 & 48.8 & 49.7 & 49.2 & 46.9 & 48.6 \\
Google Chirp 3 & 46.0 & 43.8 & 47.9 & 43.1 & 45.2 \\
Qwen3-ASR-Flash & 39.8 & 35.5 & 37.6 & 32.2 & 36.3 \\
Mistral Voxtral Mini & 31.5 & 29.4 & 32.5 & 29.9 & 30.8 \\
Modulate Velma-2 English VFast & \textit{30.5} & \textit{29.8} & \textit{29.7} & \textit{28.0} & \textit{29.5} \\
ElevenLabs Scribe v2 & 30.4 & 29.7 & 26.7 & 25.6 & 28.1 \\
Amazon Transcribe & 25.9 & 26.4 & 28.9 & 28.1 & 27.3 \\
AssemblyAI Universal 3.5 & 23.7 & 21.8 & 21.1 & 18.5 & 21.3 \\
Deepgram Nova-3 & 19.1 & 18.5 & 15.5 & 14.8 & 17.0 \\
IBM Watson Large & 13.5 & 13.2 & 17.6 & 15.5 & 14.9 \\
Azure AI Speech & 11.7 & 11.2 & 8.9 & 8.3 & 10.0 \\
Speechmatics enhanced & 11.0 & 8.8 & 10.7 & 8.3 & 9.7 \\
\bottomrule
\end{tabular}
\end{minipage}
\hfill
\begin{minipage}[t]{0.497\textwidth}
\centering
\setlength{\tabcolsep}{2.5pt}
\begin{tabular}[t]{@{}l@{\hspace{4pt}}rrrrr@{}}
\toprule
\multicolumn{6}{l}{\textbf{FA}} \\
 & \multicolumn{2}{c}{TIMIT} & \multicolumn{2}{c}{Buckeye} & Mean \\
\cmidrule(lr){2-3}\cmidrule(lr){4-5}
Model & clean & noisy & clean & noisy & \Fone{20} \\
\midrule
\multicolumn{6}{l}{\textit{Open models}} \\
\rowcolor{oursrow}cohere-transcribe-2.0-nano, boundary head & \textbf{75.3} & \textbf{72.9} & 71.1 & 66.4 & \textbf{71.4} \\
\rowcolor{oursrow}cohere-transcribe-2.0, boundary head & 75.0 & 72.5 & 70.3 & 66.0 & 71.0 \\
\rowcolor{oursrow}cohere-transcribe-2.0, CTC mode & \textit{42.7} & \textit{42.4} & \textit{39.2} & \textit{38.4} & \textit{40.7} \\
\rowcolor{oursrow}cohere-transcribe-2.0-nano, CTC mode & \textit{41.9} & \textit{41.8} & \textit{41.1} & \textit{40.5} & \textit{41.3} \\
nyra-FA$^{\dagger}$ \citep{wagner2026noiserobustforcedalignmentspontaneous} & 68.3 & 66.3 & \textbf{73.1} & \textbf{67.4} & 68.8 \\
MFA 3.4 \citep{McAuliffe_2017} & 68.5 & 64.9 & 70.6 & 59.4 & 65.8 \\
PocketSphinx \citep{Huggins_Daines_2006} & 64.5 & 59.4 & 72.8 & 62.7 & 64.8 \\
NeuFA$^{\S}$ \citep{li2022neufaneuralnetworkbased} & 60.0 & 49.3 & 71.2 & 58.9 & 59.9 \\
BFA 2.1 \citep{rehman2026bfamultilingualneuralforced} & 68.4 & 58.6 & 61.4 & 50.6 & 59.8 \\
Charsiu \citep{zhu2022phonetoaudioalignmenttextsemisupervised} & 59.7 & 53.2 & 62.7 & 49.7 & 56.3 \\
MAPS$^{\S}$ \citep{kelley2023masonalbertaphoneticsegmenterforced} & 71.2 & 41.2 & 64.2 & 42.1 & 54.7 \\
FuseAlign \citep{vaidya2026fusealignforcedalignmentwild,zyphra2026fusealign} & 47.3 & 46.8 & 54.6 & 52.7 & 50.4 \\
rumblex \citep{glockner2026rumblex,reson82026rumble2flash} & 47.7 & 47.8 & 53.6 & 52.3 & 50.4 \\
CrisperWhisper$^{\dagger\S}$ \citep{wagner2024crisperwhisperaccuratetimestampsverbatim} & 48.9 & 48.0 & 49.1 & 43.4 & 47.3 \\
UnitY2$^{\dagger}$ \citep{communication2023seamlessmultilingualexpressivestreaming} & 38.0 & 39.3 & 49.5 & 48.6 & 43.9 \\
Qwen3-ForcedAligner \citep{shi2026qwen3asrtechnicalreport} & 41.6 & 38.6 & 42.6 & 38.0 & 40.2 \\
MMS-FA$^{\dagger}$ \citep{pratap2023scalingspeechtechnology1000} & 35.3 & 35.0 & 34.4 & 33.2 & 34.5 \\
WhisperX aligner \citep{bain2023whisperxtimeaccuratespeechtranscription} & 28.0 & 26.7 & 28.1 & 25.4 & 27.1 \\
TorchAudio \citep{hwang2023torchaudio21advancingspeech} & 27.3 & 25.5 & 27.5 & 25.6 & 26.5 \\
stable-ts & 19.7 & 21.0 & 30.1 & 29.7 & 25.1 \\
NeMo Forced Aligner (80\ms) \citep{rastorgueva23_interspeech} & 15.7 & 15.8 & 15.1 & 15.6 & 15.5 \\
\midrule
\multicolumn{6}{l}{\textit{APIs}} \\
Olign v1 (unranked) & \textbf{82.4} & \textbf{74.7} & \textbf{77.5} & \textbf{68.9} & \textbf{75.9} \\
ElevenLabs Cue & 29.9 & 30.0 & 29.3 & 28.8 & 29.5 \\
\bottomrule
\end{tabular}
\end{minipage}
\caption{FA-Bench \citep{chu2026fabenchbenchmarkphonewordlevel} leaderboard (all systems on Olewave's board as of 2 December 2026 \citep{olewave2026fabenchleaderboard}), reporting word timestamp \Fone{20} (\%, higher is better; Section~3.2) on TIMIT core test and Buckeye test, both clean and noisy (averaged over reverberation, noise, music, and babble). Mean \Fone{20} averages all four columns to rank the board (the FA-Bench column of Table~\ref{tab:ts-suite}). \textit{Italic} rows are our runs with FA-Bench's scorer (our CTC mode and Table~\ref{tab:ts-suite} systems not on the board in the same version); all other rows are published board results. $^{\S}$FA-Bench notes that the system was trained on speakers or files of its test set. $^{\dagger}$Open weights under a non-commercial license.}
\label{tab:ts-fabench}
\end{table}

\begin{table}[t]
\centering
\scriptsize
\setlength{\tabcolsep}{3pt}
\begin{tabular}{lrrrrrrrr}
\toprule
 & & \multicolumn{5}{c}{TIMIT} & & \\
\cmidrule(lr){3-7}
Model & Buckeye & clean & 20\,dB & 10\,dB & 5\,dB & 0\,dB & FluencyBank & Mean \Fone{50}$^{*}$ \\
\midrule
\multicolumn{9}{l}{\textbf{ASR+TS}} \\
\multicolumn{9}{l}{\textit{Open models}} \\
\rowcolor{oursrow}cohere-transcribe-2.0, boundary head & \textbf{82.7} & \textbf{87.5} & \textbf{86.9} & \textbf{84.6} & \textbf{81.0} & \textbf{72.7} & \textbf{70.2} & \textbf{80.4} \\
\rowcolor{oursrow}cohere-transcribe-2.0-nano, boundary head & 82.1 & 87.3 & 86.8 & 84.5 & 80.7 & 72.3 & 70.1 & 80.1 \\
\rowcolor{oursrow}cohere-transcribe-2.0, CTC mode & \textit{66.9} & \textit{71.7} & \textit{71.8} & \textit{71.1} & \textit{69.7} & \textit{63.9} & \textit{53.8} & \textit{65.4} \\
\rowcolor{oursrow}cohere-transcribe-2.0-nano, CTC mode & \textit{65.2} & \textit{71.1} & \textit{71.8} & \textit{71.1} & \textit{69.1} & \textit{62.8} & \textit{51.9} & \textit{64.2} \\
Qwen3-ASR + Qwen3-ForcedAligner \citep{shi2026qwen3asrtechnicalreport} & \textit{69.0} & \textit{69.7} & \textit{70.2} & \textit{53.2} & \textit{30.6} & \textit{12.0} & \textit{49.0} & \textit{57.3} \\
CrisperWhisper 2.0$^{\dagger}$ \citep{wagner2026transcriptionpolicylatentvariable} & 60.9 & 69.3 & 66.2 & 58.8 & 46.4 & 13.6 & 41.7 & 54.5 \\
Granite Speech 4.1 Plus \citep{ibmgranite2026granitespeech41plus,Fan_2026} & \textit{25.9} & \textit{78.4} & \textit{83.2} & \textit{81.4} & \textit{77.8} & \textit{68.0} & \textit{16.3} & \textit{49.6} \\
Nemotron-3.5-Transcribe-30B \citep{nvidia2026nemotron35transcribetechnicalreport} & \textit{31.0} & \textit{23.1} & \textit{25.3} & \textit{23.3} & \textit{22.1} & \textit{18.8} & \textit{29.6} & \textit{26.5} \\
Nemotron-3.5-Transcribe-30B (FP8) \citep{nvidia2026nemotron35transcribetechnicalreport} & 31.1 & 23.2 & 25.1 & 23.3 & 22.1 & 18.8 & 28.5 & 26.3 \\
Whisper large-v3 + WhisperX \citep{radford2022robustspeechrecognitionlargescale,bain2023whisperxtimeaccuratespeechtranscription} & \textit{22.0} & \textit{32.7} & \textit{30.4} & \textit{28.5} & \textit{26.5} & \textit{18.4} & \textit{23.0} & \textit{25.9} \\
Parakeet-TDT-0.6B-v3 \citep{sekoyan2025canary1bv2parakeettdt06bv3efficient,xu2023efficientsequencetransductionjointly} & \textit{15.1} & \textit{19.5} & \textit{19.3} & \textit{19.1} & \textit{18.7} & \textit{16.7} & \textit{11.8} & \textit{16.2} \\
Whisper large-v3-turbo + WhisperX \citep{radford2022robustspeechrecognitionlargescale,bain2023whisperxtimeaccuratespeechtranscription} & 7.9 & 13.3 & 11.1 & 8.9 & 6.1 & 1.6 & 7.5 & 8.9 \\
\midrule
\multicolumn{9}{l}{\textit{APIs}} \\
MAI-Transcribe-2.5 & 75.0 & 81.9 & 82.7 & 82.1 & 80.7 & \textbf{76.4} & 60.2 & 74.4 \\
Olign v1 (1.2.2) & \textit{79.8} & \textit{83.3} & \textit{81.8} & \textit{76.2} & \textit{62.1} & \textit{29.6} & \textit{55.0} & \textit{70.1} \\
Google Chirp 2 & \textit{72.4} & \textit{70.6} & \textit{71.5} & \textit{69.0} & \textit{65.4} & \textit{54.3} & \textit{58.4} & \textit{66.6} \\
Zoom Scribe v2.1 Pro & \textit{77.3} & \textit{62.2} & \textit{60.7} & \textit{37.4} & \textit{13.3} & \textit{2.1} & \textit{59.6} & \textit{56.9} \\
Fish Audio Transcribe 1 Pro & 70.0 & 69.5 & 70.3 & 53.6 & 30.7 & 12.1 & 43.5 & 56.2 \\
Gemini 3.5 Transcribe & \textit{46.8} & \textit{45.4} & \textit{43.6} & \textit{41.0} & \textit{36.4} & \textit{27.2} & \textit{35.8} & \textit{41.3} \\
Modulate Velma-2 English VFast & \textit{42.8} & \textit{40.2} & \textit{40.2} & \textit{39.6} & \textit{38.8} & \textit{34.9} & \textit{35.1} & \textit{39.1} \\
ElevenLabs Scribe v2 & \textit{30.5} & \textit{34.6} & \textit{33.6} & \textit{34.2} & \textit{34.9} & \textit{33.4} & \textit{31.6} & \textit{32.7} \\
ElevenLabs Scribe v3 & \textit{30.5} & \textit{33.9} & \textit{32.8} & \textit{33.1} & \textit{33.2} & \textit{30.5} & \textit{31.7} & \textit{32.1} \\
\specialrule{\lightrulewidth}{\aboverulesep}{1pt}\specialrule{\lightrulewidth}{0pt}{\belowrulesep}
\multicolumn{9}{l}{\textbf{FA}} \\
\multicolumn{9}{l}{\textit{Open models}} \\
\rowcolor{oursrow}cohere-transcribe-2.0, boundary head & 88.0 & 88.4 & 87.9 & 85.8 & 82.6 & 76.2 & 73.0 & 83.1 \\
\rowcolor{oursrow}cohere-transcribe-2.0-nano, boundary head & 87.3 & \textbf{88.8} & \textbf{88.4} & \textbf{86.5} & \textbf{83.6} & 78.4 & 73.4 & \textbf{83.4} \\
\rowcolor{oursrow}cohere-transcribe-2.0, CTC mode & \textit{71.5} & \textit{72.6} & \textit{72.6} & \textit{72.2} & \textit{71.3} & \textit{67.6} & \textit{55.8} & \textit{67.7} \\
\rowcolor{oursrow}cohere-transcribe-2.0-nano, CTC mode & \textit{69.9} & \textit{72.4} & \textit{73.2} & \textit{72.9} & \textit{71.9} & \textit{69.3} & \textit{54.4} & \textit{67.1} \\
FuseAlign \citep{vaidya2026fusealignforcedalignmentwild,zyphra2026fusealign} & 83.2 & 80.6 & 82.7 & 82.9 & 82.3 & \textbf{81.2} & \textbf{82.2} & 82.1 \\
nyra-FA (0.3.0)$^{\dagger}$ \citep{wagner2026noiserobustforcedalignmentspontaneous} & \textbf{90.7} & 86.5 & 86.7 & 84.5 & 79.0 & 62.6 & 70.4 & 81.4 \\
nyra-FA (0.2.5)$^{\dagger}$ \citep{wagner2026noiserobustforcedalignmentspontaneous} & 88.7 & 82.1 & 83.0 & 81.5 & 75.7 & 49.8 & 72.1 & 78.8 \\
MFA 3.3.9, wide beam \citep{McAuliffe_2017} & 86.7 & 84.5 & 81.5 & 59.1 & 40.2 & 19.9 & 58.2 & 69.9 \\
MFA 3.4 \citep{McAuliffe_2017} & \textit{83.7} & \textit{84.8} & \textit{81.3} & \textit{59.7} & \textit{40.2} & \textit{13.2} & \textit{61.5} & \textit{69.6} \\
PocketSphinx \citep{Huggins_Daines_2006} & \textit{83.7} & \textit{77.2} & \textit{79.3} & \textit{64.9} & \textit{48.2} & \textit{24.7} & \textit{59.7} & \textit{68.7} \\
BFA 2.1 \citep{rehman2026bfamultilingualneuralforced} & \textit{73.6} & \textit{77.7} & \textit{72.6} & \textit{58.9} & \textit{49.3} & \textit{38.5} & \textit{52.5} & \textit{64.7} \\
Qwen3-ForcedAligner \citep{shi2026qwen3asrtechnicalreport} & 74.9 & 70.8 & 70.8 & 51.5 & 29.7 & 13.2 & 44.6 & 57.9 \\
MMS-FA$^{\dagger}$ \citep{pratap2023scalingspeechtechnology1000} & 49.9 & 51.3 & 50.8 & 50.3 & 49.5 & 46.9 & 37.5 & 47.0 \\
WhisperX aligner \citep{bain2023whisperxtimeaccuratespeechtranscription} & \textit{34.4} & \textit{33.8} & \textit{33.4} & \textit{32.2} & \textit{30.8} & \textit{22.0} & \textit{33.8} & \textit{32.9} \\
NeMo Forced Aligner \citep{rastorgueva23_interspeech} & 20.4 & 19.3 & 20.1 & 22.2 & 23.9 & 25.7 & 18.1 & 20.2 \\
\midrule
\multicolumn{9}{l}{\textit{APIs}} \\
Olign v1 (1.2.2) & 87.9 & 86.1 & 84.9 & 79.8 & 66.1 & 32.7 & 53.1 & 73.2 \\
ElevenLabs Cue & 32.4 & 32.5 & 31.7 & 32.7 & 33.8 & 35.3 & 33.5 & 32.9 \\
\bottomrule
\end{tabular}
\caption{Nyra Speech Timing Benchmark \citep{nyrahealth2026nyraspeechtimingbenchmark} (as of 4 December 2026, commit 126afb1), reporting word timestamp \Fone{50} (\%, higher is better; a word is a hit when both boundaries fall within 50\ms) on Buckeye speakers s10--s18, 1,626 TIMIT test utterances (clean and with white noise), and stuttered speech from FluencyBank. Both the subsets and scorer differ from FA-Bench (Table~\ref{tab:ts-fabench}), so scores are not comparable across tables. \textit{Italic} rows are our runs with Nyra's scorer; all other rows are published Nyra results. $^{*}$Our equal-weight average of Buckeye, clean TIMIT, noisy TIMIT (mean of the four SNRs), and FluencyBank (the Nyra column of Table~\ref{tab:ts-suite}), as Nyra publishes no average. $^{\dagger}$Open weights under a non-commercial license.}
\label{tab:ts-nyra}
\end{table}

\begin{figure}[htbp]
\centering
\includegraphics[width=\textwidth]{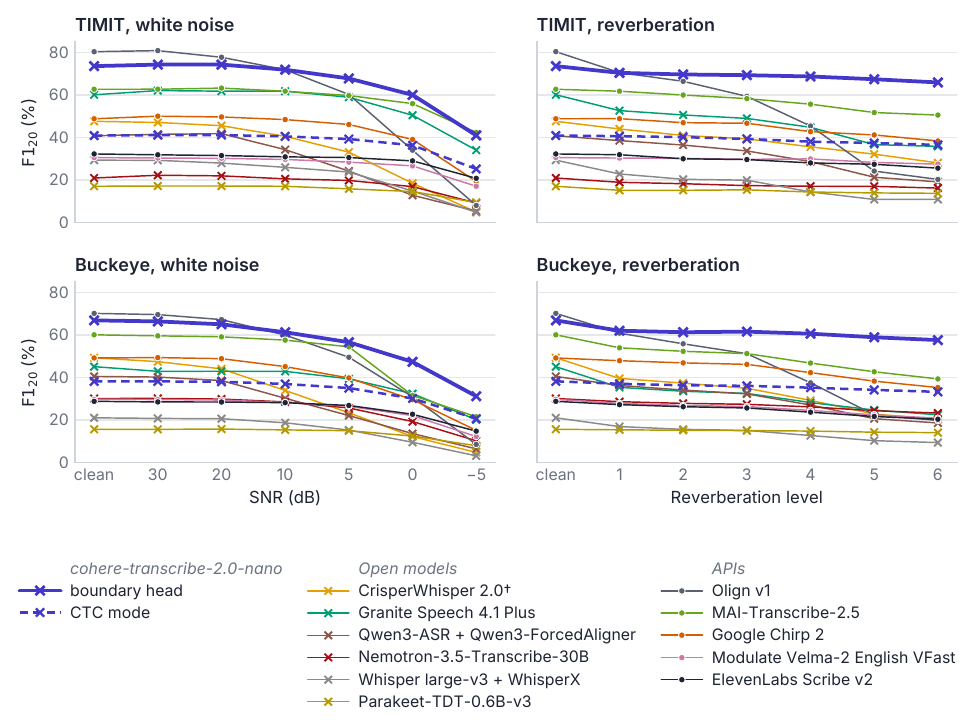}
\caption{Word timestamp \Fone{20} (\%) in ASR+TS as the audio degrades: Figure~\ref{fig:ts-robustness} for the ASR+TS rows of Table~\ref{tab:ts-suite}, on the same sets and levels. $^{\dagger}$Open weights under a non-commercial license.}
\label{fig:ts-robustness-asr}
\end{figure}

\paragraph{Supporting metrics.} Table~\ref{tab:ts-mbe} reports mean word boundary error over the matched boundaries behind Table~\ref{tab:ts-suite}, Table~\ref{tab:ts-wer} reports the underlying word error rates of the ASR+TS track, and Figure~\ref{fig:ts-robustness-asr} repeats Figure~\ref{fig:ts-robustness} for ASR+TS (where \Fone{20} reflects both timing and recognition errors).

\begin{table}[t]
\centering
\scriptsize
\setlength{\tabcolsep}{3pt}
\begin{tabular}{lrrrrrrrrrr}
\toprule
 & \multicolumn{3}{c}{TIMIT} & \multicolumn{3}{c}{Buckeye} & FluencyBank & \multicolumn{2}{c}{DoReCo} & IFA \\
\cmidrule(lr){2-4}\cmidrule(lr){5-7}\cmidrule(lr){8-8}\cmidrule(lr){9-10}\cmidrule(lr){11-11}
Model & clean & noise & reverb. & clean & noise & reverb. & stuttering & en & fr & nl \\
\midrule
\multicolumn{11}{l}{\textbf{ASR+TS}} \\
\multicolumn{11}{l}{\textit{Open models}} \\
\rowcolor{oursrow}cohere-transcribe-2.0, boundary head & 16.5 & 20.9 & 18.5 & 19.7 & 25.8 & 22.1 & 48.1 & \textbf{23.4} & \textbf{25.2} & \textbf{19.2} \\
\rowcolor{oursrow}cohere-transcribe-2.0-nano, boundary head & \textbf{16.1} & \textbf{19.6} & \textbf{17.6} & \textbf{18.8} & \textbf{24.8} & \textbf{20.9} & \textbf{41.4} & 23.7 & 25.7 & \textbf{19.2} \\
\rowcolor{oursrow}cohere-transcribe-2.0, CTC mode & 28.6 & 31.2 & 30.5 & 32.7 & 36.0 & 34.8 & 58.9 & 33.7 & 34.8 & 29.2 \\
\rowcolor{oursrow}cohere-transcribe-2.0-nano, CTC mode & 28.6 & 29.9 & 30.3 & 31.0 & 34.4 & 33.1 & 52.9 & 34.3 & 36.8 & 29.6 \\
CrisperWhisper 2.0$^{\dagger}$ \citep{wagner2026transcriptionpolicylatentvariable} & 32.9 & 64.7 & 43.2 & 31.6 & 69.3 & 54.6 & 97.9 & 63.0 & 77.8 & 41.8 \\
Granite Speech 4.1 Plus \citep{ibmgranite2026granitespeech41plus,Fan_2026} & 22.3 & 25.2 & 30.3 & 37.8 & 47.2 & 52.1 & 566.2 & 40.6 & 70.2 & n/a \\
Qwen3-ASR + Qwen3-ForcedAligner \citep{shi2026qwen3asrtechnicalreport} & 29.9 & 84.1 & 53.4 & 31.2 & 112.1 & 60.2 & 201.1 & 39.0 & 46.5 & n/a \\
Nemotron-3.5-Transcribe-30B \citep{nvidia2026nemotron35transcribetechnicalreport} & 57.8 & 62.8 & 62.3 & 47.2 & 58.0 & 51.1 & 96.9 & 56.2 & 52.1 & 52.2 \\
Whisper large-v3 + WhisperX \citep{radford2022robustspeechrecognitionlargescale,bain2023whisperxtimeaccuratespeechtranscription} & 45.6 & 86.9 & 59.0 & 58.1 & 148.4 & 77.1 & 305.2 & 58.0 & 82.4 & 57.9 \\
Parakeet-TDT-0.6B-v3 \citep{sekoyan2025canary1bv2parakeettdt06bv3efficient,xu2023efficientsequencetransductionjointly} & 74.0 & 74.6 & 83.9 & 75.8 & 78.9 & 81.2 & 134.2 & 74.5 & 83.2 & 72.8 \\
\midrule
\multicolumn{11}{l}{\textit{APIs}} \\
Olign v1 & \textbf{14.1} & 62.3 & 79.8 & \textbf{17.9} & 50.1 & 62.5 & 69.9 & 25.4 & n/a & n/a \\
MAI-Transcribe-2.5 & 21.0 & 22.4 & 23.4 & 22.0 & 25.1 & 27.5 & 55.9 & 25.8 & \textbf{24.4} & 21.9 \\
Google Chirp 2 & 28.0 & 31.5 & 31.4 & 24.8 & 40.2 & 29.1 & 65.6 & 28.3 & 31.7 & 31.0 \\
Modulate Velma-2 English VFast & 42.4 & 49.4 & 45.7 & 41.8 & 62.7 & 49.8 & 88.0 & 46.9 & n/a & n/a \\
ElevenLabs Scribe v2 & 42.8 & 44.9 & 45.1 & 44.2 & 50.0 & 48.2 & 75.8 & 43.6 & 40.3 & 38.8 \\
\specialrule{\lightrulewidth}{\aboverulesep}{1pt}\specialrule{\lightrulewidth}{0pt}{\belowrulesep}
\multicolumn{11}{l}{\textbf{FA}} \\
\multicolumn{11}{l}{\textit{Open models}} \\
\rowcolor{oursrow}cohere-transcribe-2.0, boundary head & 16.8 & 22.6 & 18.9 & 20.8 & 30.6 & 23.3 & 62.5 & \textbf{25.7} & \textbf{25.6} & \textbf{20.1} \\
\rowcolor{oursrow}cohere-transcribe-2.0-nano, boundary head & \textbf{16.0} & \textbf{21.8} & \textbf{18.1} & 20.5 & 29.8 & \textbf{22.9} & 61.3 & 26.2 & 26.4 & 20.9 \\
\rowcolor{oursrow}cohere-transcribe-2.0, CTC mode & 28.4 & 31.7 & 30.5 & 33.3 & 38.5 & 35.4 & 72.5 & 33.5 & 34.3 & 30.0 \\
\rowcolor{oursrow}cohere-transcribe-2.0-nano, CTC mode & 28.5 & 30.6 & 30.2 & 31.6 & 35.9 & 33.5 & 71.6 & 33.9 & 35.3 & 31.0 \\
nyra-FA$^{\dagger}$ \citep{wagner2026noiserobustforcedalignmentspontaneous} & 22.4 & 79.4 & 51.9 & \textbf{18.5} & 89.8 & 45.8 & 68.7 & 28.1 & n/a & n/a \\
PocketSphinx \citep{Huggins_Daines_2006} & 24.5 & 74.7 & 41.2 & 20.5 & 78.5 & 42.2 & 106.7 & 28.6 & 41.5 & 29.4 \\
MFA 3.4 \citep{McAuliffe_2017} & 18.5 & 87.9 & 40.3 & 20.0 & 85.8 & 48.4 & 180.1 & 27.1 & 36.3 & 118.1 \\
BFA 2.1 \citep{rehman2026bfamultilingualneuralforced} & 20.7 & 53.1 & 46.5 & 26.2 & 67.2 & 53.2 & 119.9 & 34.4 & 41.3 & 32.7 \\
FuseAlign \citep{vaidya2026fusealignforcedalignmentwild,zyphra2026fusealign} & 25.9 & 25.1 & 29.4 & 23.4 & \textbf{26.2} & 28.9 & \textbf{60.9} & 26.5 & 34.6 & 28.1 \\
Qwen3-ForcedAligner \citep{shi2026qwen3asrtechnicalreport} & 29.8 & 84.9 & 50.7 & 32.5 & 118.7 & 57.4 & 104.2 & 40.7 & 44.7 & n/a \\
MMS-FA$^{\dagger}$ \citep{pratap2023scalingspeechtechnology1000} & 36.5 & 42.9 & 39.7 & 40.7 & 54.0 & 51.3 & 150.6 & 43.7 & 39.9 & 36.5 \\
WhisperX aligner \citep{bain2023whisperxtimeaccuratespeechtranscription} & 47.0 & 94.8 & 58.2 & 48.2 & 142.7 & 63.8 & 123.7 & 49.0 & 64.2 & 49.4 \\
\midrule
\multicolumn{11}{l}{\textit{APIs}} \\
Olign v1 & \textbf{13.9} & 95.5 & 95.7 & \textbf{16.6} & 145.3 & 176.5 & 79.9 & \textbf{24.5} & n/a & n/a \\
ElevenLabs Cue & 43.0 & 45.4 & 45.3 & 44.3 & 52.3 & 48.2 & 94.0 & 41.5 & 38.8 & 38.8 \\
\bottomrule
\end{tabular}
\caption{Word boundary error (ms, lower is better): the mean absolute error of the word starts and ends that FA-Bench's scorer matches to the reference in Table~\ref{tab:ts-suite}, on the same sets and from the same runs. In ASR+TS these are the words a system transcribed, so the errors leave out the words it missed or misrecognized (Table~\ref{tab:ts-wer}). Noise and reverberation (reverb.) average the levels of Table~\ref{tab:ts-suite}. $^{\dagger}$Open weights under a non-commercial license.}
\label{tab:ts-mbe}
\end{table}

\begin{table}[t]
\centering
\scriptsize
\setlength{\tabcolsep}{3pt}
\begin{tabular}{lrrrrrrrrrr}
\toprule
 & \multicolumn{3}{c}{TIMIT} & \multicolumn{3}{c}{Buckeye} & FluencyBank & \multicolumn{2}{c}{DoReCo} & IFA \\
\cmidrule(lr){2-4}\cmidrule(lr){5-7}\cmidrule(lr){8-8}\cmidrule(lr){9-10}\cmidrule(lr){11-11}
Model & clean & noise & reverb. & clean & noise & reverb. & stuttering & en & fr & nl \\
\midrule
\multicolumn{11}{l}{\textit{Open models}} \\
\rowcolor{oursrow}cohere-transcribe-2.0 & \textbf{1.9} & 10.0 & \textbf{2.5} & \textbf{8.9} & 22.3 & \textbf{10.3} & \textbf{13.6} & \textbf{22.8} & \textbf{12.8} & \textbf{12.0} \\
\rowcolor{oursrow}cohere-transcribe-2.0-nano & 2.2 & 10.7 & 3.7 & 9.2 & \textbf{22.1} & 11.9 & 16.4 & 25.9 & 15.6 & 13.5 \\
CrisperWhisper 2.0$^{\dagger}$ \citep{wagner2026transcriptionpolicylatentvariable} & 2.4 & 19.4 & 7.5 & 10.8 & 32.7 & 20.2 & 19.4 & 29.5 & 18.5 & 16.2 \\
Granite Speech 4.1 Plus \citep{ibmgranite2026granitespeech41plus,Fan_2026} & 2.9 & 11.0 & 7.0 & 10.4 & 22.6 & 17.0 & 25.9 & 29.9 & 43.9 & n/a \\
Qwen3-ASR + Qwen3-ForcedAligner \citep{shi2026qwen3asrtechnicalreport} & 2.1 & \textbf{9.6} & 3.6 & 10.2 & 23.4 & 13.0 & 18.7 & 24.7 & 16.4 & n/a \\
Nemotron-3.5-Transcribe-30B \citep{nvidia2026nemotron35transcribetechnicalreport} & 2.2 & 16.0 & 4.9 & 9.1 & 28.3 & 14.8 & 14.3 & 31.5 & 15.9 & 13.7 \\
Whisper large-v3 + WhisperX \citep{radford2022robustspeechrecognitionlargescale,bain2023whisperxtimeaccuratespeechtranscription} & 2.9 & 14.9 & 34.1 & 14.2 & 29.7 & 26.8 & 27.7 & 28.4 & 23.8 & 14.2 \\
Parakeet-TDT-0.6B-v3 \citep{sekoyan2025canary1bv2parakeettdt06bv3efficient,xu2023efficientsequencetransductionjointly} & 2.2 & 13.2 & 4.8 & 11.0 & 26.0 & 13.9 & 15.6 & 26.2 & 19.9 & 15.9 \\
\midrule
\multicolumn{11}{l}{\textit{APIs}} \\
Olign v1 & 2.2 & 13.3 & 4.8 & 9.9 & 27.4 & 13.6 & 15.7 & 26.6 & n/a & n/a \\
MAI-Transcribe-2.5 & 2.4 & \textbf{6.5} & 2.5 & 9.7 & 30.1 & 12.0 & 17.2 & 23.2 & \textbf{11.0} & 12.1 \\
Google Chirp 2 & 4.2 & 19.0 & 8.1 & 13.1 & 32.6 & 19.7 & 24.2 & 35.4 & 20.8 & 15.0 \\
Modulate Velma-2 English VFast & 2.1 & 7.7 & 3.1 & 10.9 & \textbf{21.5} & 13.6 & 19.1 & 23.7 & n/a & n/a \\
ElevenLabs Scribe v2 & 2.0 & 11.2 & 4.3 & 10.7 & 24.4 & 14.6 & 17.1 & 24.3 & 13.6 & 12.2 \\
\bottomrule
\end{tabular}
\caption{Word error rate (\%, lower is better) of the ASR+TS systems in Table~\ref{tab:ts-suite}, on its sets, from the same runs and with the same scorer. A word that is missed or misrecognized cannot be a timestamp hit, so a system's F1 there reflects these errors as well as its timing. FA-Bench's scorer matches words after lowercasing and removing punctuation only, without the text normalization of Appendix~D, so these rates are not comparable with those of Table~\ref{tab:asr}. Noise and reverberation (reverb.) average the levels of Table~\ref{tab:ts-suite}. Our two timestamp modes share one transcript. $^{\dagger}$Open weights under a non-commercial license.}
\label{tab:ts-wer}
\end{table}

\FloatBarrier
\section*{Appendix B: vLLM throughput benchmark}

This appendix gives the full setup and results (Table~\ref{tab:vllm-rtfx}) of the throughput measurements in Section~3.3 (Figure~\ref{fig:vllm-rtfx}).

\paragraph{Hardware.} One NVIDIA H100 80GB (SXM) GPU. The server process is pinned to 16 vCPUs (8 physical cores and their hyperthreads) on the GPU's NUMA node, and the benchmark client to 8 other vCPUs of the same node, so the client never takes server cores. One server runs at a time, and nothing else runs on the GPU.

\paragraph{Audio.} The six full earnings calls of Artificial Analysis's cleaned Earnings-22 release \citep{delrio2022earnings22practicalbenchmarkaccents,artificialanalysis2026earnings22cleaned} (whose recordings overlap ESB's unofficial training split; Appendix~E), 875 to 1,344\,s long, mono MP3 at 16, 22.05 or 24\,kHz. Each pass sends 128 requests in the mix that \texttt{vllm bench serve} draws from this dataset with 128 prompts: the recordings shuffled with seed 0, then filled to 128 by seeded random choice, so each recording appears 18 to 29 times and the pass totals 41.2 hours (148,332\,s) of audio. Offline and once per file, we downmix to mono and resample to 16\,kHz, so no server spends time resampling, then add Gaussian noise with a standard deviation of $2 \times 10^{-4}$ (about $-74$\,dBFS, inaudible) with a separate seed for every copy, and re-encode as 32\,kbit/s constant-bitrate MP3 (the originals are about 30\,kbit/s). All copies differ at the byte level, so no cache or deduplication can help and every request is decoded and transcribed in full. We generate 12 sets of 128 files that share the mix and differ only in the noise: the warm-up pass uses the first set, and each measured pass a new one.

\paragraph{Client and requests.} \texttt{vllm bench serve} sends one whole recording per request to the OpenAI-compatible \texttt{/v1/audio/transcriptions} endpoint; the NeMo plugin requires the chat endpoint, \texttt{/v1/chat/completions}, with the audio as input. Each pass is a closed loop that keeps 128 requests in flight until all 128 are done, with no rate limit. Responses are not streamed: a streamed response emits a recording's chunks in order, while a non-streamed request lets the server process all its chunks at once. Requests without timestamps ask for \texttt{json}; requests with word timestamps ask for \texttt{verbose\_json} at word granularity. The client asks for temperature 0 and otherwise uses each model's default decoding. Output length is capped only by each server's context, except for \texttt{granite-speech-4.1-2b-plus} (Table~\ref{tab:vllm-settings}; we raise the client's default of 1,024 tokens per request to 32,768), and we checked every pass for complete transcripts.

\paragraph{Long audio.} Our models split each recording into chunks of up to 35\,s, choosing each split at the lowest-energy point in the chunk's last 5\,s, and transcribe the chunks in parallel. Whisper and Qwen3-ASR transcribe 30\,s windows, \texttt{parakeet-tdt-0.6b-v3} and \texttt{granite-speech-4.1-2b-plus} (with timestamps) use 120\,s chunks, and the remaining models take the whole recording in one request.

\paragraph{Servers.} The other models run on upstream vLLM 0.33, unmodified, and \texttt{NVIDIA-Nemotron-3.5-Transcribe-30B-A4B} also on vLLM 0.32 with NVIDIA's NeMo vLLM plugin, the configuration NVIDIA documents. Ours run with the official vLLM Docker image, with the same configuration with and without timestamps. Every server runs with prefix caching and the multimodal processor cache off, 90\% GPU memory utilization, and decode CUDA graphs captured up to its maximum number of sequences. For Qwen3-ASR with word timestamps, the client sends 30\,s chunks to the ASR server and then each transcript with its audio to a \texttt{Qwen3-ForcedAligner-0.6B} server \citep{shi2026qwen3asrtechnicalreport} on the same GPU; the ASR server keeps its best settings with 60\% of the GPU memory, and the aligner gets 25\%. \texttt{parakeet-tdt-0.6b-v3} runs through the out-of-tree vLLM Parakeet plugin. For \texttt{granite-speech-4.1-2b-plus} with word timestamps, the client sends 120\,s chunks to the chat endpoint with the model card's timestamp prompt. Each model uses its best settings from a prior sweep over the maximum number of concurrent sequences, the number of audio preprocessing workers, the token budget per step and kernel options (Table~\ref{tab:vllm-settings}).

\begin{table}[htbp]
\centering
\scriptsize
\renewcommand{\arraystretch}{0.9}
\begin{tabular}{@{}lrrp{0.53\textwidth}@{}}
\toprule
Model & Sequences & Workers & Other settings \\
\midrule
\texttt{cohere-transcribe-2.0} & 1,024 & 3 & token budget 16,384 per step \\
\texttt{cohere-transcribe-2.0-nano} & 1,024 & 3 & token budget 16,384 per step \\
\texttt{cohere-transcribe-03-2026} & 1,024 & 3 & token budget 16,384 per step \\
\texttt{whisper-large-v3-turbo} & 1,024 & 2 & -- \\
\texttt{Qwen3-ASR-1.7B} & 512 & 4 & -- \\
\texttt{Qwen3-ASR-0.6B} & 512 & 2 & -- \\
\texttt{Fun-ASR-Nano-2512} & 4,096 & 6 & token budget 16,384 per step \\
\texttt{Nemotron-3.5-Transcribe-30B}, FP8 & 1,024 & 4 & context 65,536 tokens, token budget 16,384 per step, multi-token prediction with 2 speculative tokens \\
\texttt{Nemotron-3.5-Transcribe-30B}, bf16 & 128 & 3 & as FP8 \\
\texttt{Voxtral-Mini-3B} & 512 & 2 & Mistral tokenizer, configuration and weight formats \\
\texttt{MOSS-Transcribe-Diarize} & 1,024 & 2 & up to 32,768 new tokens \\
\texttt{granite-speech-5.0-2b} & 4,096 & 6 & token budget 16,384 per step \\
\texttt{granite-speech-4.1-2b-plus} & 4,096 & 2 & token budget 16,384 per step; no repetition penalty; output capped at 12 tokens per audio second \\
\texttt{parakeet-tdt-0.6b-v3} & 512 & 4 & vLLM Parakeet plugin; 120\,s audio chunks \\
Nemotron, NeMo plugin, FP8 / bf16 & 192 / 64 & -- & token budget 4,096 / 16,384 per step, multi-token prediction with 2 speculative tokens \\
\bottomrule
\end{tabular}
\caption{Server settings for Table~\ref{tab:vllm-rtfx}: the maximum number of concurrent sequences, the number of audio preprocessing workers and other settings, each the best of a per-model sweep.}
\label{tab:vllm-settings}
\end{table}

\paragraph{Procedure.} For each model we start a fresh server, wait until it is ready and run one unmeasured warm-up pass. The server then runs 3 measured passes, and a second fresh server 5 more, for 8 measured passes per model. The exceptions are the NeMo plugin servers without timestamps (3 passes on one server) and \texttt{Qwen3-ASR-1.7B} with timestamps (7 passes). In some passes of \texttt{Fun-ASR-Nano-2512}, \texttt{granite-speech-5.0-2b} and \texttt{Nemotron-3.5-Transcribe-30B} FP8 (native without timestamps, and the NeMo plugin with timestamps), a few requests kept generating long after the rest had finished. For these we report the mean of the passes without such a tail, which favors these models: over all 8 passes they reach 1,675, 1,947, 836 and 768 RTFx. We report the mean RTFx across measured passes as computed by \texttt{vllm bench serve}.

\begin{table}[htbp]
\centering
\scriptsize
\setlength{\tabcolsep}{4pt}
\begin{tabular}{lrr}
\toprule
 & \multicolumn{2}{c}{RTFx} \\
\cmidrule(lr){2-3}
Model & ASR & ASR+TS \\
\midrule
\multicolumn{3}{l}{\emph{Ours, official vLLM Docker image}} \\
\rowcolor{oursrow}cohere-transcribe-2.0 & 4{,}310 & 3{,}969 \\
\rowcolor{oursrow}cohere-transcribe-2.0-nano & \textbf{8{,}120} & \textbf{6{,}115} \\
cohere-transcribe-03-2026 \citep{mack2026coheretranscribe032026} & 2{,}735 & n/a \\
\midrule
\multicolumn{3}{l}{\emph{Upstream vLLM 0.33}} \\
whisper-large-v3-turbo \citep{radford2022robustspeechrecognitionlargescale} & 3{,}479 & n/a \\
Qwen3-ASR-1.7B \citep{shi2026qwen3asrtechnicalreport} & 2{,}786 & 926 \\
Qwen3-ASR-0.6B & 2{,}819 & 923 \\
Fun-ASR-Nano-2512 \citep{an2025funasrtechnicalreport} & 2{,}520 & n/a \\
granite-speech-5.0-2b \citep{granite-speech-5.0-2b} & 2{,}339 & n/a \\
granite-speech-4.1-2b-plus \citep{ibmgranite2026granitespeech41plus,Fan_2026} & 2{,}251 & 495 \\
parakeet-tdt-0.6b-v3 \citep{sekoyan2025canary1bv2parakeettdt06bv3efficient} & 1{,}857 & n/a \\
Nemotron-3.5-Transcribe-30B, FP8 \citep{nvidia2026nemotron35transcribetechnicalreport} & 880 & n/a \\
Nemotron-3.5-Transcribe-30B, bf16 & 517 & n/a \\
Voxtral-Mini-3B \citep{liu2025voxtral} & 362 & n/a \\
MOSS-Transcribe-Diarize \citep{ai2026mosstranscribediarizetechnical} & 184 & n/a \\
\midrule
\multicolumn{3}{l}{\emph{vLLM 0.32 with NVIDIA's NeMo vLLM plugin}} \\
Nemotron-3.5-Transcribe-30B, FP8 & 1{,}039 & 809 \\
Nemotron-3.5-Transcribe-30B, bf16 & 545 & 499 \\
\bottomrule
\end{tabular}
\caption{Online serving throughput on vLLM (RTFx, higher is better) on whole Earnings-22 recordings of about 20 minutes, 128 concurrent requests on one H100 (setup in Section~3.3 and Appendix~B). ASR+TS: transcript with word timestamps, where the model's vLLM serving path supports them (for our models, in 80\ms CTC mode); for Qwen3-ASR, with \texttt{Qwen3-ForcedAligner-0.6B} on the same GPU, and for \texttt{granite-speech-4.1-2b-plus}, with its timestamp prompt on the chat endpoint. Best result in each column is in \textbf{bold}.}
\label{tab:vllm-rtfx}
\end{table}

\FloatBarrier
\section*{Appendix C: Additional ASR results}

\subsection*{C.1 Transcription mode details}
\paragraph{Clean and verbatim modes.} Table~\ref{tab:nyra} compares both modes on the Nyra verbatim benchmark. In English verbatim mode, \texttt{cohere-transcribe-2.0} achieves the lowest verbatim WER of any model, at 3.64\%, and a disfluency F1 of 84.7, ahead of all APIs and close to \texttt{parakeet-tdt-0.6b-v3} at 85.5. Switching to clean mode drops fillers and lowers clean-reference WER to 11.79\%, behind only \texttt{NVIDIA-Nemotron-3.5-Transcribe-30B-A4B} in its clean mode. In German, our two models lead all open models on both verbatim WER and disfluency F1, though the top APIs remain ahead.

\begin{table}[t]
\centering
\small
\setlength{\tabcolsep}{4pt}
\begin{tabular}{@{}lrrrrrr@{}}
\toprule
 & \multicolumn{3}{c}{English} & \multicolumn{3}{c}{German} \\
\cmidrule(lr){2-4}\cmidrule(lr){5-7}
Model & verbatim & clean & disfl. & verbatim & clean & disfl. \\
 & WER$\downarrow$ & WER$\downarrow$ & F1$\uparrow$ & WER$\downarrow$ & WER$\downarrow$ & F1$\uparrow$ \\
\midrule
\multicolumn{7}{l}{\textit{Open models, 1B parameters and above}} \\
\rowcolor{oursrow}cohere-transcribe-2.0, verbatim & \textbf{3.64} & 18.90 & \textbf{84.65} & \textbf{11.32} & 22.78 & \textbf{68.59} \\
\rowcolor{oursrow}cohere-transcribe-2.0, clean & 9.90 & 11.79 & 21.20 & 22.76 & 6.11 & 3.39 \\
ishiki-asr-1.0 \citep{ishikilabs2026ishikiasr10} & 4.36 & 19.01 & 81.65 & n/a & n/a & n/a \\
Musci-ASR \citep{muscires2026musciasr} & 5.73 & 16.75 & 55.33 & 19.61 & 12.43 & 19.40 \\
Nemotron-3.5-Transcribe-30B (verbatim) \citep{nvidia2026nemotron35transcribetechnicalreport} & 3.82 & 18.81 & 83.80 & 11.55 & 22.40 & 65.89 \\
Nemotron-3.5-Transcribe-30B (clean) \citep{nvidia2026nemotron35transcribetechnicalreport} & 11.35 & \textbf{10.78} & 6.00 & 23.51 & 5.79 & 1.15 \\
Qwen3-ASR-1.7B \citep{shi2026qwen3asrtechnicalreport} & 5.83 & 16.56 & 52.56 & 19.95 & 11.21 & 15.66 \\
\rowcolor{oursrow}cohere-transcribe-03-2026 \citep{mack2026coheretranscribe032026} & 4.78 & 18.08 & 73.69 & 23.33 & 5.91 & 3.81 \\
Voxtral-Small-24B \citep{liu2025voxtral} & 10.46 & 13.09 & 7.04 & 23.52 & 5.22 & 0.58 \\
whisper-large-v3 \citep{radford2022robustspeechrecognitionlargescale} & 10.70 & 13.69 & 9.89 & 24.58 & \textbf{4.46} & 0.58 \\
\midrule
\multicolumn{7}{l}{\textit{Open models below 1B parameters}} \\
\rowcolor{oursrow}cohere-transcribe-2.0-nano, verbatim & 4.21 & 19.41 & 84.42 & \textbf{11.11} & 23.23 & \textbf{68.79} \\
\rowcolor{oursrow}cohere-transcribe-2.0-nano, clean & 10.57 & \textbf{12.19} & 19.89 & 22.97 & \textbf{5.95} & 2.70 \\
thewhisper-large-v3-turbo \citep{thestageai2025thewhisperlargev3turbo} & 4.57 & 19.77 & 84.35 & 19.39 & 11.62 & 17.55 \\
parakeet-ultra \citep{moondream2026parakeetultra} & 4.46 & 19.62 & 84.36 & 23.02 & 6.28 & 3.53 \\
Rumble-2-Flash \citep{reson82026rumble2flash} & 7.56 & 17.09 & 40.89 & 20.18 & 10.82 & 15.15 \\
parakeet-tdt-0.6b-v3 \citep{sekoyan2025canary1bv2parakeettdt06bv3efficient} & \textbf{4.00} & 19.25 & \textbf{85.47} & 23.23 & 6.50 & 5.05 \\
Qwen3-ASR-0.6B \citep{shi2026qwen3asrtechnicalreport} & 5.26 & 18.33 & 71.61 & 20.34 & 11.31 & 17.30 \\
granite-5.0-470m-turboctc \citep{kingsbury2026designibmgranite50} & 11.18 & 13.55 & 9.26 & 23.91 & 6.48 & 2.13 \\
\midrule
\multicolumn{7}{l}{\textit{APIs}} \\
yoob ASR Pro v1 & 5.46 & 16.65 & 57.42 & 20.31 & 10.17 & 11.55 \\
Zoom Scribe v2.1 Pro & 5.75 & 16.72 & 62.94 & n/a & n/a & n/a \\
MAI-Transcribe-2.5 (verbatim) & 6.53 & 16.29 & 46.40 & \textbf{6.12} & 30.73 & \textbf{84.57} \\
MAI-Transcribe-2.5 (clean) & 10.17 & 12.08 & 5.08 & 20.44 & 9.92 & 11.85 \\
Qwen3.1 ASR Flash & 5.39 & 17.59 & 68.07 & 8.68 & 27.25 & 79.03 \\
Voxtral Small Transcribe 3 & 5.51 & 17.26 & 66.81 & 21.80 & 7.40 & 12.53 \\
ElevenLabs Scribe v3 & 4.16 & 19.30 & 81.62 & 6.40 & 30.00 & 81.74 \\
Gemini 3.5 Transcribe & 6.37 & 17.68 & 59.39 & 16.62 & 15.43 & 40.18 \\
OpenAI gpt-transcribe & 7.04 & 15.78 & 42.63 & 21.80 & 7.26 & 3.67 \\
\bottomrule
\end{tabular}
\caption{The Nyra Verbatim Speech Benchmark \citep{nyrahealth2026nyraverbatimspeechbenchmark} measures verbatim transcription of spoken disfluencies (fillers, repetitions and false starts) in English and German. Each sample has both a verbatim and a cleaned (or in the authors' terminology `intended') reference. The predictions of each model are scored against both references. The disfluency F1 is scored against the verbatim reference and is the headline metric. Our runs for every model, with the benchmark's scorer plus one normalization fix: a repeat written with a hyphen in the model's output (``I- I'') counts as a repetition rather than a cut-off word. The fix changes the F1 scores only, not the WERs. Models with a separate clean mode are shown in both modes. Best result in each section is in \textbf{bold} (APIs are not bolded where an open model is better).}
\label{tab:nyra}
\end{table}

\paragraph{Automatic language detection.} Our models can be given the language of the audio, or run with \texttt{language=auto}, in which the language slot of the prompt holds the \texttt{<unklang>} token (Section~2.3.1). In this mode, the model does not predict an explicit language token but is trained to respond with a transcript in the language of the audio. Table~\ref{tab:lang-mode} compares the two modes across the error-rate benchmarks of Table~\ref{tab:asr} plus Common Voice \citep{ardila-etal-2020-common}. Switching to auto mode has a very small effect on WER: generally within noise, and across these runs more often helpful than harmful.

\begin{table}[t]
\centering
\scriptsize
\setlength{\tabcolsep}{6pt}
\begin{tabular}{@{}lrrrrrr@{}}
\toprule
 & \multicolumn{3}{c}{cohere-transcribe-2.0} & \multicolumn{3}{c}{cohere-transcribe-2.0-nano} \\
\cmidrule(lr){2-4}\cmidrule(lr){5-7}
Benchmark & auto & given & $\Delta$ & auto & given & $\Delta$ \\
\midrule
\multicolumn{7}{l}{\textit{Table~\ref{tab:asr} benchmarks (our runs)}} \\
Open ASR Leaderboard, 7 public sets & 4.38 & 4.40 & $-$0.02 & 5.08 & 5.09 & $-$0.01 \\
EdAcc & 11.99 & 11.89 & $+$0.10 & 12.84 & 12.93 & $-$0.09 \\
CHiME-6 & 13.26 & 12.96 & $+$0.30 & 14.92 & 14.97 & $-$0.05 \\
VITW English, 8 conditions & 4.86 & 4.76 & $+$0.10 & 5.57 & 5.73 & $-$0.16 \\
English long-form, 6 sets & 7.77 & 7.75 & $+$0.02 & 8.20 & 8.20 & 0.00 \\
FLEURS, 14 languages & 2.99 & 2.99 & 0.00 & 4.51 & 4.53 & $-$0.02 \\
Arabic leaderboard, 6 sets & 20.80 & 20.93 & $-$0.13 & 23.43 & 23.85 & $-$0.42 \\
SwitchLingua, 8 pairs & 7.05 & 7.42 & $-$0.37 & 14.91 & 14.87 & $+$0.04 \\
\midrule
\multicolumn{7}{l}{\textit{Short-clip benchmark (not in Table~\ref{tab:asr})}} \\
Common Voice, 13 languages & 4.53 & 4.40 & $+$0.13 & 6.97 & 6.59 & $+$0.38 \\
\bottomrule
\end{tabular}
\caption{\texttt{language=auto} against the language given, for our models in verbatim mode (WER, \%; CER where the main tables use it). $\Delta$ = auto $-$ given, so a positive $\Delta$ means auto mode is worse. Our runs, not the leaderboards' official ones, so the leaderboard averages can differ slightly from Table~\ref{tab:asr}. Both modes are verbatim except on SPGISpeech, which is in clean mode as in Table~\ref{tab:asr}. Arabic sets are scored with our normalizer rather than the leaderboard's. Common Voice \citep{ardila-etal-2020-common} is included only to compare the two modes on short clips; we do not report it elsewhere because its splits change between releases.}
\label{tab:lang-mode}
\end{table}

\begin{figure}[htbp]
\centering
\includegraphics[width=\textwidth]{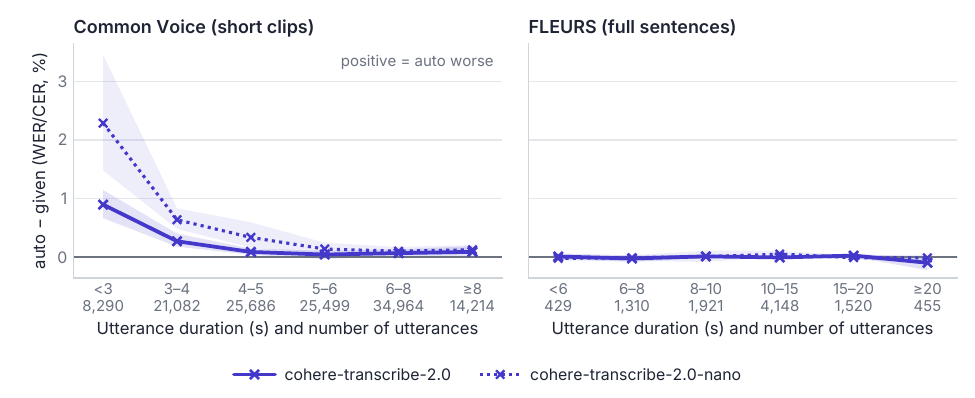}
\caption{Error-rate difference (\texttt{language=auto} minus language given; positive means auto mode is worse) by utterance duration, macro-averaged across languages with at least 20 utterances in the bin (14 languages on FLEURS, 13 excluding zh on Common Voice; excluding doom-looped utterances), with 95\% paired bootstrap confidence intervals. FLEURS has almost no clips under 4\,s (18 of 9,911 utterances), so its first bin falls in the $\ge$4\,s regime.}
\label{fig:lid-length}
\end{figure}

The main exception is very short clips, where the model has little speech from which to infer the language. On Common Voice (averaged over 13 languages, many of whose clips are a single word or short phrase), auto mode increases WER by 0.13 percentage points (pp) for \texttt{cohere-transcribe-2.0} and 0.38\,pp for \texttt{cohere-transcribe-2.0-nano}. Figure~\ref{fig:lid-length} shows that almost all of this gap comes from clips under 4\,s (0.90 and 2.29\,pp below 3\,s, mostly from transcribing a word or two in another language); from 4\,s onward on Common Voice, and across all durations on FLEURS, the two modes are nearly identical. Therefore, when using an external voice activity detector for chunking, we recommend merging segments under 4\,s to avoid this penalty.

Auto mode sometimes helps: on code-switched speech such as SwitchLingua Arabic--English (5.83 and 5.11\,pp lower WER for \texttt{cohere-transcribe-2.0} and \texttt{cohere-transcribe-2.0-nano}), and on dialectal Arabic (up to 2.30\,pp lower on SADA and Casablanca). In auto mode the model follows the audio rather than the prompt, so transliteration or translation is less likely. However, because failures on short utterances are sometimes catastrophic, we require the user to explicitly set the \texttt{<unklang>} token so that they knowingly accept this short-utterance failure mode.

\subsection*{C.2 Additional results}

Tables~\ref{tab:app-longform}--\ref{tab:app-ffasr} break down the results in Table~\ref{tab:asr}: English long-form by set, the Open Universal Arabic ASR Leaderboard by set, SwitchLingua by language pair and the Far-field ASR Leaderboard. Table~\ref{tab:app-human} lists every human evaluation comparison, in all languages.

\begin{table}[t]
\centering
\footnotesize
\setlength{\tabcolsep}{3.4pt}
\begin{tabular}{@{}lrrrrrrrrr@{}}
\toprule
Competitor & English & Arabic & French & German & Italian & Japanese & Korean & Portuguese & Spanish \\
\midrule
\multicolumn{10}{l}{\textit{cohere-transcribe-2.0 vs}} \\
ElevenLabs Scribe v3$^{\ddagger}$ & 46.60 & -- & -- & -- & -- & -- & -- & -- & -- \\
MAI-Transcribe-2$^{\ddagger}$ & 47.60 & -- & -- & -- & -- & -- & -- & -- & -- \\
Zoom Scribe v2.1 Pro$^{\ddagger}$ & 51.40 & n/a & n/a & n/a & n/a & n/a & n/a & n/a & n/a \\
Nemotron-3.5-Transcribe-30B \citep{nvidia2026nemotron35transcribetechnicalreport} & 53.10 & 93.20 & 58.10 & 62.40 & 55.60 & 49.50 & 68.60 & 44.60 & 54.10 \\
Voxtral Small Transcribe 3$^{\ddagger}$ & 53.80 & -- & -- & -- & -- & -- & -- & -- & -- \\
OpenAI gpt-transcribe$^{\ddagger}$ & 56.40 & -- & -- & -- & -- & -- & -- & -- & -- \\
Gemini 3.5 Transcribe$^{\ddagger}$ & 61.70 & -- & -- & -- & -- & -- & -- & -- & -- \\
Qwen3-ASR-1.7B \citep{shi2026qwen3asrtechnicalreport} & 64.10 & 91.10 & 64.50 & 70.80 & 61.70 & 59.90 & 69.60 & 74.20 & 67.30 \\
ishiki-asr-1.0 \citep{ishikilabs2026ishikiasr10} & 64.40 & n/a & n/a & n/a & n/a & n/a & n/a & n/a & n/a \\
yoob ASR Pro v1$^{\ddagger}$ & 67.10 & -- & -- & -- & -- & -- & -- & -- & -- \\
cohere-transcribe-03-2026 \citep{mack2026coheretranscribe032026} & 70.80 & -- & -- & -- & -- & -- & -- & -- & -- \\
cohere-transcribe-arabic-07-2026 \citep{cassini2026coheretranscribearabic072026} & -- & 71.90 & n/a & n/a & n/a & n/a & n/a & n/a & n/a \\
Jais-ASR \citep{jaisasr2026} & -- & 78.10 & -- & n/a & -- & n/a & n/a & n/a & -- \\
Voxtral-Mini-4B-Realtime-Arabic \citep{mistral2026voxtralmini4brealtimearabic} & n/a & 91.70 & n/a & n/a & n/a & n/a & n/a & n/a & n/a \\
\midrule
\multicolumn{10}{l}{\textit{cohere-transcribe-2.0-nano vs}} \\
Rumble-2-Flash \citep{reson82026rumble2flash} & 62.80 & 96.80 & 61.10 & 91.20 & 62.80 & 66.70 & 74.10 & 52.70 & 56.70 \\
cohere-transcribe-03-2026 \citep{mack2026coheretranscribe032026} & 63.10 & 97.40 & 60.30 & 65.80 & 59.80 & 67.10 & 84.30 & 68.50 & 62.20 \\
cohere-transcribe-arabic-07-2026 \citep{cassini2026coheretranscribearabic072026} & -- & 56.20 & n/a & n/a & n/a & n/a & n/a & n/a & n/a \\
\bottomrule
\end{tabular}
\caption{Pairwise human preference win rates (\%) of our models against each competitor across nine languages, where values above 50\% mean our model is preferred (ties count as half). All models are evaluated with the known language passed and, where relevant, punctuation on. \texttt{MAI-Transcribe-2.5} was released on 3 December 2026, shortly before publication, so we report \texttt{MAI-Transcribe-2} results. $^{\ddagger}$API.}
\label{tab:app-human}
\end{table}

\begin{table}[t]
\centering
\scriptsize
\setlength{\tabcolsep}{3pt}
\begin{tabular}{@{}lrrrrrrr@{}}
\toprule
 &  & \multicolumn{6}{c}{Set} \\
\cmidrule(lr){3-8}
Model & Avg & E21 & E22 & CORAAL & AppTek & Rev16 & TED \\
\midrule
\multicolumn{8}{l}{\textit{Open models, 1B parameters and above}} \\
\rowcolor{oursrow}cohere-transcribe-2.0 & \textbf{7.77} & \textbf{6.58} & \textbf{10.25} & \textbf{10.98} & 8.10 & \textbf{8.83} & 1.88 \\
ishiki-asr-1.0 \citep{ishikilabs2026ishikiasr10} & 8.80 & 8.18 & 10.35 & 13.86 & 9.14 & 9.21 & 2.03 \\
Musci-ASR \citep{muscires2026musciasr} & 8.73 & 7.29 & 11.57 & 14.50 & \textbf{7.92} & 9.25 & \textbf{1.87} \\
Nemotron-3.5-Transcribe-30B \citep{nvidia2026nemotron35transcribetechnicalreport} & 8.56 & 7.92 & 10.99 & 12.53 & 8.29 & 9.41 & 2.21 \\
Qwen3-ASR-1.7B \citep{shi2026qwen3asrtechnicalreport} & 8.75 & 7.08 & 12.31 & 13.51 & 8.72 & 8.89 & 2.00 \\
\rowcolor{oursrow}cohere-transcribe-03-2026 \citep{mack2026coheretranscribe032026} & 14.07 & 8.48 & 12.42 & 14.15 & 37.10 & 10.03 & 2.21 \\
Voxtral-Small-24B \citep{liu2025voxtral} & 24.55 & 13.72 & 20.62 & 40.89 & 57.85 & 11.44 & 2.77 \\
whisper-large-v3 \citep{radford2022robustspeechrecognitionlargescale} & 10.89 & 9.40 & 12.86 & 17.88 & 12.12 & 10.06 & 3.03 \\
\midrule
\multicolumn{8}{l}{\textit{Open models below 1B parameters}} \\
\rowcolor{oursrow}cohere-transcribe-2.0-nano & \textbf{8.20} & \textbf{6.75} & \textbf{10.62} & \textbf{11.75} & \textbf{8.82} & \textbf{9.24} & \textbf{2.00} \\
thewhisper-large-v3-turbo \citep{thestageai2025thewhisperlargev3turbo} & 9.27 & 7.88 & 11.65 & 14.01 & 9.79 & 9.91 & 2.39 \\
parakeet-ultra \citep{moondream2026parakeetultra} & 8.83 & 7.50 & 11.07 & 12.54 & 9.91 & 9.78 & 2.19 \\
Rumble-2-Flash \citep{reson82026rumble2flash} & 8.90 & 7.10 & 11.07 & 14.80 & 9.06 & 9.27 & 2.11 \\
parakeet-tdt-0.6b-v3 \citep{sekoyan2025canary1bv2parakeettdt06bv3efficient} & 10.13 & 9.03 & 13.32 & 14.06 & 11.33 & 10.17 & 2.85 \\
Qwen3-ASR-0.6B \citep{shi2026qwen3asrtechnicalreport} & 9.93 & 8.46 & 12.02 & 16.50 & 9.52 & 10.64 & 2.46 \\
\midrule
\multicolumn{8}{l}{\textit{Open ASR long-form Leaderboard (ours and APIs)}} \\
\rowcolor{oursrow}cohere-transcribe-2.0$^{\ddagger}$ & -- & 6.38 & 9.92 & 10.70 & -- & -- & -- \\
\rowcolor{oursrow}cohere-transcribe-2.0-nano$^{\ddagger}$ & -- & 6.54 & 10.31 & 11.58 & -- & -- & -- \\
OpenAI gpt-transcribe$^{\ddagger}$ & -- & 8.67 & 12.17 & 15.47 & -- & -- & -- \\
ElevenLabs Scribe v2$^{\ddagger}$ & -- & \textbf{6.19} & \textbf{9.70} & \textbf{9.47} & -- & -- & -- \\
\bottomrule
\end{tabular}
\caption{English long-form WER (\%) across six benchmarks: Earnings-21 (E21) \citep{delrio2021earnings21practicalbenchmarkasr}, Earnings-22 (E22) \citep{delrio2022earnings22practicalbenchmarkaccents}, CORAAL \citep{kendall2023coraal}, AppTek call-center dialogues \citep{beck2026apptekcallcenterdialoguesmultiaccent}, Rev16 \citep{radford2022robustspeechrecognitionlargescale} and TED-LIUM (TED) \citep{hernandez2019tedlium3twicedata}. Open models are our own runs, scored with standard WER (without \texttt{kaldialign}). We did not run commercial APIs on these benchmarks due to high cost and rate limits. $^{\ddagger}$For comparison, the bottom section reports official results from the Open ASR Leaderboard at version 1.18.0 (4 December 2026) on the three sets it covers (E21, E22 and CORAAL), which use \texttt{kaldialign}, including our models alongside the listed commercial APIs; strong commercial APIs remain ahead on long-form audio. Each AppTek clip is one channel of a two-channel call with long stretches of silence while the other speaker talks; this penalizes silence-hallucinating models such as \texttt{cohere-transcribe-03-2026} and \texttt{Voxtral-Small-24B}, whose AppTek errors are mostly insertions from repetition loops during quiet segments. Best result in each section is in \textbf{bold}.}
\label{tab:app-longform}
\end{table}

\begin{table}[t]
\centering
\scriptsize
\setlength{\tabcolsep}{1.2pt}
\begin{tabular}{@{}llcrrrrrrr@{}}
\toprule
 & \multicolumn{2}{c}{} &  & \multicolumn{6}{c}{Dataset} \\
\cmidrule(lr){5-10}
Model & Base model & \shortstack{Rank\\(1 Dec)} & Avg & SADA & CV18 & MASC-c & MASC-n & MGB-2 & Casabl. \\
\midrule
\multicolumn{10}{l}{\textit{Open models}} \\
Sirocco-ASR-v1$^{\dagger}$ \citep{ai71_sirocco_asr_v1_2026} & cohere-transcribe-arabic-07-2026 & 1 & \textbf{19.34} & \textbf{26.26} & 4.93 & \textbf{14.82} & \textbf{22.19} & \textbf{7.38} & \textbf{40.46} \\
\rowcolor{oursrow}cohere-transcribe-2.0 & {} & 2 & 19.96 & 26.89 & \textbf{4.27} & 14.98 & 22.75 & 8.46 & 42.42 \\
\rowcolor{oursrow}cohere-transcribe-2.0-nano & {} & 3 & 22.29 & 30.61 & 6.13 & 15.61 & 24.35 & 9.51 & 47.53 \\
Jais-ASR \citep{jaisasr2026} & Jais-3-4B & 4 & 22.82 & 30.52 & 8.59 & 16.14 & 25.47 & 9.60 & 46.61 \\
Sygma-ASR-Arabic \citep{albanna2026sygma} & cohere-transcribe-arabic-07-2026 & 5 & 23.01 & 33.63 & 5.24 & 15.92 & 25.10 & 13.48 & 44.67 \\
Audar-ASR-V1-Turbo \citep{audar-asr-turbo-2026} & undisclosed & 6 & 23.17 & 28.92 & 8.09 & 16.73 & 27.19 & 11.08 & 47.02 \\
\rowcolor{oursrow}cohere-transcribe-arabic-07-2026 \citep{cassini2026coheretranscribearabic072026} & cohere-transcribe-03-2026 & 7 & 24.19 & 36.83 & 5.27 & 16.35 & 25.65 & 15.33 & 45.68 \\
Voxtral-Mini-4B-Realtime-Arabic \citep{mistral2026voxtralmini4brealtimearabic} & Voxtral-Mini-4B-Realtime-2602 & -- & \textit{26.45} & \textit{33.99} & \textit{12.47} & \textit{18.76} & \textit{29.67} & \textit{13.03} & \textit{50.78} \\
Qwen3-ASR-1.7B \citep{shi2026qwen3asrtechnicalreport} & Qwen3-Omni & 17 & 33.36 & 45.53 & 16.90 & 24.37 & 34.29 & 16.57 & 64.47 \\
Nemotron-3.5-Transcribe-30B \citep{nvidia2026nemotron35transcribetechnicalreport} & Nemotron-3.5-Lightning-30B-A3B & 23 & 37.55 & 58.94 & 14.03 & 24.32 & 38.45 & 15.16 & 74.42 \\
\midrule
\multicolumn{10}{l}{\textit{APIs}} \\
MAI-Transcribe-2.5 & {} & -- & \textit{19.57} & \textbf{\textit{24.34}} & \textit{4.86} & \textit{15.63} & \textit{22.91} & \textit{11.39} & \textbf{\textit{38.31}} \\
OpenAI gpt-transcribe & {} & -- & \textit{23.87} & \textit{34.78} & \textit{7.63} & \textit{16.41} & \textit{25.69} & \textit{10.41} & \textit{48.28} \\
ElevenLabs Scribe v3 & {} & -- & \textit{24.69} & \textit{32.37} & \textit{7.05} & \textit{17.12} & \textit{27.45} & \textit{14.68} & \textit{49.49} \\
Gemini 3.5 Transcribe & {} & -- & \textit{26.39} & \textit{49.98} & \textit{8.22} & \textit{14.86} & \textit{22.64} & \textit{14.30} & \textit{48.34} \\
\bottomrule
\end{tabular}
\caption{Open Universal Arabic ASR Leaderboard (WER, \%) across six benchmarks: SADA \citep{alharbi2024sada}, Common Voice 18 (CV18) \citep{ardila-etal-2020-common}, the MASC clean and noisy test sets (MASC-c, MASC-n) \citep{alfetyani2023masc}, MGB-2 \citep{ali2016mgb2} and Casablanca (Casabl.) \citep{talafha2024casablanca}. Notably, five of the top seven open models are Cohere models or built on a Cohere base model. By default, values are published leaderboard results (competitor results as of 1 December 2026; open models only); \textit{italic}: our measurement with the leaderboard's official normalizer. \texttt{Sygma-ASR-Arabic} uses the weights of \texttt{cohere-transcribe-arabic-07-2026} unchanged, with its own decoding. $^{\dagger}$Non-commercial license (CC BY-NC 4.0). Best result in each section is in \textbf{bold} (APIs are not bolded where an open model is better).}
\label{tab:app-arabic}
\end{table}

\begin{table}[t]
\centering
\scriptsize
\setlength{\tabcolsep}{3pt}
\begin{tabular}{@{}lrrrrrrrrr@{}}
\toprule
 &  & \multicolumn{8}{c}{Pair (with English)} \\
\cmidrule(lr){3-10}
Model & Avg & ar & de & es & fr & it & ja & ko & zh \\
\midrule
\multicolumn{10}{l}{\textit{Open models, 1B parameters and above}} \\
\rowcolor{oursrow}cohere-transcribe-2.0 & \textbf{7.05} & \textbf{21.02} & \textbf{8.26} & \textbf{1.60} & \textbf{6.52} & \textbf{3.45} & \textbf{4.77} & \textbf{7.64} & \textbf{3.14} \\
Musci-ASR \citep{muscires2026musciasr} & 12.73 & 46.20 & 14.42 & 2.96 & 10.46 & 8.05 & 8.11 & 7.87 & 3.75 \\
Nemotron-3.5-Transcribe-30B \citep{nvidia2026nemotron35transcribetechnicalreport} & 19.77 & 42.65 & 16.78 & 4.71 & 13.13 & 6.80 & 20.71 & 30.13 & 23.22 \\
Qwen3-ASR-1.7B \citep{shi2026qwen3asrtechnicalreport} & 20.26 & 52.10 & 16.91 & 8.59 & 16.28 & 11.16 & 17.63 & 22.39 & 16.99 \\
\rowcolor{oursrow}cohere-transcribe-03-2026 \citep{mack2026coheretranscribe032026} & 17.31 & 41.75 & 17.11 & 6.88 & 14.52 & 5.96 & 33.89 & 12.33 & 6.02 \\
Voxtral-Small-24B \citep{liu2025voxtral} & 26.80 & 56.38 & 23.76 & 10.19 & 22.40 & 9.62 & 22.48 & 31.29 & 38.25 \\
whisper-large-v3 \citep{radford2022robustspeechrecognitionlargescale} & 36.63 & 72.11 & 25.84 & 26.96 & 28.30 & 35.11 & 46.94 & 34.11 & 23.70 \\
\midrule
\multicolumn{10}{l}{\textit{Open models below 1B parameters}} \\
\rowcolor{oursrow}cohere-transcribe-2.0-nano & 14.91 & \textbf{42.45} & \textbf{12.79} & 2.90 & \textbf{9.95} & 6.04 & 18.37 & 22.67 & 4.09 \\
thewhisper-large-v3-turbo \citep{thestageai2025thewhisperlargev3turbo} & \textbf{12.97} & 47.36 & 14.27 & \textbf{2.33} & 13.39 & \textbf{5.12} & \textbf{7.47} & \textbf{10.28} & \textbf{3.50} \\
parakeet-ultra \citep{moondream2026parakeetultra} & n/a & n/a & 15.86 & 3.27 & 11.22 & 7.40 & n/a & n/a & n/a \\
Rumble-2-Flash \citep{reson82026rumble2flash} & 17.14 & 53.61 & 16.26 & 5.38 & 18.13 & 7.62 & 13.03 & 18.13 & 5.00 \\
parakeet-tdt-0.6b-v3 \citep{sekoyan2025canary1bv2parakeettdt06bv3efficient} & n/a & n/a & 17.78 & 4.23 & 14.26 & 17.14 & n/a & n/a & n/a \\
Qwen3-ASR-0.6B \citep{shi2026qwen3asrtechnicalreport} & 21.30 & 61.35 & 20.96 & 9.40 & 21.17 & 21.79 & 12.46 & 18.21 & 5.07 \\
granite-5.0-470m-turboctc \citep{kingsbury2026designibmgranite50} & n/a & n/a & 19.05 & 4.81 & 13.23 & 12.97 & 18.51 & n/a & n/a \\
\midrule
\multicolumn{10}{l}{\textit{APIs}} \\
yoob ASR Pro v1 & 12.90 & 24.37 & 10.32 & 4.16 & 9.02 & 3.82 & 36.46 & 11.79 & 3.26 \\
MAI-Transcribe-2.5 & \textbf{3.95} & \textbf{10.93} & \textbf{5.59} & \textbf{1.00} & \textbf{4.08} & \textbf{1.83} & \textbf{3.57} & \textbf{3.16} & \textbf{1.41} \\
Qwen3.1 ASR Flash & 14.79 & 32.54 & 10.40 & 2.19 & 17.37 & 13.31 & 12.71 & 28.29 & 1.53 \\
Voxtral Small Transcribe 3 & 16.32 & 31.24 & 9.62 & 5.96 & 9.15 & 2.74 & 32.58 & 20.44 & 18.83 \\
ElevenLabs Scribe v3 & 5.50 & 14.95 & 9.32 & 1.09 & 5.85 & 2.20 & 4.27 & 4.76 & 1.57 \\
Gemini 3.5 Transcribe & 8.61 & 27.37 & 10.52 & 1.15 & 11.11 & 3.34 & 6.41 & 6.59 & 2.41 \\
OpenAI gpt-transcribe & 7.21 & 19.50 & 8.74 & 1.62 & 8.07 & 3.47 & 6.46 & 7.19 & 2.61 \\
\bottomrule
\end{tabular}
\caption{SwitchLingua \citep{xie2025switchlingualargescalemultilingualmultiethnic} measures code-switching speech recognition on utterances mixing English with another language. Results by language pair with English (WER, \%; CER for ja, ko and zh). Our runs for every model. Each pair is normalized with the non-English language's evaluation normalizer (Appendix~D). Best result in each section is in \textbf{bold} (APIs are not bolded where an open model is better).}
\label{tab:app-cs}
\end{table}

\begin{table}[t]
\centering
\scriptsize
\setlength{\tabcolsep}{3pt}
\begin{tabular}{@{}lrrrrrr@{}}
\toprule
 &  & \multicolumn{4}{c}{Condition} &  \\
\cmidrule(lr){3-6}
Model & Avg & Near & High SNR & Mid SNR & Low SNR & \shortstack{Params\\(B)} \\
\midrule
\rowcolor{oursrow}cohere-transcribe-2.0 & \textbf{8.13} & \textbf{3.58} & \textbf{4.78} & \textbf{7.83} & \textbf{16.34} & 2.13 \\
\rowcolor{oursrow}cohere-transcribe-2.0-nano & 12.95 & 4.03 & 7.25 & 12.87 & 27.64 & 0.44 \\
\midrule
ishiki-asr-1.0 \citep{ishikilabs2026ishikiasr10} & 10.34 & 3.60 & 5.54 & 10.14 & 22.09 & 13.31 \\
oruk-fourier-2b$^{\dagger}$ \citep{oruk2026orukfourier2b} & 11.39 & 3.80 & 6.10 & 11.34 & 24.30 & 2.04 \\
tiro-qwen3-asr-1.7b-v2 \citep{sheth2026tiroqwen3asrv2} & 12.01 & 3.80 & 6.22 & 12.00 & 26.02 & 2.04 \\
Musci-ASR \citep{muscires2026musciasr} & 12.81 & 3.85 & 6.52 & 13.24 & 27.62 & 2.04 \\
Mega-ASR \citep{xie2026megaasrinthewild2speechrecognition} & 13.37 & 3.88 & 7.20 & 14.03 & 28.39 & 2.06 \\
Qwen3-ASR-1.7B \citep{shi2026qwen3asrtechnicalreport} & 13.41 & 3.76 & 6.74 & 13.89 & 29.26 & 2.04 \\
Confucius4-R2T2 \citep{huang2026confucius4r2t2stableprefixstreamingasr} & 14.16 & 3.88 & 7.36 & 14.79 & 30.59 & 2.04 \\
thewhisper-large-v3-turbo \citep{thestageai2025thewhisperlargev3turbo} & 14.54 & 4.57 & 8.07 & 14.59 & 30.92 & 0.81 \\
granite-speech-5.0-2b \citep{granite-speech-5.0-2b} & 14.78 & 4.63 & 8.03 & 14.90 & 31.58 & 2.11 \\
cohere-transcribe-03-2026 \citep{mack2026coheretranscribe032026} & 15.03 & 4.28 & 7.79 & 15.25 & 32.79 & 2.05 \\
granite-speech-4.1-2b-nar \citep{dekel2026nlenonautoregressivellmbasedasr} & 15.16 & 4.07 & 8.22 & 16.41 & 31.95 & 2.25 \\
tiro-qwen3-asr-1.7b-ffasr-v1 \citep{sheth2026tiroqwen3asrffasr} & 15.29 & 4.11 & 8.36 & 15.79 & 32.89 & 2.04 \\
granite-speech-5.0-470m-turboctc-nc$^{\dagger}$ \citep{kingsbury2026designibmgranite50} & 15.76 & 4.36 & 9.10 & 16.69 & 32.89 & 0.47 \\
granite-5.0-470m-turboctc \citep{kingsbury2026designibmgranite50} & 15.89 & 4.34 & 9.25 & 17.03 & 32.93 & 0.47 \\
Rumble-2-Flash \citep{reson82026rumble2flash} & 16.20 & 4.25 & 8.57 & 17.21 & 34.78 & 0.51 \\
granite-speech-4.1-2b \citep{granite-speech-4.1-2b} & 16.35 & 4.28 & 8.21 & 16.28 & 36.63 & 2.31 \\
SOV-Transcribe-1 \citep{salesforce2026sovtranscribe1} & 16.42 & 3.60 & 7.73 & 16.44 & 37.92 & 25.89 \\
fluid-speech-pro \citep{fluidspeechpro2026} & 16.50 & 4.35 & 9.70 & 17.44 & 34.50 & 0.63 \\
Qwen3-ASR-0.6B \citep{shi2026qwen3asrtechnicalreport} & 16.97 & 4.37 & 9.59 & 18.24 & 35.68 & 0.78 \\
whisper-large-v3 \citep{radford2022robustspeechrecognitionlargescale} & 18.02 & 3.87 & 8.98 & 18.76 & 40.49 & 1.54 \\
Nemotron-3.5-Transcribe-30B \citep{nvidia2026nemotron35transcribetechnicalreport} & 18.23 & 3.81 & 8.86 & 18.43 & 41.84 & 31.98 \\
parakeet-tdt-0.6b-v3 \citep{sekoyan2025canary1bv2parakeettdt06bv3efficient} & 18.26 & 4.79 & 10.14 & 19.63 & 38.48 & 0.63 \\
\bottomrule
\end{tabular}
\caption{Far-field ASR Leaderboard \citep{saini2026ffasrbenchmarkingfarfieldautomatic} (WER, \%; hidden test set). Competitor published results are as of the leaderboard's 30 November 2026 update (65 models). Near: close-talk recordings; High/Mid/Low SNR: far-field conditions with decreasing signal-to-noise ratio. $^{\dagger}$Non-commercial weights. Params in billions, as listed by the leaderboard. Best result in each column is in \textbf{bold}.}
\label{tab:app-ffasr}
\end{table}

\paragraph{HushBench settings.} We score HushBench with the benchmark's own scorer \citep{udgamlabs2026hushbench} under each model's default setting (Appendix~C.3); Table~\ref{tab:app-hush-lang} compares given and automatic language detection across self-hosted models. The choice of setting has a dramatic effect on Qwen3-ASR, where non-speech hallucination drops from over 85\% with English given to under 2\% in auto mode, matching the benchmark authors' auto-mode runs. For other competitors, leaving the language unspecified shifts results in both directions. Finally, yoob ASR Pro v1 is scored on 656 of the 659 clips because its API timed out on three 120\,s silence clips.

\begin{table}[t]
\centering
\footnotesize
\setlength{\tabcolsep}{8pt}
\begin{tabular}{@{}lrrr@{}}
\toprule
Model & Given & Auto & $\Delta$ \\
\midrule
\multicolumn{4}{l}{\textit{Open models, 1B parameters and above}} \\
\rowcolor{oursrow}cohere-transcribe-2.0 & 0.46 & 0.00 & $-$0.46 \\
Musci-ASR \citep{muscires2026musciasr} & 18.82 & 0.15 & $-$18.67 \\
Nemotron-3.5-Transcribe-30B \citep{nvidia2026nemotron35transcribetechnicalreport} & 45.68 & 18.21 & $-$27.47 \\
Qwen3-ASR-1.7B \citep{shi2026qwen3asrtechnicalreport} & 96.97 & 0.00 & $-$96.97 \\
Voxtral-Small-24B \citep{liu2025voxtral} & 64.19 & 76.48 & $+$12.29 \\
whisper-large-v3 \citep{radford2022robustspeechrecognitionlargescale} & 32.63 & 42.64 & $+$10.01 \\
\midrule
\multicolumn{4}{l}{\textit{Open models below 1B parameters}} \\
\rowcolor{oursrow}cohere-transcribe-2.0-nano & 0.76 & 0.61 & $-$0.15 \\
thewhisper-large-v3-turbo \citep{thestageai2025thewhisperlargev3turbo} & 2.58 & 14.42 & $+$11.84 \\
Rumble-2-Flash \citep{reson82026rumble2flash} & 9.56 & 2.58 & $-$6.98 \\
Qwen3-ASR-0.6B \citep{shi2026qwen3asrtechnicalreport} & 85.58 & 1.37 & $-$84.21 \\
\bottomrule
\end{tabular}
\caption{HushBench \citep{udgamlabs2026hushbench} measures hallucination on non-speech audio (silence, noise, music and non-verbal sounds) as the percentage of its 659 clips that produce any output (\%, lower is better). This table compares passing English (Given) against automatic language detection (Auto) for self-hosted models that support both; $\Delta$ = Auto $-$ Given. All values are our runs with the benchmark's scorer; see Appendix~C.3 for the defaults reported in Table~\ref{tab:asr}.}
\label{tab:app-hush-lang}
\end{table}

\subsection*{C.3 Run settings}

Table~\ref{tab:run-settings} lists the settings of our own runs: the defaults, and where we depart from them. In general, we run competitors with the dataset's language passed wherever a model accepts a language setting, since doing this typically yields higher accuracy. Because providing the language sharply increases Qwen3-ASR's non-speech hallucination rate (Appendix~C.2, Table~\ref{tab:app-hush-lang}), we run \texttt{Qwen3-ASR-1.7B} and \texttt{Qwen3-ASR-0.6B} with automatic language detection by default (except in human evaluation, where all models receive the known language; Table~\ref{tab:app-human}).

\texttt{ishiki-asr-1.0} is tuned for English ASR only. This ensemble has multilingual sub-models, but the ensemble was built using English-only calibration data, so we do not report on multilingual benchmarks for this model.

\begin{table}[htbp]
\centering
\small
\begin{tabular}{@{}>{\raggedright\arraybackslash}p{0.36\textwidth}p{0.6\textwidth}@{}}
\toprule
\multicolumn{2}{@{}l}{\textit{Defaults}} \\
Language & the dataset's language is passed explicitly to every model that accepts a language setting \\
Transcript mode & verbatim for models that offer a choice; following \citet{nvidia2026nemotron35transcribetechnicalreport}, clean on SPGISpeech (whose references are clean) \\
\midrule
\multicolumn{2}{@{}l}{\textit{Departures from the defaults}} \\
\texttt{cohere-transcribe-2.0}, \texttt{cohere-transcribe-2.0-nano} & \texttt{language=auto} (Table~\ref{tab:lang-mode} compares both settings) \\
\texttt{Qwen3-ASR-1.7B}, \texttt{Qwen3-ASR-0.6B} & automatic language detection (Appendix~C.2 and Table~\ref{tab:app-hush-lang}) \\
\texttt{Voxtral-Mini-4B-Realtime-Arabic} & 2,400\ms transcription delay (Arabic evaluation only) \\
\texttt{MAI-Transcribe-2.5} & both verbatim and clean modes shown in Table~\ref{tab:nyra} (verbatim is our default as it yields lower WER on most sets) \\
\texttt{NVIDIA-Nemotron-3.5-Transcribe-30B-A4B} & prompt ``Audio transcription. Language: \{language\}. Wording: verbatim, including fillers and repetitions. Formatting: punctuation and capitalization. Output: transcript only.'', the model card's verbatim preset with the language named (for the clean-mode row in Table~\ref{tab:nyra}, the wording clause uses the model card's clean preset, ``omit fillers and accidental repetitions; keep the remaining spoken wording unchanged''); empty system prompt, thinking off \\
\texttt{whisper-large-v3} & served with vLLM for HushBench (Tables~\ref{tab:asr} and~\ref{tab:app-hush-lang}); Hugging Face \texttt{transformers} elsewhere \\
\texttt{Rumble-2-Flash} & long recordings split into 5-minute chunks on the client \\
\texttt{parakeet-ultra} & long recordings split by voice activity detection into segments of at most 30\,s \\
\texttt{parakeet-tdt-0.6b-v3} & on the Open ASR Leaderboard (Tables~\ref{tab:asr} and~\ref{tab:app-hf}), we report the leaderboard's \texttt{fast-gpu-asr} entry, which is both faster and more accurate than its official runtime \\
\texttt{thewhisper-large-v3-turbo} & evaluated at Hugging Face revision \texttt{2b945f9} (TheStage AI's 1 December 2026 v3 weights, repository-root \texttt{transformers} checkpoint) \\
\bottomrule
\end{tabular}
\caption{Run settings for our own measurements. Values published by a leaderboard follow that leaderboard's protocol instead.}
\label{tab:run-settings}
\end{table}

\section*{Appendix D: Text normalization}

Before scoring, references and hypotheses pass through a language-specific normalizer. For English we use the Whisper text normalizer \citep{radford2022robustspeechrecognitionlargescale}, extended with the additions adopted by the Open ASR Leaderboard \citep{srivastav2026openasrleaderboardreproducible}. It lowercases, removes punctuation, expands contractions and common abbreviations, removes hesitation fillers (e.g.\ \emph{um}, \emph{uh}), converts spelled-out numbers, currencies and percentages to digits, and maps common spelling variants to a single form using a fixed dictionary. Official Open ASR Leaderboard evaluations (short-form and the bottom section of Table~\ref{tab:app-longform}) compute English WER with \texttt{kaldialign} \citep{zelasko2026kaldialign}; our own English runs (EdAcc, CHiME-6, VITW, the six long-form sets, FLEURS, and Common Voice) use standard WER without \texttt{kaldialign}. For the other 13 languages we apply Unicode normalization, lowercasing and punctuation removal, plus rule-based, per-language handling of forms that always denote the same spoken words, such as numbers with locale-specific separators, percentages, clock times and ordinals; ambiguous cases such as currencies and ranges are left unchanged.

\section*{Appendix E: Open ASR Leaderboard}

The full leaderboard results are in Table~\ref{tab:app-hf}. In this appendix, we highlight some information regarding the paired training corpora.

\begin{table}[t]
\centering
\scriptsize
\setlength{\tabcolsep}{2.4pt}
\begin{tabular}{@{}lrrrrrrrrrrrrr@{}}
\toprule
 & \multicolumn{2}{c}{Average} & \multicolumn{7}{c}{Public sets} & \multicolumn{2}{c}{Hidden sets} & \multicolumn{2}{c}{} \\
\cmidrule(lr){2-3}\cmidrule(lr){4-10}\cmidrule(lr){11-12}
Model & Avg (9) & Avg (7) & AMI & E22 & Giga & SPGI & URG & Mons & VoxP & Scripted & Conv. & VCB-EM & RTFx \\
\midrule
\multicolumn{14}{l}{\textit{Open models, 1B parameters and above}} \\
\rowcolor{oursrow}cohere-transcribe-2.0 & \textbf{4.97} & \textbf{4.39} & 6.52 & \textbf{4.27} & 7.11 & 1.98 & \textbf{6.77} & \textbf{2.75} & \textbf{1.34} & \textbf{2.38} & \textbf{11.61} & 87.79 & \textbf{8,718} \\
ishiki-asr-1.0 \citep{ishikilabs2026ishikiasr10} & 5.02 & 4.42 & \textbf{6.11} & 4.36 & 6.67 & \textbf{1.55} & 8.00 & 2.79 & 1.45 & 2.47 & 11.75 & 79.76 & 281 \\
Musci-ASR \citep{muscires2026musciasr} & 5.70 & 5.15 & 6.53 & 5.83 & \textbf{6.41} & 1.86 & 10.49 & 3.44 & 1.47 & 2.96 & 12.32 & \textbf{89.88} & 775 \\
Nemotron-3.5-Transcribe-30B \citep{nvidia2026nemotron35transcribetechnicalreport} & 6.13 & 5.51 & 7.78 & 5.25 & 7.18 & 1.91 & 10.94 & 3.63 & 1.89 & 3.58 & 13.01 & 85.70 & 473 \\
Qwen3-ASR-1.7B \citep{shi2026qwen3asrtechnicalreport} & 6.15 & 5.75 & 8.31 & 5.84 & 7.22 & 2.57 & 9.93 & 3.50 & 2.85 & 2.87 & 12.29 & 86.64 & 836 \\
\rowcolor{oursrow}cohere-transcribe-03-2026 \citep{mack2026coheretranscribe032026} & 6.72 & 6.26 & 7.02 & 7.88 & 7.88 & 2.74 & 9.50 & 3.44 & 5.38 & 3.20 & 13.42 & 79.62 & 924 \\
Voxtral-Small-24B \citep{liu2025voxtral} & 7.44 & 6.90 & 13.25 & 7.07 & 8.32 & 1.84 & 12.34 & 3.49 & 2.00 & 3.22 & 15.46 & 88.06 & 101 \\
whisper-large-v3 \citep{radford2022robustspeechrecognitionlargescale} & 8.24 & 7.84 & 13.63 & 7.99 & 8.35 & 2.71 & 13.73 & 3.95 & 4.53 & 3.60 & 15.66 & 87.31 & 471 \\
\midrule
\multicolumn{14}{l}{\textit{Open models below 1B parameters}} \\
\rowcolor{oursrow}cohere-transcribe-2.0-nano & 5.77 & 5.22 & 7.70 & \textbf{5.05} & \textbf{7.33} & 2.18 & 9.82 & \textbf{2.85} & \textbf{1.60} & \textbf{3.10} & \textbf{12.26} & \textbf{86.64} & 20,472 \\
thewhisper-large-v3-turbo \citep{thestageai2025thewhisperlargev3turbo} & \textbf{5.65} & \textbf{4.96} & \textbf{7.01} & 5.09 & 7.37 & \textbf{1.66} & \textbf{8.62} & 3.31 & 1.66 & 3.79 & 12.31 & 83.13 & 1,211 \\
parakeet-ultra \citep{moondream2026parakeetultra} & 6.56 & 6.05 & 8.42 & 5.77 & 7.64 & 3.34 & 10.23 & 3.87 & 3.10 & 3.62 & 13.03 & 84.41 & 1,198 \\
Rumble-2-Flash \citep{reson82026rumble2flash} & 6.60 & 6.08 & 9.24 & 6.45 & 7.56 & 3.08 & 10.25 & 3.56 & 2.43 & 3.71 & 13.14 & 85.29 & 6,338 \\
parakeet-tdt-0.6b-v3 \citep{sekoyan2025canary1bv2parakeettdt06bv3efficient} & 6.95 & 6.38 & 9.01 & 5.81 & 7.75 & 3.56 & 11.50 & 3.96 & 3.04 & 4.54 & 13.40 & 77.67 & 14,320 \\
Qwen3-ASR-0.6B \citep{shi2026qwen3asrtechnicalreport} & 7.07 & 6.60 & 9.33 & 7.83 & 7.62 & 2.74 & 11.56 & 4.23 & 2.90 & 3.92 & 13.47 & 80.84 & 750 \\
granite-5.0-470m-turboctc \citep{kingsbury2026designibmgranite50} & 7.41 & 6.84 & 7.71 & 6.75 & 8.74 & 3.22 & 11.79 & 4.75 & 4.90 & 4.13 & 14.69 & 58.03 & \textbf{21,435} \\
\midrule
\multicolumn{14}{l}{\textit{APIs}} \\
yoob ASR Pro v1 & \textbf{4.47} & \textbf{3.68} & \textbf{4.93} & \textbf{3.10} & \textbf{6.36} & 1.62 & \textbf{5.89} & \textbf{2.41} & 1.42 & 2.56 & 11.98 & 84.21 & -- \\
Zoom Scribe v2.1 Pro & 4.87 & 4.19 & 5.96 & 3.80 & 7.19 & \textbf{1.39} & 6.63 & 2.78 & 1.58 & 2.87 & 11.67 & 90.82 & -- \\
MAI-Transcribe-2.5 & -- & \textit{4.81} & \textit{8.69} & \textit{3.78} & \textit{7.71} & \textit{2.23} & \textit{6.76} & \textit{3.21} & \textbf{\textit{1.28}} & -- & -- & \textit{85.96} & -- \\
Qwen3.1 ASR Flash & -- & \textit{5.15} & \textit{6.81} & \textit{6.41} & \textit{6.88} & \textit{1.51} & \textit{8.96} & \textit{3.23} & \textit{2.23} & -- & -- & \textit{85.56} & -- \\
Voxtral Small Transcribe 3 & 5.89 & 5.31 & 7.93 & 4.55 & 7.36 & 2.81 & 9.83 & 3.33 & 1.38 & 3.04 & 12.78 & 89.47 & -- \\
ElevenLabs Scribe v3 & -- & \textit{5.38} & \textit{9.29} & \textit{4.30} & \textit{7.47} & \textit{2.92} & \textit{9.18} & \textit{3.25} & \textbf{\textit{1.28}} & -- & -- & \textbf{\textit{91.70}} & -- \\
Gemini 3.5 Transcribe & -- & \textit{6.31} & \textit{9.44} & \textit{5.80} & \textit{7.73} & \textit{3.13} & \textit{13.04} & \textit{3.42} & \textit{1.64} & -- & -- & \textit{90.62} & -- \\
OpenAI gpt-transcribe & 6.80 & 6.38 & 8.95 & 6.61 & 7.76 & 2.23 & 12.86 & 3.63 & 2.65 & 3.24 & 13.28 & 90.01 & -- \\
\bottomrule
\end{tabular}
\caption{Open ASR Leaderboard \citep{srivastav2026openasrleaderboardreproducible} (English short-form, WER \%). Competitor published values are from version 1.18.0 (4 December 2026); \textit{italic}: our run. Avg (9) averages all nine sets; Avg (7) averages the seven public sets. Sets: AMI \citep{carletta2006ami}, Earnings-22 (E22) \citep{delrio2022earnings22practicalbenchmarkaccents,artificialanalysis2026earnings22cleaned}, GigaSpeech (Giga) \citep{chen2021gigaspeechevolvingmultidomainasr}, SPGISpeech (SPGI) \citep{oneill2021spgispeech5000hourstranscribed}, URGENT24 (URG; noisy/reverberant speech) \citep{zhang2024urgent}, Voice Arena Monsoon (Mons; conversational Indian English) \citep{voicearena2026monsoon} and VoxPopuli (VoxP) \citep{wang-etal-2021-voxpopuli}. VCB-EM: VoiceCodeBench \citep{baumgartner2026voicecodebenchevaluatingexactstructuredtoken} entity match (\%, higher is better), using the leaderboard's prompt and \texttt{Qwen3.8-27B} judge. RTFx: throughput pooled over the seven public sets (1$\times$H200), as in Figure~\ref{fig:pareto}. Best result in each section is in \textbf{bold} (APIs are not bolded where an open model is better).}
\label{tab:app-hf}
\end{table}

Several test sets on the Open ASR Leaderboard \citep{srivastav2026openasrleaderboardreproducible} come from corpora that also provide training data, so a model trained on that data is evaluated in-domain. GigaSpeech \citep{chen2021gigaspeechevolvingmultidomainasr} and SPGISpeech \citep{oneill2021spgispeech5000hourstranscribed} -- as well as TED-LIUM \citep{hernandez2019tedlium3twicedata}, which was formerly on the leaderboard and appears in our long-form suite (Table~\ref{tab:app-longform}) -- restrict their training data to non-commercial or research-only use. We release \texttt{cohere-transcribe-2.0} and \texttt{cohere-transcribe-2.0-nano} under an Apache 2.0 license and therefore did not train on these corpora, meaning our results on their test sets are out-of-domain. We note that competitors may have obtained commercial rights to use these training corpora in order to release models trained on them under open-source licenses.

Earnings-22 \citep{delrio2022earnings22practicalbenchmarkaccents} is a different case. Its CC BY-SA 4.0 license allows commercial use, but it was released as an evaluation corpus of 125 recordings with no training split. Seven months later, an unofficial train/validation/test partition was defined for the ESB benchmark \citep{gandhi2022esbbenchmarkmultidomainendtoend} -- assigning 113 recordings to train, 6 to validation and 6 to test -- and some open models report training on its training split. Later still, Artificial Analysis cleaned six recordings to create a higher-quality test set \citep{artificialanalysis2026earnings22cleaned}, which is now used in chunked form by the Open ASR Leaderboard. All six of these recordings fall in ESB's unofficial training split. Through no fault of any party, this creates unintentional test-set leakage: any model trained on the ESB training split is contaminated on both the short-form Open ASR Leaderboard (via those six cleaned recordings) and the Open ASR long-form Leaderboard (which evaluates on the full corpus). We believe this fact is fairly well known within the ASR community, but since we could not find a written reference stating it, we document it here.

\end{document}